%% file: main.tex
\pdfoutput=1

\documentclass[10pt,twocolumn,letterpaper]{article}
\PassOptionsToPackage{hypcap=false}{caption}
\usepackage[pagenumbers]{iccv}
\usepackage[T1]{fontenc}
\usepackage{amsthm}
\usepackage[expansion=false]{microtype}
\definecolor{accent}{HTML}{195275}
\definecolor{alert}{HTML}{AD2443}
\definecolor{quiet}{HTML}{455C73}
\usepackage[breaklinks,bookmarksnumbered,colorlinks=true,allcolors=accent]{hyperref}
\newcommand{\val}[1]{\csname claim@#1\endcsname}
\newcommand{\R}{\mathbb{R}}
\newcommand{\w}{\mathbf{w}}
\newcommand{\cc}{\mathbf{c}}
\newcommand{\uu}{\mathbf{u}}
\newcommand{\pp}{\mathbf{p}}
\newcommand{\ones}{\mathbf{1}}
\newcommand{\GF}{\textsc{GF}\textsubscript{time}}
\newcommand{\GS}{\textsc{GF}\textsubscript{step}}
\DeclareMathOperator{\sinc}{sinc}
\newtheorem{proposition}{Proposition}

\input{tables/numbers.tex}
\hypersetup{pdftitle={OrthoSpin-GS: Non-Coaxial Event-RGB 3D Reconstruction and Conditional Color Recovery under Fast Rotation},
 pdfauthor={Shizheng Zhou, Zixun Gao, Qingyin Wang, Yitong Chen, Yanke Jiang, Chengcai Wang},
 pdfsubject={Encoder-free reconstruction of rotating objects from blurred frames and monochrome events},
 pdfkeywords={computational imaging, event cameras, Gaussian splatting, color observability}}
\setlist{leftmargin=1.32em,itemsep=2pt,parsep=0pt,topsep=3pt}
\title{OrthoSpin-GS: Non-Coaxial Event-RGB 3D Reconstruction and Conditional Color Recovery under Fast Rotation}
\author{Shizheng Zhou\quad Zixun Gao\quad Qingyin Wang\quad Yitong Chen\quad Yanke Jiang\quad Chengcai Wang\textsuperscript{*}\\[2pt]
{\normalsize Beihang University}\quad{\small\textsuperscript{*}Corresponding author}}
\date{}
\makeatletter
\newcommand{\preprinttitle}{%
 \begingroup\centering
 {\parbox{.79\linewidth}{\centering\Large\bfseries\@title}\par}\vspace{5pt}
 {\normalsize\begin{tabular}{@{}c@{}}\@author\end{tabular}\par}
 \endgroup}
\makeatother
\begin{document}
\twocolumn[{
\preprinttitle
\vspace{4pt}
\begin{minipage}{\textwidth}
\centering
\includegraphics[width=\linewidth]{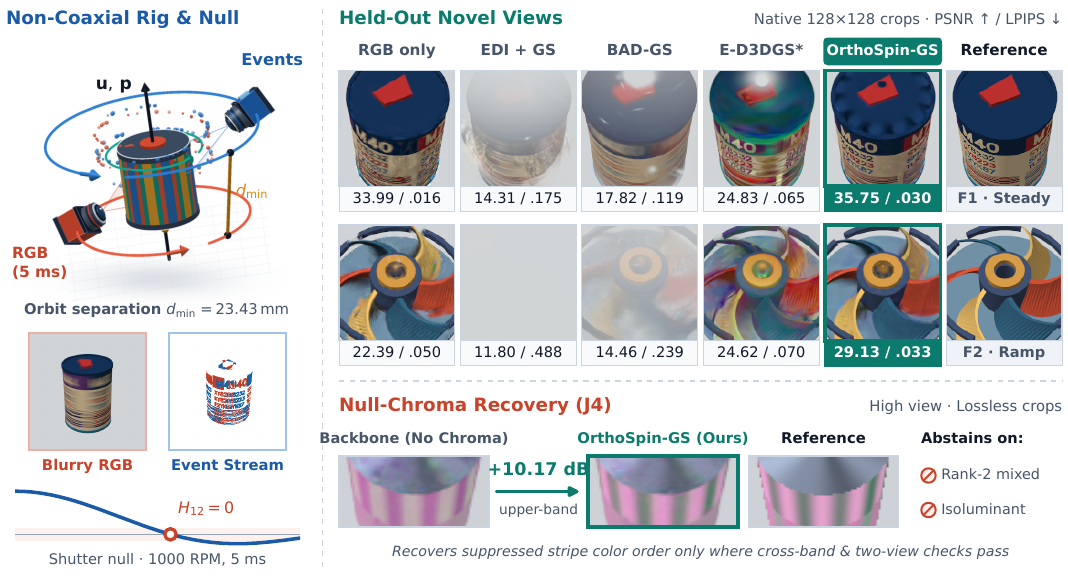}
\captionof{figure}{\textbf{Non-coaxial 3D reconstruction and conditional color recovery.} \textbf{Left:} separated camera orbits ($d_{\min}=\val{minOrbit}$~mm) in the rotating object frame, native sensor inputs, and the first exposure transfer zero ($H_{\val{mode}}=0$) of a \val{exp}~ms shutter at \val{rpm}~RPM. \textbf{Top right:} high-elevation novel views of steady cylinder F1 and speed-ramp impeller F2 (native $128\times128$ crops, averaged over \val{frames} instants from the joint reconstruction backbone; asterisks mark two-camera adaptations). \textbf{Bottom right:} conditional chroma recovery on controlled cylinder J4 ($+\val{textGainhigh}$~dB mean upper-band gain) with abstention on rank-two and isoluminant surfaces.}\label{fig:teaser}
\end{minipage}
\vspace{7pt}
}]
\thispagestyle{plain}
\input{sections/abstract}
\input{sections/intro}
\input{sections/related}
\input{sections/method}
\input{sections/experiments}
\input{sections/limits}
\clearpage
\begingroup
\small
\bibliographystyle{ieeenat_fullname}
\bibliography{references,legato}
\endgroup
\clearpage
\appendix
\input{sections/proofs}
\input{sections/implementation}
\input{sections/details}

\end{document}

%% file: tables/numbers.tex
\expandafter\def\csname claim@exp\endcsname{\ensuremath{5}}
\expandafter\def\csname claim@rpm\endcsname{\ensuremath{1000}}
\expandafter\def\csname claim@rpmLo\endcsname{\ensuremath{300}}
\expandafter\def\csname claim@rpmHi\endcsname{\ensuremath{1500}}
\expandafter\def\csname claim@mainSide\endcsname{\ensuremath{256}}
\expandafter\def\csname claim@bigSide\endcsname{\ensuremath{384}}
\expandafter\def\csname claim@seed\endcsname{\ensuremath{2181}}
\expandafter\def\csname claim@frames\endcsname{\ensuremath{59}}
\expandafter\def\csname claim@inputsA\endcsname{\ensuremath{96}}
\expandafter\def\csname claim@inputsAll\endcsname{\ensuremath{120}}
\expandafter\def\csname claim@steps\endcsname{\ensuremath{2400}}
\expandafter\def\csname claim@points\endcsname{\ensuremath{16000}}
\expandafter\def\csname claim@cap\endcsname{\ensuremath{40000}}
\expandafter\def\csname claim@tolerance\endcsname{\ensuremath{3}}
\expandafter\def\csname claim@excl\endcsname{\ensuremath{10}}
\expandafter\def\csname claim@coreCost\endcsname{\ensuremath{209.386}}
\expandafter\def\csname claim@extFactor\endcsname{\ensuremath{1.75}}
\expandafter\def\csname claim@maskCore\endcsname{\ensuremath{9}}
\expandafter\def\csname claim@screenSupport\endcsname{\ensuremath{5}}
\expandafter\def\csname claim@screenPhase\endcsname{\ensuremath{0.8}}
\expandafter\def\csname claim@strideSteps\endcsname{\ensuremath{25}}
\expandafter\def\csname claim@scaleFloor\endcsname{\ensuremath{0.06}}
\expandafter\def\csname claim@sigmaReg\endcsname{\ensuremath{3}}
\expandafter\def\csname claim@eyeBound\endcsname{\ensuremath{3}}
\expandafter\def\csname claim@pairBound\endcsname{\ensuremath{2.5}}
\expandafter\def\csname claim@phaseRidge\endcsname{\ensuremath{0.004}}
\expandafter\def\csname claim@evC\endcsname{\ensuremath{0.20}}
\expandafter\def\csname claim@mode\endcsname{\ensuremath{12}}
\expandafter\def\csname claim@phaseErr\endcsname{\ensuremath{15}}
\expandafter\def\csname claim@foldNom\endcsname{\ensuremath{384}}
\expandafter\def\csname claim@ctShort\endcsname{\ensuremath{3.7}}
\expandafter\def\csname claim@ctLong\endcsname{\ensuremath{6.3}}
\expandafter\def\csname claim@ctSum\endcsname{\ensuremath{600}}
\expandafter\def\csname claim@windows\endcsname{\ensuremath{72}}
\expandafter\def\csname claim@lagOne\endcsname{\ensuremath{0.038}}
\expandafter\def\csname claim@lagTwo\endcsname{\ensuremath{0.076}}
\expandafter\def\csname claim@order\endcsname{\ensuremath{18}}
\expandafter\def\csname claim@lagMax\endcsname{\ensuremath{36}}
\expandafter\def\csname claim@dcErr\endcsname{\ensuremath{85.07}}
\expandafter\def\csname claim@nTransport\endcsname{\ensuremath{288}}
\expandafter\def\csname claim@rightTransport\endcsname{\ensuremath{288}}
\expandafter\def\csname claim@flipTransport\endcsname{\ensuremath{288}}
\expandafter\def\csname claim@abstainTransport\endcsname{\ensuremath{288}}
\expandafter\def\csname claim@shiftRaw\endcsname{\ensuremath{14.28}}
\expandafter\def\csname claim@shiftBlind\endcsname{\ensuremath{24.26}}
\expandafter\def\csname claim@shiftKnown\endcsname{\ensuremath{24.30}}
\expandafter\def\csname claim@cudaPoints\endcsname{\ensuremath{32768}}
\expandafter\def\csname claim@cudaSegments\endcsname{\ensuremath{7}}
\expandafter\def\csname claim@samples\endcsname{\ensuremath{20}}
\expandafter\def\csname claim@cudaSpeed\endcsname{\ensuremath{2.43}}
\expandafter\def\csname claim@cudaMem\endcsname{\ensuremath{58.4}}
\expandafter\def\csname claim@cudaErr\endcsname{\ensuremath{7.80\!\times\!10^{-4}}}
\expandafter\def\csname claim@analyticMs\endcsname{\ensuremath{21.11}}
\expandafter\def\csname claim@discreteMs\endcsname{\ensuremath{51.29}}
\expandafter\def\csname claim@matches\endcsname{\ensuremath{120}}
\expandafter\def\csname claim@events\endcsname{\ensuremath{47511169}}
\expandafter\def\csname claim@diff\endcsname{\ensuremath{11.06}}
\expandafter\def\csname claim@twinFloor\endcsname{\ensuremath{0.0030174}}
\expandafter\def\csname claim@twinBound\endcsname{\ensuremath{25.204}}
\expandafter\def\csname claim@nSeeds\endcsname{\ensuremath{3}}
\expandafter\def\csname claim@mainN\endcsname{\ensuremath{12}}
\expandafter\def\csname claim@stabN\endcsname{\ensuremath{36}}
\expandafter\def\csname claim@secondSeed\endcsname{\ensuremath{3917}}
\expandafter\def\csname claim@thirdSeed\endcsname{\ensuremath{7819}}
\expandafter\def\csname claim@dY\endcsname{\ensuremath{2.75\!\times\!10^{-7}}}
\expandafter\def\csname claim@paramY\endcsname{\ensuremath{2.09\!\times\!10^{-8}}}
\expandafter\def\csname claim@tp\endcsname{\ensuremath{5}}
\expandafter\def\csname claim@fp\endcsname{\ensuremath{5}}
\expandafter\def\csname claim@eligibleU\endcsname{\ensuremath{4784}}
\expandafter\def\csname claim@postU\endcsname{\ensuremath{6}}
\expandafter\def\csname claim@writesU\endcsname{\ensuremath{0}}
\expandafter\def\csname claim@replayEqual\endcsname{\ensuremath{0}}
\expandafter\def\csname claim@screenTime\endcsname{\ensuremath{0.257}}
\expandafter\def\csname claim@runs\endcsname{\ensuremath{67}}
\expandafter\def\csname claim@views\endcsname{\ensuremath{94}}
\expandafter\def\csname claim@scenes\endcsname{\ensuremath{27}}
\expandafter\def\csname claim@archives\endcsname{\ensuremath{198}}
\expandafter\def\csname claim@members\endcsname{\ensuremath{2507}}
\expandafter\def\csname claim@checkpts\endcsname{\ensuremath{178}}
\expandafter\def\csname claim@nPairs\endcsname{\ensuremath{15}}
\expandafter\def\csname claim@replays\endcsname{\ensuremath{5}}
\expandafter\def\csname claim@xSteps\endcsname{\ensuremath{49975}}
\expandafter\def\csname claim@gSteps\endcsname{\ensuremath{49150}}
\expandafter\def\csname claim@nBlocks\endcsname{\ensuremath{3}}
\expandafter\def\csname claim@replayDiff\endcsname{\ensuremath{+0.000395}}
\expandafter\def\csname claim@timingErr\endcsname{\ensuremath{0.475}}
\expandafter\def\csname claim@lo\endcsname{\ensuremath{-0.1025}}
\expandafter\def\csname claim@hi\endcsname{\ensuremath{+0.0019}}
\expandafter\def\csname claim@nDev\endcsname{\ensuremath{5}}
\expandafter\def\csname claim@nPos\endcsname{\ensuremath{5}}
\expandafter\def\csname claim@nNeg\endcsname{\ensuremath{22}}
\expandafter\def\csname claim@j4gt1e6\endcsname{\ensuremath{2.714}}
\expandafter\def\csname claim@j4gt255\endcsname{\ensuremath{0.049978}}
\expandafter\def\csname claim@j4hfrms\endcsname{\ensuremath{2.788\!\times\!10^{-4}}}
\expandafter\def\csname claim@matCover\endcsname{\ensuremath{50}}
\expandafter\def\csname claim@matDrop\endcsname{\ensuremath{10}}
\expandafter\def\csname claim@negativeCover\endcsname{\ensuremath{5}}
\expandafter\def\csname claim@negativeRMS\endcsname{\ensuremath{0.005}}
\expandafter\def\csname claim@frame\endcsname{\ensuremath{30}}
\expandafter\def\csname claim@devSide\endcsname{\ensuremath{128}}
\expandafter\def\csname claim@jcandidatelowJ\endcsname{\ensuremath{+0.933}}
\expandafter\def\csname claim@jcandidatelowmacrodb\endcsname{\ensuremath{31.72}}
\expandafter\def\csname claim@boundlow\endcsname{\ensuremath{21.83}}
\expandafter\def\csname claim@nullJlow\endcsname{\ensuremath{-0.0017}}
\expandafter\def\csname claim@jcandidatehighJ\endcsname{\ensuremath{+0.942}}
\expandafter\def\csname claim@jcandidatehighmacrodb\endcsname{\ensuremath{31.98}}
\expandafter\def\csname claim@boundhigh\endcsname{\ensuremath{21.84}}
\expandafter\def\csname claim@nullJhigh\endcsname{\ensuremath{-0.0026}}
\expandafter\def\csname claim@jGFtimelowJ\endcsname{\ensuremath{-0.021}}
\expandafter\def\csname claim@jGFtimelowmacrodb\endcsname{\ensuremath{21.97}}
\expandafter\def\csname claim@jGFtimehighJ\endcsname{\ensuremath{-0.018}}
\expandafter\def\csname claim@jGFtimehighmacrodb\endcsname{\ensuremath{21.82}}
\expandafter\def\csname claim@jGFsteplowJ\endcsname{\ensuremath{-0.009}}
\expandafter\def\csname claim@jGFsteplowmacrodb\endcsname{\ensuremath{21.94}}
\expandafter\def\csname claim@jGFstephighJ\endcsname{\ensuremath{-0.009}}
\expandafter\def\csname claim@jGFstephighmacrodb\endcsname{\ensuremath{21.79}}
\expandafter\def\csname claim@jneutrallowJ\endcsname{\ensuremath{-0.009}}
\expandafter\def\csname claim@jneutrallowmacrodb\endcsname{\ensuremath{21.94}}
\expandafter\def\csname claim@jneutralhighJ\endcsname{\ensuremath{-0.009}}
\expandafter\def\csname claim@jneutralhighmacrodb\endcsname{\ensuremath{21.79}}
\expandafter\def\csname claim@jreverselowJ\endcsname{\ensuremath{-0.936}}
\expandafter\def\csname claim@jreverselowmacrodb\endcsname{\ensuremath{16.45}}
\expandafter\def\csname claim@jreversehighJ\endcsname{\ensuremath{-0.946}}
\expandafter\def\csname claim@jreversehighmacrodb\endcsname{\ensuremath{16.38}}
\expandafter\def\csname claim@jrotate90lowJ\endcsname{\ensuremath{+0.001}}
\expandafter\def\csname claim@jrotate90lowmacrodb\endcsname{\ensuremath{19.29}}
\expandafter\def\csname claim@jrotate90highJ\endcsname{\ensuremath{-0.002}}
\expandafter\def\csname claim@jrotate90highmacrodb\endcsname{\ensuremath{19.19}}
\expandafter\def\csname claim@jplanelowJ\endcsname{\ensuremath{-0.009}}
\expandafter\def\csname claim@jplanelowmacrodb\endcsname{\ensuremath{21.94}}
\expandafter\def\csname claim@jplanehighJ\endcsname{\ensuremath{-0.008}}
\expandafter\def\csname claim@jplanehighmacrodb\endcsname{\ensuremath{21.79}}
\expandafter\def\csname claim@jnocarrierlowJ\endcsname{\ensuremath{-0.003}}
\expandafter\def\csname claim@jnocarrierlowmacrodb\endcsname{\ensuremath{22.06}}
\expandafter\def\csname claim@jnocarrierhighJ\endcsname{\ensuremath{-0.002}}
\expandafter\def\csname claim@jnocarrierhighmacrodb\endcsname{\ensuremath{21.90}}
\expandafter\def\csname claim@jwrongphaselowJ\endcsname{\ensuremath{-0.009}}
\expandafter\def\csname claim@jwrongphaselowmacrodb\endcsname{\ensuremath{21.94}}
\expandafter\def\csname claim@jwrongphasehighJ\endcsname{\ensuremath{-0.009}}
\expandafter\def\csname claim@jwrongphasehighmacrodb\endcsname{\ensuremath{21.78}}
\expandafter\def\csname claim@jfixedwronglowJ\endcsname{\ensuremath{-0.930}}
\expandafter\def\csname claim@jfixedwronglowmacrodb\endcsname{\ensuremath{16.60}}
\expandafter\def\csname claim@jfixedwronghighJ\endcsname{\ensuremath{-0.941}}
\expandafter\def\csname claim@jfixedwronghighmacrodb\endcsname{\ensuremath{16.52}}
\expandafter\def\csname claim@cellCZ03low\endcsname{\ensuremath{+1.002}}
\expandafter\def\csname claim@cellPZ03low\endcsname{\ensuremath{30.23}}
\expandafter\def\csname claim@cellCZ03high\endcsname{\ensuremath{+1.037}}
\expandafter\def\csname claim@cellPZ03high\endcsname{\ensuremath{31.34}}
\expandafter\def\csname claim@cellCY01low\endcsname{\ensuremath{-0.989}}
\expandafter\def\csname claim@cellPY01low\endcsname{\ensuremath{29.83}}
\expandafter\def\csname claim@cellCY01high\endcsname{\ensuremath{-1.032}}
\expandafter\def\csname claim@cellPY01high\endcsname{\ensuremath{30.87}}
\expandafter\def\csname claim@cellCY02low\endcsname{\ensuremath{-0.872}}
\expandafter\def\csname claim@cellPY02low\endcsname{\ensuremath{33.55}}
\expandafter\def\csname claim@cellCY02high\endcsname{\ensuremath{-0.852}}
\expandafter\def\csname claim@cellPY02high\endcsname{\ensuremath{32.94}}
\expandafter\def\csname claim@cellCY03low\endcsname{\ensuremath{+0.870}}
\expandafter\def\csname claim@cellPY03low\endcsname{\ensuremath{33.26}}
\expandafter\def\csname claim@cellCY03high\endcsname{\ensuremath{+0.848}}
\expandafter\def\csname claim@cellPY03high\endcsname{\ensuremath{32.78}}
\expandafter\def\csname claim@covP0low\endcsname{\ensuremath{100.0}}
\expandafter\def\csname claim@redP0low\endcsname{\ensuremath{72.0}}
\expandafter\def\csname claim@diffP0low\endcsname{\ensuremath{-0.0575}}
\expandafter\def\csname claim@lowerP0low\endcsname{\ensuremath{2.24}}
\expandafter\def\csname claim@covP0high\endcsname{\ensuremath{100.0}}
\expandafter\def\csname claim@redP0high\endcsname{\ensuremath{78.3}}
\expandafter\def\csname claim@diffP0high\endcsname{\ensuremath{-0.0606}}
\expandafter\def\csname claim@lowerP0high\endcsname{\ensuremath{0.31}}
\expandafter\def\csname claim@covP2low\endcsname{\ensuremath{0.0}}
\expandafter\def\csname claim@diffP2low\endcsname{\ensuremath{+0.0000}}
\expandafter\def\csname claim@lowerP2low\endcsname{\ensuremath{0.00}}
\expandafter\def\csname claim@covP2high\endcsname{\ensuremath{0.0}}
\expandafter\def\csname claim@diffP2high\endcsname{\ensuremath{+0.0000}}
\expandafter\def\csname claim@lowerP2high\endcsname{\ensuremath{0.00}}
\expandafter\def\csname claim@covP4low\endcsname{\ensuremath{0.0}}
\expandafter\def\csname claim@diffP4low\endcsname{\ensuremath{+0.0000}}
\expandafter\def\csname claim@lowerP4low\endcsname{\ensuremath{0.00}}
\expandafter\def\csname claim@covP4high\endcsname{\ensuremath{0.0}}
\expandafter\def\csname claim@diffP4high\endcsname{\ensuremath{+0.0000}}
\expandafter\def\csname claim@lowerP4high\endcsname{\ensuremath{0.00}}
\expandafter\def\csname claim@ordinarygpsnr\endcsname{\ensuremath{30.4162}}
\expandafter\def\csname claim@ordinaryxpsnr\endcsname{\ensuremath{30.3692}}
\expandafter\def\csname claim@ordinarydeltapsnr\endcsname{\ensuremath{-0.04702}}
\expandafter\def\csname claim@ordinaryglpips\endcsname{\ensuremath{0.039130}}
\expandafter\def\csname claim@ordinaryxlpips\endcsname{\ensuremath{0.039221}}
\expandafter\def\csname claim@ordinarydeltalpips\endcsname{\ensuremath{+9.19\!\times\!10^{-5}}}
\expandafter\def\csname claim@ordinarygYmae\endcsname{\ensuremath{0.029486}}
\expandafter\def\csname claim@ordinaryxYmae\endcsname{\ensuremath{0.029535}}
\expandafter\def\csname claim@ordinarydeltaYmae\endcsname{\ensuremath{+4.88\!\times\!10^{-5}}}
\expandafter\def\csname claim@ordinarygYhf3mae\endcsname{\ensuremath{0.023267}}
\expandafter\def\csname claim@ordinaryxYhf3mae\endcsname{\ensuremath{0.023297}}
\expandafter\def\csname claim@ordinarydeltaYhf3mae\endcsname{\ensuremath{+3.00\!\times\!10^{-5}}}
\expandafter\def\csname claim@ordinarygChf3mae\endcsname{\ensuremath{0.009298}}
\expandafter\def\csname claim@ordinaryxChf3mae\endcsname{\ensuremath{0.009288}}
\expandafter\def\csname claim@ordinarydeltaChf3mae\endcsname{\ensuremath{-9.99\!\times\!10^{-6}}}
\expandafter\def\csname claim@objA01g.psnr\endcsname{\ensuremath{32.541}}
\expandafter\def\csname claim@objA01x.psnr\endcsname{\ensuremath{32.565}}
\expandafter\def\csname claim@objA01delta.psnr\endcsname{\ensuremath{+0.025}}
\expandafter\def\csname claim@objA01delta.lpips\endcsname{\ensuremath{+2.40\!\times\!10^{-4}}}
\expandafter\def\csname claim@objA02g.psnr\endcsname{\ensuremath{27.464}}
\expandafter\def\csname claim@objA02x.psnr\endcsname{\ensuremath{27.424}}
\expandafter\def\csname claim@objA02delta.psnr\endcsname{\ensuremath{-0.039}}
\expandafter\def\csname claim@objA02delta.lpips\endcsname{\ensuremath{+8.62\!\times\!10^{-5}}}
\expandafter\def\csname claim@objRg.psnr\endcsname{\ensuremath{31.225}}
\expandafter\def\csname claim@objRx.psnr\endcsname{\ensuremath{31.151}}
\expandafter\def\csname claim@objRdelta.psnr\endcsname{\ensuremath{-0.074}}
\expandafter\def\csname claim@objRdelta.lpips\endcsname{\ensuremath{+1.04\!\times\!10^{-4}}}
\expandafter\def\csname claim@objH01g.psnr\endcsname{\ensuremath{32.137}}
\expandafter\def\csname claim@objH01x.psnr\endcsname{\ensuremath{31.991}}
\expandafter\def\csname claim@objH01delta.psnr\endcsname{\ensuremath{-0.146}}
\expandafter\def\csname claim@objH01delta.lpips\endcsname{\ensuremath{+4.70\!\times\!10^{-5}}}
\expandafter\def\csname claim@objH02g.psnr\endcsname{\ensuremath{28.714}}
\expandafter\def\csname claim@objH02x.psnr\endcsname{\ensuremath{28.714}}
\expandafter\def\csname claim@objH02delta.psnr\endcsname{\ensuremath{-0.000}}
\expandafter\def\csname claim@objH02delta.lpips\endcsname{\ensuremath{-1.79\!\times\!10^{-5}}}
\expandafter\def\csname claim@stress2carriers\endcsname{\ensuremath{31.5}}
\expandafter\def\csname claim@stress2tails\endcsname{\ensuremath{88.3}}
\expandafter\def\csname claim@stress2deltapsnr\endcsname{\ensuremath{-0.357}}
\expandafter\def\csname claim@stress3carriers\endcsname{\ensuremath{34.9}}
\expandafter\def\csname claim@stress3tails\endcsname{\ensuremath{108.2}}
\expandafter\def\csname claim@stress3deltapsnr\endcsname{\ensuremath{-0.636}}
\expandafter\def\csname claim@stress4carriers\endcsname{\ensuremath{23.6}}
\expandafter\def\csname claim@stress4tails\endcsname{\ensuremath{121.5}}
\expandafter\def\csname claim@stress4deltapsnr\endcsname{\ensuremath{-1.074}}
\expandafter\def\csname claim@stress5carriers\endcsname{\ensuremath{21.9}}
\expandafter\def\csname claim@stress5tails\endcsname{\ensuremath{118.5}}
\expandafter\def\csname claim@stress5deltapsnr\endcsname{\ensuremath{-0.821}}
\expandafter\def\csname claim@stress6carriers\endcsname{\ensuremath{4.1}}
\expandafter\def\csname claim@stress6tails\endcsname{\ensuremath{37.6}}
\expandafter\def\csname claim@stress6deltapsnr\endcsname{\ensuremath{+2.228}}
\expandafter\def\csname claim@stress7carriers\endcsname{\ensuremath{4.2}}
\expandafter\def\csname claim@stress7tails\endcsname{\ensuremath{25.3}}
\expandafter\def\csname claim@stress7deltapsnr\endcsname{\ensuremath{+0.061}}
\expandafter\def\csname claim@geoH02Carve2\endcsname{\ensuremath{19.04}}
\expandafter\def\csname claim@geoH02Carve3\endcsname{\ensuremath{15.38}}
\expandafter\def\csname claim@geoH02Carve6\endcsname{\ensuremath{34.8}}
\expandafter\def\csname claim@geoH02Carve8\endcsname{\ensuremath{7.7}}
\expandafter\def\csname claim@geoH021R2\endcsname{\ensuremath{28.57}}
\expandafter\def\csname claim@geoH021R3\endcsname{\ensuremath{26.94}}
\expandafter\def\csname claim@geoH021R6\endcsname{\ensuremath{78.6}}
\expandafter\def\csname claim@geoH021R8\endcsname{\ensuremath{22.5}}
\expandafter\def\csname claim@geoH02Fixed2\endcsname{\ensuremath{28.48}}
\expandafter\def\csname claim@geoH02Fixed3\endcsname{\ensuremath{27.01}}
\expandafter\def\csname claim@geoH02Fixed6\endcsname{\ensuremath{77.7}}
\expandafter\def\csname claim@geoH02Fixed8\endcsname{\ensuremath{20.4}}
\expandafter\def\csname claim@geoA02Carve2\endcsname{\ensuremath{27.29}}
\expandafter\def\csname claim@geoA02Carve3\endcsname{\ensuremath{24.46}}
\expandafter\def\csname claim@geoA02Carve6\endcsname{\ensuremath{57.1}}
\expandafter\def\csname claim@geoA02Carve8\endcsname{\ensuremath{23.4}}
\expandafter\def\csname claim@geoA021R2\endcsname{\ensuremath{26.68}}
\expandafter\def\csname claim@geoA021R3\endcsname{\ensuremath{24.73}}
\expandafter\def\csname claim@geoA021R6\endcsname{\ensuremath{70.9}}
\expandafter\def\csname claim@geoA021R8\endcsname{\ensuremath{24.9}}
\expandafter\def\csname claim@geoA02Fixed2\endcsname{\ensuremath{26.91}}
\expandafter\def\csname claim@geoA02Fixed3\endcsname{\ensuremath{24.44}}
\expandafter\def\csname claim@geoA02Fixed6\endcsname{\ensuremath{57.0}}
\expandafter\def\csname claim@geoA02Fixed8\endcsname{\ensuremath{23.2}}
\expandafter\def\csname claim@geoZ03Carve2\endcsname{\ensuremath{27.87}}
\expandafter\def\csname claim@geoZ03Carve3\endcsname{\ensuremath{24.57}}
\expandafter\def\csname claim@geoZ03Carve6\endcsname{\ensuremath{69.2}}
\expandafter\def\csname claim@geoZ03Carve8\endcsname{\ensuremath{15.4}}
\expandafter\def\csname claim@geoZ031R2\endcsname{\ensuremath{29.22}}
\expandafter\def\csname claim@geoZ031R3\endcsname{\ensuremath{25.31}}
\expandafter\def\csname claim@geoZ031R6\endcsname{\ensuremath{95.3}}
\expandafter\def\csname claim@geoZ031R8\endcsname{\ensuremath{5.4}}
\expandafter\def\csname claim@geoZ03Fixed2\endcsname{\ensuremath{28.73}}
\expandafter\def\csname claim@geoZ03Fixed3\endcsname{\ensuremath{25.10}}
\expandafter\def\csname claim@geoZ03Fixed6\endcsname{\ensuremath{51.5}}
\expandafter\def\csname claim@geoZ03Fixed8\endcsname{\ensuremath{5.4}}
\expandafter\def\csname claim@geoA01Carve2\endcsname{\ensuremath{28.09}}
\expandafter\def\csname claim@geoA01Carve3\endcsname{\ensuremath{21.68}}
\expandafter\def\csname claim@geoA01Carve6\endcsname{\ensuremath{86.0}}
\expandafter\def\csname claim@geoA01Carve8\endcsname{\ensuremath{14.8}}
\expandafter\def\csname claim@geoA011R2\endcsname{\ensuremath{28.02}}
\expandafter\def\csname claim@geoA011R3\endcsname{\ensuremath{21.62}}
\expandafter\def\csname claim@geoA011R6\endcsname{\ensuremath{83.4}}
\expandafter\def\csname claim@geoA011R8\endcsname{\ensuremath{17.3}}
\expandafter\def\csname claim@geoRCarve2\endcsname{\ensuremath{28.72}}
\expandafter\def\csname claim@geoRCarve3\endcsname{\ensuremath{21.06}}
\expandafter\def\csname claim@geoRCarve6\endcsname{\ensuremath{76.2}}
\expandafter\def\csname claim@geoRCarve8\endcsname{\ensuremath{5.5}}
\expandafter\def\csname claim@geoR1R2\endcsname{\ensuremath{28.65}}
\expandafter\def\csname claim@geoR1R3\endcsname{\ensuremath{20.83}}
\expandafter\def\csname claim@geoR1R6\endcsname{\ensuremath{83.4}}
\expandafter\def\csname claim@geoR1R8\endcsname{\ensuremath{6.5}}
\expandafter\def\csname claim@geoH01Carve2\endcsname{\ensuremath{28.11}}
\expandafter\def\csname claim@geoH01Carve3\endcsname{\ensuremath{21.83}}
\expandafter\def\csname claim@geoH01Carve6\endcsname{\ensuremath{73.8}}
\expandafter\def\csname claim@geoH01Carve8\endcsname{\ensuremath{14.5}}
\expandafter\def\csname claim@geoH011R2\endcsname{\ensuremath{28.06}}
\expandafter\def\csname claim@geoH011R3\endcsname{\ensuremath{21.68}}
\expandafter\def\csname claim@geoH011R6\endcsname{\ensuremath{75.2}}
\expandafter\def\csname claim@geoH011R8\endcsname{\ensuremath{18.9}}
\expandafter\def\csname claim@ctP0fixedRGB\endcsname{\ensuremath{24.62}}
\expandafter\def\csname claim@ctP0varRGB\endcsname{\ensuremath{26.77}}
\expandafter\def\csname claim@ctP0timePlaceboRGB\endcsname{\ensuremath{24.64}}
\expandafter\def\csname claim@ctP0fixedBoth\endcsname{\ensuremath{27.04}}
\expandafter\def\csname claim@ctP0varBoth\endcsname{\ensuremath{30.68}}
\expandafter\def\csname claim@ctP0varShiftEv\endcsname{\ensuremath{30.69}}
\expandafter\def\csname claim@ctP1fixedRGB\endcsname{\ensuremath{27.06}}
\expandafter\def\csname claim@ctP1varRGB\endcsname{\ensuremath{27.12}}
\expandafter\def\csname claim@ctP1timePlaceboRGB\endcsname{\ensuremath{27.08}}
\expandafter\def\csname claim@ctP1fixedBoth\endcsname{\ensuremath{30.82}}
\expandafter\def\csname claim@ctP1varBoth\endcsname{\ensuremath{30.51}}
\expandafter\def\csname claim@ctP1varShiftEv\endcsname{\ensuremath{30.50}}
\expandafter\def\csname claim@ctP2fixedRGB\endcsname{\ensuremath{24.75}}
\expandafter\def\csname claim@ctP2varRGB\endcsname{\ensuremath{26.84}}
\expandafter\def\csname claim@ctP2timePlaceboRGB\endcsname{\ensuremath{24.75}}
\expandafter\def\csname claim@ctP2fixedBoth\endcsname{\ensuremath{26.86}}
\expandafter\def\csname claim@ctP2varBoth\endcsname{\ensuremath{30.59}}
\expandafter\def\csname claim@ctP2varShiftEv\endcsname{\ensuremath{30.62}}
\expandafter\def\csname claim@ctP3fixedRGB\endcsname{\ensuremath{27.01}}
\expandafter\def\csname claim@ctP3varRGB\endcsname{\ensuremath{27.06}}
\expandafter\def\csname claim@ctP3timePlaceboRGB\endcsname{\ensuremath{27.05}}
\expandafter\def\csname claim@ctP3fixedBoth\endcsname{\ensuremath{30.77}}
\expandafter\def\csname claim@ctP3varBoth\endcsname{\ensuremath{30.43}}
\expandafter\def\csname claim@ctP3varShiftEv\endcsname{\ensuremath{30.44}}
\expandafter\def\csname claim@ctP4fixedRGB\endcsname{\ensuremath{26.18}}
\expandafter\def\csname claim@ctP4varRGB\endcsname{\ensuremath{27.44}}
\expandafter\def\csname claim@ctP4timePlaceboRGB\endcsname{\ensuremath{26.17}}
\expandafter\def\csname claim@ctP4fixedBoth\endcsname{\ensuremath{27.00}}
\expandafter\def\csname claim@ctP4varBoth\endcsname{\ensuremath{28.00}}
\expandafter\def\csname claim@ctP4varShiftEv\endcsname{\ensuremath{27.99}}
\expandafter\def\csname claim@ctP5fixedRGB\endcsname{\ensuremath{27.88}}
\expandafter\def\csname claim@ctP5varRGB\endcsname{\ensuremath{27.95}}
\expandafter\def\csname claim@ctP5timePlaceboRGB\endcsname{\ensuremath{27.91}}
\expandafter\def\csname claim@ctP5fixedBoth\endcsname{\ensuremath{26.51}}
\expandafter\def\csname claim@ctP5varBoth\endcsname{\ensuremath{26.51}}
\expandafter\def\csname claim@ctP5varShiftEv\endcsname{\ensuremath{26.52}}
\expandafter\def\csname claim@rigR\endcsname{\ensuremath{15}}
\expandafter\def\csname claim@rigH\endcsname{\ensuremath{18}}
\expandafter\def\csname claim@rigAz\endcsname{\ensuremath{25}}
\expandafter\def\csname claim@minClock\endcsname{\ensuremath{310}}
\expandafter\def\csname claim@rigTilt\endcsname{\ensuremath{2.8}}
\expandafter\def\csname claim@rigMove\endcsname{\ensuremath{1.9}}
\expandafter\def\csname claim@dur\endcsname{\ensuremath{0.952}}
\expandafter\def\csname claim@accStart\endcsname{\ensuremath{0.10}}
\expandafter\def\csname claim@decStart\endcsname{\ensuremath{0.60}}
\expandafter\def\csname claim@rampLen\endcsname{\ensuremath{0.30}}
\expandafter\def\csname claim@shiftPlus\endcsname{\ensuremath{0.14}}
\expandafter\def\csname claim@shiftMinus\endcsname{\ensuremath{0.26}}
\expandafter\def\csname claim@shiftSpatial\endcsname{\ensuremath{0.15}}
\expandafter\def\csname claim@shiftHot\endcsname{\ensuremath{0.001}}
\expandafter\def\csname claim@shiftDead\endcsname{\ensuremath{100}}
\expandafter\def\csname claim@shiftTau\endcsname{\ensuremath{150}}
\expandafter\def\csname claim@shiftCap\endcsname{\ensuremath{0.60}}
\expandafter\def\csname claim@shiftErr\endcsname{\ensuremath{0.8}}
\expandafter\def\csname claim@shiftClk\endcsname{\ensuremath{500}}
\expandafter\def\csname claim@shiftPpm\endcsname{\ensuremath{100}}
\expandafter\def\csname claim@shiftRoll\endcsname{\ensuremath{3000}}
\expandafter\def\csname claim@shiftGamma\endcsname{\ensuremath{2.2}}
\expandafter\def\csname claim@shiftRead\endcsname{\ensuremath{5}}
\expandafter\def\csname claim@shiftGain\endcsname{\ensuremath{1024}}
\expandafter\def\csname claim@shiftBits\endcsname{\ensuremath{8}}
\expandafter\def\csname claim@shiftR\endcsname{\ensuremath{0.36}}
\expandafter\def\csname claim@shiftG\endcsname{\ensuremath{0.48}}
\expandafter\def\csname claim@shiftB\endcsname{\ensuremath{0.16}}
\expandafter\def\csname claim@rankRatio\endcsname{\ensuremath{0.05}}
\expandafter\def\csname claim@rankRes\endcsname{\ensuremath{0.10}}
\expandafter\def\csname claim@rankStd\endcsname{\ensuremath{0.012}}
\expandafter\def\csname claim@rankDrift\endcsname{\ensuremath{0.18}}
\expandafter\def\csname claim@keepD\endcsname{\ensuremath{0.065}}
\expandafter\def\csname claim@passD\endcsname{\ensuremath{0.30}}
\expandafter\def\csname claim@ordD\endcsname{\ensuremath{7}}
\expandafter\def\csname claim@splitD\endcsname{\ensuremath{20}}
\expandafter\def\csname claim@energyEv\endcsname{\ensuremath{0.075}}
\expandafter\def\csname claim@relEv\endcsname{\ensuremath{0.35}}
\expandafter\def\csname claim@relOff\endcsname{\ensuremath{0.008}}
\expandafter\def\csname claim@stepMax\endcsname{\ensuremath{5}}
\expandafter\def\csname claim@prior\endcsname{\ensuremath{32}}
\expandafter\def\csname claim@rw\endcsname{\ensuremath{0.2126}}
\expandafter\def\csname claim@gw\endcsname{\ensuremath{0.7152}}
\expandafter\def\csname claim@bw\endcsname{\ensuremath{0.0722}}
\expandafter\def\csname claim@fitOrder\endcsname{\ensuremath{16}}
\expandafter\def\csname claim@quadNodes\endcsname{\ensuremath{16}}
\expandafter\def\csname claim@compactWidth\endcsname{\ensuremath{0.002}}
\expandafter\def\csname claim@coverStart\endcsname{\ensuremath{0.65}}
\expandafter\def\csname claim@coverSpan\endcsname{\ensuremath{0.30}}
\expandafter\def\csname claim@leakage\endcsname{\ensuremath{2}}
\expandafter\def\csname claim@gapMin\endcsname{\ensuremath{0.01}}
\expandafter\def\csname claim@nVote\endcsname{\ensuremath{32}}
\expandafter\def\csname claim@votes\endcsname{\ensuremath{3}}
\expandafter\def\csname claim@pEarly\endcsname{\ensuremath{0.10}}
\expandafter\def\csname claim@pLate\endcsname{\ensuremath{0.90}}
\expandafter\def\csname claim@nSil\endcsname{\ensuremath{30}}
\expandafter\def\csname claim@writeIter\endcsname{\ensuremath{42}}
\expandafter\def\csname claim@writeWeight\endcsname{\ensuremath{5.0}}
\expandafter\def\csname claim@writeRidge\endcsname{\ensuremath{0.005}}
\expandafter\def\csname claim@useTrace\endcsname{\ensuremath{0.80}}
\expandafter\def\csname claim@pFloor\endcsname{\ensuremath{0.02}}
\expandafter\def\csname claim@logTail\endcsname{\ensuremath{0.048}}
\expandafter\def\csname claim@radEps\endcsname{\ensuremath{0.008}}
\expandafter\def\csname claim@logEps\endcsname{\ensuremath{0.094}}
\expandafter\def\csname claim@weightShort\endcsname{\ensuremath{0.05}}
\expandafter\def\csname claim@weightFull\endcsname{\ensuremath{0.95}}
\expandafter\def\csname claim@budgetFlux\endcsname{\ensuremath{2.4}}
\expandafter\def\csname claim@budgetScalar\endcsname{\ensuremath{0.90}}
\expandafter\def\csname claim@capFlux\endcsname{\ensuremath{0.5}}
\expandafter\def\csname claim@radiusMax\endcsname{\ensuremath{0.20}}
\expandafter\def\csname claim@powerMin\endcsname{\ensuremath{0.025}}
\expandafter\def\csname claim@magMax\endcsname{\ensuremath{0.85}}
\expandafter\def\csname claim@weakAtt\endcsname{\ensuremath{0.26}}
\expandafter\def\csname claim@weakMin\endcsname{\ensuremath{7}}
\expandafter\def\csname claim@weakFrac\endcsname{\ensuremath{0.12}}
\expandafter\def\csname claim@phaseBias\endcsname{\ensuremath{0.48}}
\expandafter\def\csname claim@pairAlpha\endcsname{\ensuremath{0.80}}
\expandafter\def\csname claim@evalOrder\endcsname{\ensuremath{18}}
\expandafter\def\csname claim@sigmaDiv\endcsname{\ensuremath{20}}
\expandafter\def\csname claim@rayRatio\endcsname{\ensuremath{0.115}}
\expandafter\def\csname claim@rayMass\endcsname{\ensuremath{0.04}}
\expandafter\def\csname claim@rayPair\endcsname{\ensuremath{0.02}}
\expandafter\def\csname claim@rayEps\endcsname{\ensuremath{10^{-6}}}
\expandafter\def\csname claim@dominant\endcsname{\ensuremath{0.60}}
\expandafter\def\csname claim@coherence\endcsname{\ensuremath{0.56}}
\expandafter\def\csname claim@duty\endcsname{\ensuremath{0.12}}
\expandafter\def\csname claim@rMin\endcsname{\ensuremath{163496}}
\expandafter\def\csname claim@rMax\endcsname{\ensuremath{170287}}
\expandafter\def\csname claim@rgbProbe\endcsname{\ensuremath{64}}
\expandafter\def\csname claim@tiny\endcsname{\ensuremath{10^{-6}}}
\expandafter\def\csname claim@unit\endcsname{\ensuremath{1/255}}
\expandafter\def\csname claim@gpu\endcsname{\ensuremath{4090}}
\expandafter\def\csname claim@nominal\endcsname{\ensuremath{16}}
\expandafter\def\csname claim@tube\endcsname{\ensuremath{3}}
\expandafter\def\csname claim@kernelGpu\endcsname{\ensuremath{5060}}
\expandafter\def\csname claim@gradN\endcsname{\ensuremath{64}}
\expandafter\def\csname claim@gradMax\endcsname{\ensuremath{7.747\!\times\!10^{-9}}}
\expandafter\def\csname claim@mainRows\endcsname{\ensuremath{576}}
\expandafter\def\csname claim@stressRows\endcsname{\ensuremath{72}}
\expandafter\def\csname claim@largeRows\endcsname{\ensuremath{12}}
\expandafter\def\csname claim@totalRows\endcsname{\ensuremath{660}}
\expandafter\def\csname claim@minOrbit\endcsname{\ensuremath{23.43}}
\expandafter\def\csname claim@lqElev\endcsname{\ensuremath{17}}
\expandafter\def\csname claim@hqElev\endcsname{\ensuremath{59}}
\expandafter\def\csname claim@maxClock\endcsname{\ensuremath{720}}
\expandafter\def\csname claim@tolMM\endcsname{\ensuremath{2}}
\expandafter\def\csname claim@rot90\endcsname{\ensuremath{90}}
\expandafter\def\csname claim@finalW3RcandidateMAINnstdseed\endcsname{\ensuremath{24/24}}
\expandafter\def\csname claim@finalW3RcandidateMAINpsnrstdseed\endcsname{\ensuremath{31.05}}
\expandafter\def\csname claim@finalW3RcandidateMAINfgpsnrstdseed\endcsname{\ensuremath{29.40}}
\expandafter\def\csname claim@finalW3RcandidateMAINssimstdseed\endcsname{\ensuremath{0.9683}}
\expandafter\def\csname claim@finalW3RcandidateMAINlpipsstdseed\endcsname{\ensuremath{0.0235}}
\expandafter\def\csname claim@finalW3RcandidateMAINsecondsstdseed\endcsname{\ensuremath{360.4}}
\expandafter\def\csname claim@finalW3RGFtimeMAINnstdseed\endcsname{\ensuremath{24/24}}
\expandafter\def\csname claim@finalW3RGFtimeMAINpsnrstdseed\endcsname{\ensuremath{31.30}}
\expandafter\def\csname claim@finalW3RGFtimeMAINfgpsnrstdseed\endcsname{\ensuremath{29.62}}
\expandafter\def\csname claim@finalW3RGFtimeMAINssimstdseed\endcsname{\ensuremath{0.9700}}
\expandafter\def\csname claim@finalW3RGFtimeMAINlpipsstdseed\endcsname{\ensuremath{0.0219}}
\expandafter\def\csname claim@finalW3RGFtimeMAINsecondsstdseed\endcsname{\ensuremath{360.3}}
\expandafter\def\csname claim@finalW3RGFstepMAINnstdseed\endcsname{\ensuremath{24/24}}
\expandafter\def\csname claim@finalW3RGFstepMAINpsnrstdseed\endcsname{\ensuremath{31.05}}
\expandafter\def\csname claim@finalW3RGFstepMAINfgpsnrstdseed\endcsname{\ensuremath{29.40}}
\expandafter\def\csname claim@finalW3RGFstepMAINssimstdseed\endcsname{\ensuremath{0.9683}}
\expandafter\def\csname claim@finalW3RGFstepMAINlpipsstdseed\endcsname{\ensuremath{0.0235}}
\expandafter\def\csname claim@finalW3RGFstepMAINsecondsstdseed\endcsname{\ensuremath{325.1}}
\expandafter\def\csname claim@finalW3RFtimeMAINnstdseed\endcsname{\ensuremath{24/24}}
\expandafter\def\csname claim@finalW3RFtimeMAINpsnrstdseed\endcsname{\ensuremath{28.80}}
\expandafter\def\csname claim@finalW3RFtimeMAINfgpsnrstdseed\endcsname{\ensuremath{26.48}}
\expandafter\def\csname claim@finalW3RFtimeMAINssimstdseed\endcsname{\ensuremath{0.9502}}
\expandafter\def\csname claim@finalW3RFtimeMAINlpipsstdseed\endcsname{\ensuremath{0.0487}}
\expandafter\def\csname claim@finalW3RFtimeMAINsecondsstdseed\endcsname{\ensuremath{360.4}}
\expandafter\def\csname claim@finalW3RStimeMAINnstdseed\endcsname{\ensuremath{24/24}}
\expandafter\def\csname claim@finalW3RStimeMAINpsnrstdseed\endcsname{\ensuremath{28.45}}
\expandafter\def\csname claim@finalW3RStimeMAINfgpsnrstdseed\endcsname{\ensuremath{25.65}}
\expandafter\def\csname claim@finalW3RStimeMAINssimstdseed\endcsname{\ensuremath{0.9447}}
\expandafter\def\csname claim@finalW3RStimeMAINlpipsstdseed\endcsname{\ensuremath{0.0522}}
\expandafter\def\csname claim@finalW3RStimeMAINsecondsstdseed\endcsname{\ensuremath{360.5}}
\expandafter\def\csname claim@finalW3RRGBonlyMAINnstdseed\endcsname{\ensuremath{24/24}}
\expandafter\def\csname claim@finalW3RRGBonlyMAINpsnrstdseed\endcsname{\ensuremath{25.97}}
\expandafter\def\csname claim@finalW3RRGBonlyMAINfgpsnrstdseed\endcsname{\ensuremath{22.75}}
\expandafter\def\csname claim@finalW3RRGBonlyMAINssimstdseed\endcsname{\ensuremath{0.9127}}
\expandafter\def\csname claim@finalW3RRGBonlyMAINlpipsstdseed\endcsname{\ensuremath{0.0541}}
\expandafter\def\csname claim@finalW3RRGBonlyMAINsecondsstdseed\endcsname{\ensuremath{360.4}}
\expandafter\def\csname claim@finalW4EDIMAINnstdseed\endcsname{\ensuremath{24/24}}
\expandafter\def\csname claim@finalW4EDIMAINpsnrstdseed\endcsname{\ensuremath{13.90}}
\expandafter\def\csname claim@finalW4EDIMAINfgpsnrstdseed\endcsname{\ensuremath{7.41}}
\expandafter\def\csname claim@finalW4EDIMAINssimstdseed\endcsname{\ensuremath{0.7949}}
\expandafter\def\csname claim@finalW4EDIMAINlpipsstdseed\endcsname{\ensuremath{0.3152}}
\expandafter\def\csname claim@finalW4EDIMAINsecondsstdseed\endcsname{\ensuremath{474.7}}
\expandafter\def\csname claim@finalW4BADMAINnstdseed\endcsname{\ensuremath{24/24}}
\expandafter\def\csname claim@finalW4BADMAINpsnrstdseed\endcsname{\ensuremath{16.52}}
\expandafter\def\csname claim@finalW4BADMAINfgpsnrstdseed\endcsname{\ensuremath{10.88}}
\expandafter\def\csname claim@finalW4BADMAINssimstdseed\endcsname{\ensuremath{0.7804}}
\expandafter\def\csname claim@finalW4BADMAINlpipsstdseed\endcsname{\ensuremath{0.1979}}
\expandafter\def\csname claim@finalW4BADMAINsecondsstdseed\endcsname{\ensuremath{2044.8}}
\expandafter\def\csname claim@finalW4EDMAINnstdseed\endcsname{\ensuremath{24/24}}
\expandafter\def\csname claim@finalW4EDMAINpsnrstdseed\endcsname{\ensuremath{25.96}}
\expandafter\def\csname claim@finalW4EDMAINfgpsnrstdseed\endcsname{\ensuremath{21.88}}
\expandafter\def\csname claim@finalW4EDMAINssimstdseed\endcsname{\ensuremath{0.9094}}
\expandafter\def\csname claim@finalW4EDMAINlpipsstdseed\endcsname{\ensuremath{0.0707}}
\expandafter\def\csname claim@finalW4EDMAINsecondsstdseed\endcsname{\ensuremath{1449.7}}
\expandafter\def\csname claim@finalW4EVMAINnstdseed\endcsname{\ensuremath{24/24}}
\expandafter\def\csname claim@finalW4EVMAINpsnrstdseed\endcsname{\ensuremath{17.01}}
\expandafter\def\csname claim@finalW4EVMAINfgpsnrstdseed\endcsname{\ensuremath{11.90}}
\expandafter\def\csname claim@finalW4EVMAINssimstdseed\endcsname{\ensuremath{0.7411}}
\expandafter\def\csname claim@finalW4EVMAINlpipsstdseed\endcsname{\ensuremath{0.2900}}
\expandafter\def\csname claim@finalW4EVMAINsecondsstdseed\endcsname{\ensuremath{22071.0}}
\expandafter\def\csname claim@finalW3RcandidateSHIFTnall\endcsname{\ensuremath{36/36}}
\expandafter\def\csname claim@finalW3RcandidateSHIFTpsnrall\endcsname{\ensuremath{14.28}}
\expandafter\def\csname claim@finalW3RcandidateSHIFTlpipsall\endcsname{\ensuremath{0.1014}}
\expandafter\def\csname claim@finalW3RGFtimeSHIFTnall\endcsname{\ensuremath{36/36}}
\expandafter\def\csname claim@finalW3RGFtimeSHIFTpsnrall\endcsname{\ensuremath{14.29}}
\expandafter\def\csname claim@finalW3RGFtimeSHIFTlpipsall\endcsname{\ensuremath{0.0997}}
\expandafter\def\csname claim@finalW3RFtimeSHIFTnall\endcsname{\ensuremath{36/36}}
\expandafter\def\csname claim@finalW3RFtimeSHIFTpsnrall\endcsname{\ensuremath{14.24}}
\expandafter\def\csname claim@finalW3RFtimeSHIFTlpipsall\endcsname{\ensuremath{0.1200}}
\expandafter\def\csname claim@finalW3RguardedSHIFTnall\endcsname{\ensuremath{36/36}}
\expandafter\def\csname claim@finalW3RguardedSHIFTpsnrall\endcsname{\ensuremath{14.29}}
\expandafter\def\csname claim@finalW3RguardedSHIFTlpipsall\endcsname{\ensuremath{0.1011}}
\expandafter\def\csname claim@finalW3RcandidateCALnall\endcsname{\ensuremath{36/36}}
\expandafter\def\csname claim@finalW3RcandidateCALpsnrall\endcsname{\ensuremath{25.32}}
\expandafter\def\csname claim@finalW3RcandidateCALlpipsall\endcsname{\ensuremath{0.0816}}
\expandafter\def\csname claim@finalW3RcandidateEXTnall\endcsname{\ensuremath{12/12}}
\expandafter\def\csname claim@finalW3RcandidateEXTpsnrall\endcsname{\ensuremath{31.17}}
\expandafter\def\csname claim@finalW3RcandidateEXTlpipsall\endcsname{\ensuremath{0.0305}}
\expandafter\def\csname claim@finalW3RGFtimeEXTnall\endcsname{\ensuremath{12/12}}
\expandafter\def\csname claim@finalW3RGFtimeEXTpsnrall\endcsname{\ensuremath{31.39}}
\expandafter\def\csname claim@finalW3RGFtimeEXTlpipsall\endcsname{\ensuremath{0.0280}}
\expandafter\def\csname claim@finalW3RcandidateMAINnall\endcsname{\ensuremath{72/72}}
\expandafter\def\csname claim@finalW3RcandidateMAINpsnrall\endcsname{\ensuremath{31.08}}
\expandafter\def\csname claim@finalW3RcandidateMAINsdall\endcsname{\ensuremath{0.027}}
\expandafter\def\csname claim@finalW3RcandidateMAINlpipsall\endcsname{\ensuremath{0.0235}}
\expandafter\def\csname claim@finalW3RGFtimeMAINnall\endcsname{\ensuremath{72/72}}
\expandafter\def\csname claim@finalW3RGFtimeMAINpsnrall\endcsname{\ensuremath{31.35}}
\expandafter\def\csname claim@finalW3RGFtimeMAINsdall\endcsname{\ensuremath{0.050}}
\expandafter\def\csname claim@finalW3RGFtimeMAINlpipsall\endcsname{\ensuremath{0.0218}}
\expandafter\def\csname claim@finalW3RGFstepMAINnall\endcsname{\ensuremath{72/72}}
\expandafter\def\csname claim@finalW3RGFstepMAINpsnrall\endcsname{\ensuremath{31.08}}
\expandafter\def\csname claim@finalW3RGFstepMAINsdall\endcsname{\ensuremath{0.027}}
\expandafter\def\csname claim@finalW3RGFstepMAINlpipsall\endcsname{\ensuremath{0.0235}}
\expandafter\def\csname claim@finalW3RFtimeMAINnall\endcsname{\ensuremath{72/72}}
\expandafter\def\csname claim@finalW3RFtimeMAINpsnrall\endcsname{\ensuremath{28.72}}
\expandafter\def\csname claim@finalW3RFtimeMAINsdall\endcsname{\ensuremath{0.085}}
\expandafter\def\csname claim@finalW3RFtimeMAINlpipsall\endcsname{\ensuremath{0.0490}}
\expandafter\def\csname claim@finalW3RStimeMAINnall\endcsname{\ensuremath{72/72}}
\expandafter\def\csname claim@finalW3RStimeMAINpsnrall\endcsname{\ensuremath{28.50}}
\expandafter\def\csname claim@finalW3RStimeMAINsdall\endcsname{\ensuremath{0.046}}
\expandafter\def\csname claim@finalW3RStimeMAINlpipsall\endcsname{\ensuremath{0.0527}}
\expandafter\def\csname claim@finalW3RRGBonlyMAINnall\endcsname{\ensuremath{72/72}}
\expandafter\def\csname claim@finalW3RRGBonlyMAINpsnrall\endcsname{\ensuremath{25.96}}
\expandafter\def\csname claim@finalW3RRGBonlyMAINsdall\endcsname{\ensuremath{0.018}}
\expandafter\def\csname claim@finalW3RRGBonlyMAINlpipsall\endcsname{\ensuremath{0.0542}}
\expandafter\def\csname claim@finalW3RFstepMAINnall\endcsname{\ensuremath{72/72}}
\expandafter\def\csname claim@finalW3RFstepMAINpsnrall\endcsname{\ensuremath{27.97}}
\expandafter\def\csname claim@finalW3RFstepMAINsdall\endcsname{\ensuremath{0.174}}
\expandafter\def\csname claim@finalW3RFstepMAINlpipsall\endcsname{\ensuremath{0.0596}}
\expandafter\def\csname claim@finalW3RSstepMAINnall\endcsname{\ensuremath{72/72}}
\expandafter\def\csname claim@finalW3RSstepMAINpsnrall\endcsname{\ensuremath{27.53}}
\expandafter\def\csname claim@finalW3RSstepMAINsdall\endcsname{\ensuremath{0.114}}
\expandafter\def\csname claim@finalW3RSstepMAINlpipsall\endcsname{\ensuremath{0.0651}}
\expandafter\def\csname claim@finalW3RneutralMAINnall\endcsname{\ensuremath{72/72}}
\expandafter\def\csname claim@finalW3RneutralMAINpsnrall\endcsname{\ensuremath{31.08}}
\expandafter\def\csname claim@finalW3RneutralMAINsdall\endcsname{\ensuremath{0.027}}
\expandafter\def\csname claim@finalW3RneutralMAINlpipsall\endcsname{\ensuremath{0.0235}}
\expandafter\def\csname claim@finalW3RreverseMAINnall\endcsname{\ensuremath{72/72}}
\expandafter\def\csname claim@finalW3RreverseMAINpsnrall\endcsname{\ensuremath{31.08}}
\expandafter\def\csname claim@finalW3RreverseMAINsdall\endcsname{\ensuremath{0.027}}
\expandafter\def\csname claim@finalW3RreverseMAINlpipsall\endcsname{\ensuremath{0.0235}}
\expandafter\def\csname claim@finalW3Rrotate90MAINnall\endcsname{\ensuremath{72/72}}
\expandafter\def\csname claim@finalW3Rrotate90MAINpsnrall\endcsname{\ensuremath{31.08}}
\expandafter\def\csname claim@finalW3Rrotate90MAINsdall\endcsname{\ensuremath{0.027}}
\expandafter\def\csname claim@finalW3Rrotate90MAINlpipsall\endcsname{\ensuremath{0.0235}}
\expandafter\def\csname claim@finalW3RplaneMAINnall\endcsname{\ensuremath{72/72}}
\expandafter\def\csname claim@finalW3RplaneMAINpsnrall\endcsname{\ensuremath{31.08}}
\expandafter\def\csname claim@finalW3RplaneMAINsdall\endcsname{\ensuremath{0.027}}
\expandafter\def\csname claim@finalW3RplaneMAINlpipsall\endcsname{\ensuremath{0.0235}}
\expandafter\def\csname claim@finalW3RnocarrierMAINnall\endcsname{\ensuremath{72/72}}
\expandafter\def\csname claim@finalW3RnocarrierMAINpsnrall\endcsname{\ensuremath{31.08}}
\expandafter\def\csname claim@finalW3RnocarrierMAINsdall\endcsname{\ensuremath{0.027}}
\expandafter\def\csname claim@finalW3RnocarrierMAINlpipsall\endcsname{\ensuremath{0.0235}}
\expandafter\def\csname claim@finalW3RwrongphaseMAINnall\endcsname{\ensuremath{72/72}}
\expandafter\def\csname claim@finalW3RwrongphaseMAINpsnrall\endcsname{\ensuremath{31.08}}
\expandafter\def\csname claim@finalW3RwrongphaseMAINsdall\endcsname{\ensuremath{0.027}}
\expandafter\def\csname claim@finalW3RwrongphaseMAINlpipsall\endcsname{\ensuremath{0.0235}}
\expandafter\def\csname claim@finalW3RfixedwrongMAINnall\endcsname{\ensuremath{72/72}}
\expandafter\def\csname claim@finalW3RfixedwrongMAINpsnrall\endcsname{\ensuremath{31.08}}
\expandafter\def\csname claim@finalW3RfixedwrongMAINsdall\endcsname{\ensuremath{0.027}}
\expandafter\def\csname claim@finalW3RfixedwrongMAINlpipsall\endcsname{\ensuremath{0.0235}}
\expandafter\def\csname claim@finalW3RungatedMAINnall\endcsname{\ensuremath{72/72}}
\expandafter\def\csname claim@finalW3RungatedMAINpsnrall\endcsname{\ensuremath{31.08}}
\expandafter\def\csname claim@finalW3RungatedMAINsdall\endcsname{\ensuremath{0.027}}
\expandafter\def\csname claim@finalW3RungatedMAINlpipsall\endcsname{\ensuremath{0.0235}}
\expandafter\def\csname claim@finalW4EDIMAINnall\endcsname{\ensuremath{72/72}}
\expandafter\def\csname claim@finalW4EDIMAINpsnrall\endcsname{\ensuremath{14.15}}
\expandafter\def\csname claim@finalW4EDIMAINsdall\endcsname{\ensuremath{0.320}}
\expandafter\def\csname claim@finalW4EDIMAINlpipsall\endcsname{\ensuremath{0.3117}}
\expandafter\def\csname claim@finalW4BADMAINnall\endcsname{\ensuremath{72/72}}
\expandafter\def\csname claim@finalW4BADMAINpsnrall\endcsname{\ensuremath{16.59}}
\expandafter\def\csname claim@finalW4BADMAINsdall\endcsname{\ensuremath{0.095}}
\expandafter\def\csname claim@finalW4BADMAINlpipsall\endcsname{\ensuremath{0.1926}}
\expandafter\def\csname claim@finalW3RcandidateMAINpsnrstdseedF1C1000low\endcsname{\ensuremath{31.67}}
\expandafter\def\csname claim@finalW3RcandidateMAINpsnrstdseedF1C1000high\endcsname{\ensuremath{35.75}}
\expandafter\def\csname claim@finalW3RGFtimeMAINpsnrstdseedF1C1000low\endcsname{\ensuremath{31.83}}
\expandafter\def\csname claim@finalW3RGFtimeMAINpsnrstdseedF1C1000high\endcsname{\ensuremath{35.80}}
\expandafter\def\csname claim@finalW3RcandidateMAINpsnrstdseedF1V300-1500low\endcsname{\ensuremath{31.62}}
\expandafter\def\csname claim@finalW3RcandidateMAINpsnrstdseedF1V300-1500high\endcsname{\ensuremath{36.19}}
\expandafter\def\csname claim@finalW3RGFtimeMAINpsnrstdseedF1V300-1500low\endcsname{\ensuremath{31.90}}
\expandafter\def\csname claim@finalW3RGFtimeMAINpsnrstdseedF1V300-1500high\endcsname{\ensuremath{36.25}}
\expandafter\def\csname claim@finalW3RcandidateMAINpsnrstdseedF2C1000low\endcsname{\ensuremath{26.82}}
\expandafter\def\csname claim@finalW3RcandidateMAINpsnrstdseedF2C1000high\endcsname{\ensuremath{29.05}}
\expandafter\def\csname claim@finalW3RGFtimeMAINpsnrstdseedF2C1000low\endcsname{\ensuremath{26.68}}
\expandafter\def\csname claim@finalW3RGFtimeMAINpsnrstdseedF2C1000high\endcsname{\ensuremath{29.21}}
\expandafter\def\csname claim@finalW3RcandidateMAINpsnrstdseedF2V300-1500low\endcsname{\ensuremath{26.89}}
\expandafter\def\csname claim@finalW3RcandidateMAINpsnrstdseedF2V300-1500high\endcsname{\ensuremath{29.13}}
\expandafter\def\csname claim@finalW3RGFtimeMAINpsnrstdseedF2V300-1500low\endcsname{\ensuremath{26.78}}
\expandafter\def\csname claim@finalW3RGFtimeMAINpsnrstdseedF2V300-1500high\endcsname{\ensuremath{29.15}}
\expandafter\def\csname claim@finalW3RcandidateMAINpsnrstdseedF3C1000low\endcsname{\ensuremath{27.50}}
\expandafter\def\csname claim@finalW3RcandidateMAINpsnrstdseedF3C1000high\endcsname{\ensuremath{32.77}}
\expandafter\def\csname claim@finalW3RGFtimeMAINpsnrstdseedF3C1000low\endcsname{\ensuremath{27.43}}
\expandafter\def\csname claim@finalW3RGFtimeMAINpsnrstdseedF3C1000high\endcsname{\ensuremath{32.85}}
\expandafter\def\csname claim@finalW3RcandidateMAINpsnrstdseedF3V300-1500low\endcsname{\ensuremath{27.54}}
\expandafter\def\csname claim@finalW3RcandidateMAINpsnrstdseedF3V300-1500high\endcsname{\ensuremath{32.68}}
\expandafter\def\csname claim@finalW3RGFtimeMAINpsnrstdseedF3V300-1500low\endcsname{\ensuremath{27.80}}
\expandafter\def\csname claim@finalW3RGFtimeMAINpsnrstdseedF3V300-1500high\endcsname{\ensuremath{32.55}}
\expandafter\def\csname claim@finalW3RcandidateMAINpsnrstdseedF4C1000low\endcsname{\ensuremath{30.12}}
\expandafter\def\csname claim@finalW3RcandidateMAINpsnrstdseedF4C1000high\endcsname{\ensuremath{36.04}}
\expandafter\def\csname claim@finalW3RGFtimeMAINpsnrstdseedF4C1000low\endcsname{\ensuremath{30.12}}
\expandafter\def\csname claim@finalW3RGFtimeMAINpsnrstdseedF4C1000high\endcsname{\ensuremath{36.03}}
\expandafter\def\csname claim@finalW3RcandidateMAINpsnrstdseedF4V300-1500low\endcsname{\ensuremath{30.08}}
\expandafter\def\csname claim@finalW3RcandidateMAINpsnrstdseedF4V300-1500high\endcsname{\ensuremath{36.26}}
\expandafter\def\csname claim@finalW3RGFtimeMAINpsnrstdseedF4V300-1500low\endcsname{\ensuremath{30.04}}
\expandafter\def\csname claim@finalW3RGFtimeMAINpsnrstdseedF4V300-1500high\endcsname{\ensuremath{36.31}}
\expandafter\def\csname claim@finalW3RcandidateMAINpsnrstdseedF5C1000low\endcsname{\ensuremath{24.31}}
\expandafter\def\csname claim@finalW3RcandidateMAINpsnrstdseedF5C1000high\endcsname{\ensuremath{29.07}}
\expandafter\def\csname claim@finalW3RGFtimeMAINpsnrstdseedF5C1000low\endcsname{\ensuremath{25.17}}
\expandafter\def\csname claim@finalW3RGFtimeMAINpsnrstdseedF5C1000high\endcsname{\ensuremath{30.70}}
\expandafter\def\csname claim@finalW3RcandidateMAINpsnrstdseedF5V300-1500low\endcsname{\ensuremath{24.25}}
\expandafter\def\csname claim@finalW3RcandidateMAINpsnrstdseedF5V300-1500high\endcsname{\ensuremath{29.09}}
\expandafter\def\csname claim@finalW3RGFtimeMAINpsnrstdseedF5V300-1500low\endcsname{\ensuremath{24.86}}
\expandafter\def\csname claim@finalW3RGFtimeMAINpsnrstdseedF5V300-1500high\endcsname{\ensuremath{30.56}}
\expandafter\def\csname claim@finalW3RcandidateMAINpsnrstdseedF6C1000low\endcsname{\ensuremath{30.56}}
\expandafter\def\csname claim@finalW3RcandidateMAINpsnrstdseedF6C1000high\endcsname{\ensuremath{39.68}}
\expandafter\def\csname claim@finalW3RGFtimeMAINpsnrstdseedF6C1000low\endcsname{\ensuremath{30.33}}
\expandafter\def\csname claim@finalW3RGFtimeMAINpsnrstdseedF6C1000high\endcsname{\ensuremath{39.66}}
\expandafter\def\csname claim@finalW3RcandidateMAINpsnrstdseedF6V300-1500low\endcsname{\ensuremath{29.96}}
\expandafter\def\csname claim@finalW3RcandidateMAINpsnrstdseedF6V300-1500high\endcsname{\ensuremath{38.11}}
\expandafter\def\csname claim@finalW3RGFtimeMAINpsnrstdseedF6V300-1500low\endcsname{\ensuremath{30.47}}
\expandafter\def\csname claim@finalW3RGFtimeMAINpsnrstdseedF6V300-1500high\endcsname{\ensuremath{38.66}}
\expandafter\def\csname claim@finalW3RGFstepMAINpsnrstdseedF1C1000high\endcsname{\ensuremath{35.75}}
\expandafter\def\csname claim@finalW3RFtimeMAINpsnrstdseedF1C1000high\endcsname{\ensuremath{23.73}}
\expandafter\def\csname claim@finalW3RStimeMAINpsnrstdseedF1C1000high\endcsname{\ensuremath{24.50}}
\expandafter\def\csname claim@finalW3RRGBonlyMAINpsnrstdseedF1C1000high\endcsname{\ensuremath{33.99}}
\expandafter\def\csname claim@finalW3RFstepMAINpsnrstdseedF1C1000high\endcsname{\ensuremath{23.12}}
\expandafter\def\csname claim@finalW3RSstepMAINpsnrstdseedF1C1000high\endcsname{\ensuremath{22.47}}
\expandafter\def\csname claim@finalW3RGFstepMAINpsnrstdseedF1C1000low\endcsname{\ensuremath{31.67}}
\expandafter\def\csname claim@finalW3RFtimeMAINpsnrstdseedF1C1000low\endcsname{\ensuremath{24.78}}
\expandafter\def\csname claim@finalW3RStimeMAINpsnrstdseedF1C1000low\endcsname{\ensuremath{23.49}}
\expandafter\def\csname claim@finalW3RRGBonlyMAINpsnrstdseedF1C1000low\endcsname{\ensuremath{29.03}}
\expandafter\def\csname claim@finalW3RFstepMAINpsnrstdseedF1C1000low\endcsname{\ensuremath{22.53}}
\expandafter\def\csname claim@finalW3RSstepMAINpsnrstdseedF1C1000low\endcsname{\ensuremath{23.07}}
\expandafter\def\csname claim@finalW3RGFstepMAINpsnrstdseedF1V300-1500high\endcsname{\ensuremath{36.19}}
\expandafter\def\csname claim@finalW3RFtimeMAINpsnrstdseedF1V300-1500high\endcsname{\ensuremath{23.71}}
\expandafter\def\csname claim@finalW3RStimeMAINpsnrstdseedF1V300-1500high\endcsname{\ensuremath{23.45}}
\expandafter\def\csname claim@finalW3RRGBonlyMAINpsnrstdseedF1V300-1500high\endcsname{\ensuremath{35.30}}
\expandafter\def\csname claim@finalW3RFstepMAINpsnrstdseedF1V300-1500high\endcsname{\ensuremath{23.04}}
\expandafter\def\csname claim@finalW3RSstepMAINpsnrstdseedF1V300-1500high\endcsname{\ensuremath{22.21}}
\expandafter\def\csname claim@finalW3RGFstepMAINpsnrstdseedF1V300-1500low\endcsname{\ensuremath{31.62}}
\expandafter\def\csname claim@finalW3RFtimeMAINpsnrstdseedF1V300-1500low\endcsname{\ensuremath{23.75}}
\expandafter\def\csname claim@finalW3RStimeMAINpsnrstdseedF1V300-1500low\endcsname{\ensuremath{24.08}}
\expandafter\def\csname claim@finalW3RRGBonlyMAINpsnrstdseedF1V300-1500low\endcsname{\ensuremath{29.87}}
\expandafter\def\csname claim@finalW3RFstepMAINpsnrstdseedF1V300-1500low\endcsname{\ensuremath{22.33}}
\expandafter\def\csname claim@finalW3RSstepMAINpsnrstdseedF1V300-1500low\endcsname{\ensuremath{22.90}}
\expandafter\def\csname claim@finalW3RGFstepMAINpsnrstdseedF2C1000high\endcsname{\ensuremath{29.05}}
\expandafter\def\csname claim@finalW3RFtimeMAINpsnrstdseedF2C1000high\endcsname{\ensuremath{28.43}}
\expandafter\def\csname claim@finalW3RStimeMAINpsnrstdseedF2C1000high\endcsname{\ensuremath{27.12}}
\expandafter\def\csname claim@finalW3RRGBonlyMAINpsnrstdseedF2C1000high\endcsname{\ensuremath{21.95}}
\expandafter\def\csname claim@finalW3RFstepMAINpsnrstdseedF2C1000high\endcsname{\ensuremath{27.90}}
\expandafter\def\csname claim@finalW3RSstepMAINpsnrstdseedF2C1000high\endcsname{\ensuremath{26.38}}
\expandafter\def\csname claim@finalW3RGFstepMAINpsnrstdseedF2C1000low\endcsname{\ensuremath{26.82}}
\expandafter\def\csname claim@finalW3RFtimeMAINpsnrstdseedF2C1000low\endcsname{\ensuremath{26.59}}
\expandafter\def\csname claim@finalW3RStimeMAINpsnrstdseedF2C1000low\endcsname{\ensuremath{26.57}}
\expandafter\def\csname claim@finalW3RRGBonlyMAINpsnrstdseedF2C1000low\endcsname{\ensuremath{23.59}}
\expandafter\def\csname claim@finalW3RFstepMAINpsnrstdseedF2C1000low\endcsname{\ensuremath{25.50}}
\expandafter\def\csname claim@finalW3RSstepMAINpsnrstdseedF2C1000low\endcsname{\ensuremath{25.29}}
\expandafter\def\csname claim@finalW3RGFstepMAINpsnrstdseedF2V300-1500high\endcsname{\ensuremath{29.13}}
\expandafter\def\csname claim@finalW3RFtimeMAINpsnrstdseedF2V300-1500high\endcsname{\ensuremath{28.51}}
\expandafter\def\csname claim@finalW3RStimeMAINpsnrstdseedF2V300-1500high\endcsname{\ensuremath{27.92}}
\expandafter\def\csname claim@finalW3RRGBonlyMAINpsnrstdseedF2V300-1500high\endcsname{\ensuremath{22.39}}
\expandafter\def\csname claim@finalW3RFstepMAINpsnrstdseedF2V300-1500high\endcsname{\ensuremath{28.10}}
\expandafter\def\csname claim@finalW3RSstepMAINpsnrstdseedF2V300-1500high\endcsname{\ensuremath{27.06}}
\expandafter\def\csname claim@finalW3RGFstepMAINpsnrstdseedF2V300-1500low\endcsname{\ensuremath{26.89}}
\expandafter\def\csname claim@finalW3RFtimeMAINpsnrstdseedF2V300-1500low\endcsname{\ensuremath{26.63}}
\expandafter\def\csname claim@finalW3RStimeMAINpsnrstdseedF2V300-1500low\endcsname{\ensuremath{27.15}}
\expandafter\def\csname claim@finalW3RRGBonlyMAINpsnrstdseedF2V300-1500low\endcsname{\ensuremath{24.44}}
\expandafter\def\csname claim@finalW3RFstepMAINpsnrstdseedF2V300-1500low\endcsname{\ensuremath{25.49}}
\expandafter\def\csname claim@finalW3RSstepMAINpsnrstdseedF2V300-1500low\endcsname{\ensuremath{25.20}}
\expandafter\def\csname claim@finalW3RGFstepMAINpsnrstdseedF3C1000high\endcsname{\ensuremath{32.77}}
\expandafter\def\csname claim@finalW3RFtimeMAINpsnrstdseedF3C1000high\endcsname{\ensuremath{32.61}}
\expandafter\def\csname claim@finalW3RStimeMAINpsnrstdseedF3C1000high\endcsname{\ensuremath{32.01}}
\expandafter\def\csname claim@finalW3RRGBonlyMAINpsnrstdseedF3C1000high\endcsname{\ensuremath{29.15}}
\expandafter\def\csname claim@finalW3RFstepMAINpsnrstdseedF3C1000high\endcsname{\ensuremath{31.45}}
\expandafter\def\csname claim@finalW3RSstepMAINpsnrstdseedF3C1000high\endcsname{\ensuremath{29.93}}
\expandafter\def\csname claim@finalW3RGFstepMAINpsnrstdseedF3C1000low\endcsname{\ensuremath{27.50}}
\expandafter\def\csname claim@finalW3RFtimeMAINpsnrstdseedF3C1000low\endcsname{\ensuremath{31.06}}
\expandafter\def\csname claim@finalW3RStimeMAINpsnrstdseedF3C1000low\endcsname{\ensuremath{31.25}}
\expandafter\def\csname claim@finalW3RRGBonlyMAINpsnrstdseedF3C1000low\endcsname{\ensuremath{26.10}}
\expandafter\def\csname claim@finalW3RFstepMAINpsnrstdseedF3C1000low\endcsname{\ensuremath{30.47}}
\expandafter\def\csname claim@finalW3RSstepMAINpsnrstdseedF3C1000low\endcsname{\ensuremath{30.00}}
\expandafter\def\csname claim@finalW3RGFstepMAINpsnrstdseedF3V300-1500high\endcsname{\ensuremath{32.68}}
\expandafter\def\csname claim@finalW3RFtimeMAINpsnrstdseedF3V300-1500high\endcsname{\ensuremath{32.53}}
\expandafter\def\csname claim@finalW3RStimeMAINpsnrstdseedF3V300-1500high\endcsname{\ensuremath{32.51}}
\expandafter\def\csname claim@finalW3RRGBonlyMAINpsnrstdseedF3V300-1500high\endcsname{\ensuremath{30.16}}
\expandafter\def\csname claim@finalW3RFstepMAINpsnrstdseedF3V300-1500high\endcsname{\ensuremath{31.74}}
\expandafter\def\csname claim@finalW3RSstepMAINpsnrstdseedF3V300-1500high\endcsname{\ensuremath{30.41}}
\expandafter\def\csname claim@finalW3RGFstepMAINpsnrstdseedF3V300-1500low\endcsname{\ensuremath{27.54}}
\expandafter\def\csname claim@finalW3RFtimeMAINpsnrstdseedF3V300-1500low\endcsname{\ensuremath{30.79}}
\expandafter\def\csname claim@finalW3RStimeMAINpsnrstdseedF3V300-1500low\endcsname{\ensuremath{30.55}}
\expandafter\def\csname claim@finalW3RRGBonlyMAINpsnrstdseedF3V300-1500low\endcsname{\ensuremath{25.91}}
\expandafter\def\csname claim@finalW3RFstepMAINpsnrstdseedF3V300-1500low\endcsname{\ensuremath{31.23}}
\expandafter\def\csname claim@finalW3RSstepMAINpsnrstdseedF3V300-1500low\endcsname{\ensuremath{30.18}}
\expandafter\def\csname claim@finalW3RGFstepMAINpsnrstdseedF4C1000high\endcsname{\ensuremath{36.04}}
\expandafter\def\csname claim@finalW3RFtimeMAINpsnrstdseedF4C1000high\endcsname{\ensuremath{36.08}}
\expandafter\def\csname claim@finalW3RStimeMAINpsnrstdseedF4C1000high\endcsname{\ensuremath{35.50}}
\expandafter\def\csname claim@finalW3RRGBonlyMAINpsnrstdseedF4C1000high\endcsname{\ensuremath{24.59}}
\expandafter\def\csname claim@finalW3RFstepMAINpsnrstdseedF4C1000high\endcsname{\ensuremath{35.82}}
\expandafter\def\csname claim@finalW3RSstepMAINpsnrstdseedF4C1000high\endcsname{\ensuremath{34.99}}
\expandafter\def\csname claim@finalW3RGFstepMAINpsnrstdseedF4C1000low\endcsname{\ensuremath{30.12}}
\expandafter\def\csname claim@finalW3RFtimeMAINpsnrstdseedF4C1000low\endcsname{\ensuremath{29.54}}
\expandafter\def\csname claim@finalW3RStimeMAINpsnrstdseedF4C1000low\endcsname{\ensuremath{29.59}}
\expandafter\def\csname claim@finalW3RRGBonlyMAINpsnrstdseedF4C1000low\endcsname{\ensuremath{25.41}}
\expandafter\def\csname claim@finalW3RFstepMAINpsnrstdseedF4C1000low\endcsname{\ensuremath{29.20}}
\expandafter\def\csname claim@finalW3RSstepMAINpsnrstdseedF4C1000low\endcsname{\ensuremath{29.20}}
\expandafter\def\csname claim@finalW3RGFstepMAINpsnrstdseedF4V300-1500high\endcsname{\ensuremath{36.26}}
\expandafter\def\csname claim@finalW3RFtimeMAINpsnrstdseedF4V300-1500high\endcsname{\ensuremath{36.48}}
\expandafter\def\csname claim@finalW3RStimeMAINpsnrstdseedF4V300-1500high\endcsname{\ensuremath{36.40}}
\expandafter\def\csname claim@finalW3RRGBonlyMAINpsnrstdseedF4V300-1500high\endcsname{\ensuremath{24.45}}
\expandafter\def\csname claim@finalW3RFstepMAINpsnrstdseedF4V300-1500high\endcsname{\ensuremath{36.61}}
\expandafter\def\csname claim@finalW3RSstepMAINpsnrstdseedF4V300-1500high\endcsname{\ensuremath{36.02}}
\expandafter\def\csname claim@finalW3RGFstepMAINpsnrstdseedF4V300-1500low\endcsname{\ensuremath{30.08}}
\expandafter\def\csname claim@finalW3RFtimeMAINpsnrstdseedF4V300-1500low\endcsname{\ensuremath{29.44}}
\expandafter\def\csname claim@finalW3RStimeMAINpsnrstdseedF4V300-1500low\endcsname{\ensuremath{29.51}}
\expandafter\def\csname claim@finalW3RRGBonlyMAINpsnrstdseedF4V300-1500low\endcsname{\ensuremath{25.32}}
\expandafter\def\csname claim@finalW3RFstepMAINpsnrstdseedF4V300-1500low\endcsname{\ensuremath{29.26}}
\expandafter\def\csname claim@finalW3RSstepMAINpsnrstdseedF4V300-1500low\endcsname{\ensuremath{29.19}}
\expandafter\def\csname claim@finalW3RGFstepMAINpsnrstdseedF5C1000high\endcsname{\ensuremath{29.07}}
\expandafter\def\csname claim@finalW3RFtimeMAINpsnrstdseedF5C1000high\endcsname{\ensuremath{29.53}}
\expandafter\def\csname claim@finalW3RStimeMAINpsnrstdseedF5C1000high\endcsname{\ensuremath{29.00}}
\expandafter\def\csname claim@finalW3RRGBonlyMAINpsnrstdseedF5C1000high\endcsname{\ensuremath{26.35}}
\expandafter\def\csname claim@finalW3RFstepMAINpsnrstdseedF5C1000high\endcsname{\ensuremath{27.94}}
\expandafter\def\csname claim@finalW3RSstepMAINpsnrstdseedF5C1000high\endcsname{\ensuremath{27.28}}
\expandafter\def\csname claim@finalW3RGFstepMAINpsnrstdseedF5C1000low\endcsname{\ensuremath{24.31}}
\expandafter\def\csname claim@finalW3RFtimeMAINpsnrstdseedF5C1000low\endcsname{\ensuremath{29.23}}
\expandafter\def\csname claim@finalW3RStimeMAINpsnrstdseedF5C1000low\endcsname{\ensuremath{29.19}}
\expandafter\def\csname claim@finalW3RRGBonlyMAINpsnrstdseedF5C1000low\endcsname{\ensuremath{23.94}}
\expandafter\def\csname claim@finalW3RFstepMAINpsnrstdseedF5C1000low\endcsname{\ensuremath{26.58}}
\expandafter\def\csname claim@finalW3RSstepMAINpsnrstdseedF5C1000low\endcsname{\ensuremath{26.56}}
\expandafter\def\csname claim@finalW3RGFstepMAINpsnrstdseedF5V300-1500high\endcsname{\ensuremath{29.09}}
\expandafter\def\csname claim@finalW3RFtimeMAINpsnrstdseedF5V300-1500high\endcsname{\ensuremath{29.83}}
\expandafter\def\csname claim@finalW3RStimeMAINpsnrstdseedF5V300-1500high\endcsname{\ensuremath{29.44}}
\expandafter\def\csname claim@finalW3RRGBonlyMAINpsnrstdseedF5V300-1500high\endcsname{\ensuremath{26.97}}
\expandafter\def\csname claim@finalW3RFstepMAINpsnrstdseedF5V300-1500high\endcsname{\ensuremath{27.80}}
\expandafter\def\csname claim@finalW3RSstepMAINpsnrstdseedF5V300-1500high\endcsname{\ensuremath{27.44}}
\expandafter\def\csname claim@finalW3RGFstepMAINpsnrstdseedF5V300-1500low\endcsname{\ensuremath{24.25}}
\expandafter\def\csname claim@finalW3RFtimeMAINpsnrstdseedF5V300-1500low\endcsname{\ensuremath{30.39}}
\expandafter\def\csname claim@finalW3RStimeMAINpsnrstdseedF5V300-1500low\endcsname{\ensuremath{30.48}}
\expandafter\def\csname claim@finalW3RRGBonlyMAINpsnrstdseedF5V300-1500low\endcsname{\ensuremath{23.83}}
\expandafter\def\csname claim@finalW3RFstepMAINpsnrstdseedF5V300-1500low\endcsname{\ensuremath{28.76}}
\expandafter\def\csname claim@finalW3RSstepMAINpsnrstdseedF5V300-1500low\endcsname{\ensuremath{28.64}}
\expandafter\def\csname claim@finalW3RGFstepMAINpsnrstdseedF6C1000high\endcsname{\ensuremath{39.68}}
\expandafter\def\csname claim@finalW3RFtimeMAINpsnrstdseedF6C1000high\endcsname{\ensuremath{25.00}}
\expandafter\def\csname claim@finalW3RStimeMAINpsnrstdseedF6C1000high\endcsname{\ensuremath{23.00}}
\expandafter\def\csname claim@finalW3RRGBonlyMAINpsnrstdseedF6C1000high\endcsname{\ensuremath{24.34}}
\expandafter\def\csname claim@finalW3RFstepMAINpsnrstdseedF6C1000high\endcsname{\ensuremath{22.43}}
\expandafter\def\csname claim@finalW3RSstepMAINpsnrstdseedF6C1000high\endcsname{\ensuremath{23.90}}
\expandafter\def\csname claim@finalW3RGFstepMAINpsnrstdseedF6C1000low\endcsname{\ensuremath{30.56}}
\expandafter\def\csname claim@finalW3RFtimeMAINpsnrstdseedF6C1000low\endcsname{\ensuremath{28.33}}
\expandafter\def\csname claim@finalW3RStimeMAINpsnrstdseedF6C1000low\endcsname{\ensuremath{27.49}}
\expandafter\def\csname claim@finalW3RRGBonlyMAINpsnrstdseedF6C1000low\endcsname{\ensuremath{25.09}}
\expandafter\def\csname claim@finalW3RFstepMAINpsnrstdseedF6C1000low\endcsname{\ensuremath{27.35}}
\expandafter\def\csname claim@finalW3RSstepMAINpsnrstdseedF6C1000low\endcsname{\ensuremath{27.02}}
\expandafter\def\csname claim@finalW3RGFstepMAINpsnrstdseedF6V300-1500high\endcsname{\ensuremath{38.11}}
\expandafter\def\csname claim@finalW3RFtimeMAINpsnrstdseedF6V300-1500high\endcsname{\ensuremath{26.05}}
\expandafter\def\csname claim@finalW3RStimeMAINpsnrstdseedF6V300-1500high\endcsname{\ensuremath{24.69}}
\expandafter\def\csname claim@finalW3RRGBonlyMAINpsnrstdseedF6V300-1500high\endcsname{\ensuremath{20.43}}
\expandafter\def\csname claim@finalW3RFstepMAINpsnrstdseedF6V300-1500high\endcsname{\ensuremath{24.40}}
\expandafter\def\csname claim@finalW3RSstepMAINpsnrstdseedF6V300-1500high\endcsname{\ensuremath{24.66}}
\expandafter\def\csname claim@finalW3RGFstepMAINpsnrstdseedF6V300-1500low\endcsname{\ensuremath{29.96}}
\expandafter\def\csname claim@finalW3RFtimeMAINpsnrstdseedF6V300-1500low\endcsname{\ensuremath{28.14}}
\expandafter\def\csname claim@finalW3RStimeMAINpsnrstdseedF6V300-1500low\endcsname{\ensuremath{27.82}}
\expandafter\def\csname claim@finalW3RRGBonlyMAINpsnrstdseedF6V300-1500low\endcsname{\ensuremath{20.59}}
\expandafter\def\csname claim@finalW3RFstepMAINpsnrstdseedF6V300-1500low\endcsname{\ensuremath{27.91}}
\expandafter\def\csname claim@finalW3RSstepMAINpsnrstdseedF6V300-1500low\endcsname{\ensuremath{27.45}}
\expandafter\def\csname claim@finalW3RneutralMAINpsnrstdseedF1C1000high\endcsname{\ensuremath{35.75}}
\expandafter\def\csname claim@finalW3RreverseMAINpsnrstdseedF1C1000high\endcsname{\ensuremath{35.75}}
\expandafter\def\csname claim@finalW3Rrotate90MAINpsnrstdseedF1C1000high\endcsname{\ensuremath{35.75}}
\expandafter\def\csname claim@finalW3RplaneMAINpsnrstdseedF1C1000high\endcsname{\ensuremath{35.75}}
\expandafter\def\csname claim@finalW3RnocarrierMAINpsnrstdseedF1C1000high\endcsname{\ensuremath{35.75}}
\expandafter\def\csname claim@finalW3RwrongphaseMAINpsnrstdseedF1C1000high\endcsname{\ensuremath{35.75}}
\expandafter\def\csname claim@finalW3RfixedwrongMAINpsnrstdseedF1C1000high\endcsname{\ensuremath{35.75}}
\expandafter\def\csname claim@finalW3RungatedMAINpsnrstdseedF1C1000high\endcsname{\ensuremath{35.75}}
\expandafter\def\csname claim@finalW3RneutralMAINpsnrstdseedF1C1000low\endcsname{\ensuremath{31.67}}
\expandafter\def\csname claim@finalW3RreverseMAINpsnrstdseedF1C1000low\endcsname{\ensuremath{31.67}}
\expandafter\def\csname claim@finalW3Rrotate90MAINpsnrstdseedF1C1000low\endcsname{\ensuremath{31.67}}
\expandafter\def\csname claim@finalW3RplaneMAINpsnrstdseedF1C1000low\endcsname{\ensuremath{31.67}}
\expandafter\def\csname claim@finalW3RnocarrierMAINpsnrstdseedF1C1000low\endcsname{\ensuremath{31.67}}
\expandafter\def\csname claim@finalW3RwrongphaseMAINpsnrstdseedF1C1000low\endcsname{\ensuremath{31.67}}
\expandafter\def\csname claim@finalW3RfixedwrongMAINpsnrstdseedF1C1000low\endcsname{\ensuremath{31.67}}
\expandafter\def\csname claim@finalW3RungatedMAINpsnrstdseedF1C1000low\endcsname{\ensuremath{31.67}}
\expandafter\def\csname claim@finalW3RneutralMAINpsnrstdseedF1V300-1500high\endcsname{\ensuremath{36.19}}
\expandafter\def\csname claim@finalW3RreverseMAINpsnrstdseedF1V300-1500high\endcsname{\ensuremath{36.19}}
\expandafter\def\csname claim@finalW3Rrotate90MAINpsnrstdseedF1V300-1500high\endcsname{\ensuremath{36.19}}
\expandafter\def\csname claim@finalW3RplaneMAINpsnrstdseedF1V300-1500high\endcsname{\ensuremath{36.19}}
\expandafter\def\csname claim@finalW3RnocarrierMAINpsnrstdseedF1V300-1500high\endcsname{\ensuremath{36.19}}
\expandafter\def\csname claim@finalW3RwrongphaseMAINpsnrstdseedF1V300-1500high\endcsname{\ensuremath{36.19}}
\expandafter\def\csname claim@finalW3RfixedwrongMAINpsnrstdseedF1V300-1500high\endcsname{\ensuremath{36.19}}
\expandafter\def\csname claim@finalW3RungatedMAINpsnrstdseedF1V300-1500high\endcsname{\ensuremath{36.19}}
\expandafter\def\csname claim@finalW3RneutralMAINpsnrstdseedF1V300-1500low\endcsname{\ensuremath{31.62}}
\expandafter\def\csname claim@finalW3RreverseMAINpsnrstdseedF1V300-1500low\endcsname{\ensuremath{31.62}}
\expandafter\def\csname claim@finalW3Rrotate90MAINpsnrstdseedF1V300-1500low\endcsname{\ensuremath{31.62}}
\expandafter\def\csname claim@finalW3RplaneMAINpsnrstdseedF1V300-1500low\endcsname{\ensuremath{31.62}}
\expandafter\def\csname claim@finalW3RnocarrierMAINpsnrstdseedF1V300-1500low\endcsname{\ensuremath{31.62}}
\expandafter\def\csname claim@finalW3RwrongphaseMAINpsnrstdseedF1V300-1500low\endcsname{\ensuremath{31.62}}
\expandafter\def\csname claim@finalW3RfixedwrongMAINpsnrstdseedF1V300-1500low\endcsname{\ensuremath{31.62}}
\expandafter\def\csname claim@finalW3RungatedMAINpsnrstdseedF1V300-1500low\endcsname{\ensuremath{31.62}}
\expandafter\def\csname claim@finalW3RneutralMAINpsnrstdseedF2C1000high\endcsname{\ensuremath{29.05}}
\expandafter\def\csname claim@finalW3RreverseMAINpsnrstdseedF2C1000high\endcsname{\ensuremath{29.05}}
\expandafter\def\csname claim@finalW3Rrotate90MAINpsnrstdseedF2C1000high\endcsname{\ensuremath{29.05}}
\expandafter\def\csname claim@finalW3RplaneMAINpsnrstdseedF2C1000high\endcsname{\ensuremath{29.05}}
\expandafter\def\csname claim@finalW3RnocarrierMAINpsnrstdseedF2C1000high\endcsname{\ensuremath{29.05}}
\expandafter\def\csname claim@finalW3RwrongphaseMAINpsnrstdseedF2C1000high\endcsname{\ensuremath{29.05}}
\expandafter\def\csname claim@finalW3RfixedwrongMAINpsnrstdseedF2C1000high\endcsname{\ensuremath{29.05}}
\expandafter\def\csname claim@finalW3RungatedMAINpsnrstdseedF2C1000high\endcsname{\ensuremath{29.05}}
\expandafter\def\csname claim@finalW3RneutralMAINpsnrstdseedF2C1000low\endcsname{\ensuremath{26.82}}
\expandafter\def\csname claim@finalW3RreverseMAINpsnrstdseedF2C1000low\endcsname{\ensuremath{26.82}}
\expandafter\def\csname claim@finalW3Rrotate90MAINpsnrstdseedF2C1000low\endcsname{\ensuremath{26.82}}
\expandafter\def\csname claim@finalW3RplaneMAINpsnrstdseedF2C1000low\endcsname{\ensuremath{26.82}}
\expandafter\def\csname claim@finalW3RnocarrierMAINpsnrstdseedF2C1000low\endcsname{\ensuremath{26.82}}
\expandafter\def\csname claim@finalW3RwrongphaseMAINpsnrstdseedF2C1000low\endcsname{\ensuremath{26.82}}
\expandafter\def\csname claim@finalW3RfixedwrongMAINpsnrstdseedF2C1000low\endcsname{\ensuremath{26.82}}
\expandafter\def\csname claim@finalW3RungatedMAINpsnrstdseedF2C1000low\endcsname{\ensuremath{26.82}}
\expandafter\def\csname claim@finalW3RneutralMAINpsnrstdseedF2V300-1500high\endcsname{\ensuremath{29.13}}
\expandafter\def\csname claim@finalW3RreverseMAINpsnrstdseedF2V300-1500high\endcsname{\ensuremath{29.13}}
\expandafter\def\csname claim@finalW3Rrotate90MAINpsnrstdseedF2V300-1500high\endcsname{\ensuremath{29.13}}
\expandafter\def\csname claim@finalW3RplaneMAINpsnrstdseedF2V300-1500high\endcsname{\ensuremath{29.13}}
\expandafter\def\csname claim@finalW3RnocarrierMAINpsnrstdseedF2V300-1500high\endcsname{\ensuremath{29.13}}
\expandafter\def\csname claim@finalW3RwrongphaseMAINpsnrstdseedF2V300-1500high\endcsname{\ensuremath{29.13}}
\expandafter\def\csname claim@finalW3RfixedwrongMAINpsnrstdseedF2V300-1500high\endcsname{\ensuremath{29.13}}
\expandafter\def\csname claim@finalW3RungatedMAINpsnrstdseedF2V300-1500high\endcsname{\ensuremath{29.13}}
\expandafter\def\csname claim@finalW3RneutralMAINpsnrstdseedF2V300-1500low\endcsname{\ensuremath{26.89}}
\expandafter\def\csname claim@finalW3RreverseMAINpsnrstdseedF2V300-1500low\endcsname{\ensuremath{26.89}}
\expandafter\def\csname claim@finalW3Rrotate90MAINpsnrstdseedF2V300-1500low\endcsname{\ensuremath{26.89}}
\expandafter\def\csname claim@finalW3RplaneMAINpsnrstdseedF2V300-1500low\endcsname{\ensuremath{26.89}}
\expandafter\def\csname claim@finalW3RnocarrierMAINpsnrstdseedF2V300-1500low\endcsname{\ensuremath{26.89}}
\expandafter\def\csname claim@finalW3RwrongphaseMAINpsnrstdseedF2V300-1500low\endcsname{\ensuremath{26.89}}
\expandafter\def\csname claim@finalW3RfixedwrongMAINpsnrstdseedF2V300-1500low\endcsname{\ensuremath{26.89}}
\expandafter\def\csname claim@finalW3RungatedMAINpsnrstdseedF2V300-1500low\endcsname{\ensuremath{26.89}}
\expandafter\def\csname claim@finalW3RneutralMAINpsnrstdseedF3C1000high\endcsname{\ensuremath{32.77}}
\expandafter\def\csname claim@finalW3RreverseMAINpsnrstdseedF3C1000high\endcsname{\ensuremath{32.77}}
\expandafter\def\csname claim@finalW3Rrotate90MAINpsnrstdseedF3C1000high\endcsname{\ensuremath{32.77}}
\expandafter\def\csname claim@finalW3RplaneMAINpsnrstdseedF3C1000high\endcsname{\ensuremath{32.77}}
\expandafter\def\csname claim@finalW3RnocarrierMAINpsnrstdseedF3C1000high\endcsname{\ensuremath{32.77}}
\expandafter\def\csname claim@finalW3RwrongphaseMAINpsnrstdseedF3C1000high\endcsname{\ensuremath{32.77}}
\expandafter\def\csname claim@finalW3RfixedwrongMAINpsnrstdseedF3C1000high\endcsname{\ensuremath{32.77}}
\expandafter\def\csname claim@finalW3RungatedMAINpsnrstdseedF3C1000high\endcsname{\ensuremath{32.77}}
\expandafter\def\csname claim@finalW3RneutralMAINpsnrstdseedF3C1000low\endcsname{\ensuremath{27.50}}
\expandafter\def\csname claim@finalW3RreverseMAINpsnrstdseedF3C1000low\endcsname{\ensuremath{27.50}}
\expandafter\def\csname claim@finalW3Rrotate90MAINpsnrstdseedF3C1000low\endcsname{\ensuremath{27.50}}
\expandafter\def\csname claim@finalW3RplaneMAINpsnrstdseedF3C1000low\endcsname{\ensuremath{27.50}}
\expandafter\def\csname claim@finalW3RnocarrierMAINpsnrstdseedF3C1000low\endcsname{\ensuremath{27.50}}
\expandafter\def\csname claim@finalW3RwrongphaseMAINpsnrstdseedF3C1000low\endcsname{\ensuremath{27.50}}
\expandafter\def\csname claim@finalW3RfixedwrongMAINpsnrstdseedF3C1000low\endcsname{\ensuremath{27.50}}
\expandafter\def\csname claim@finalW3RungatedMAINpsnrstdseedF3C1000low\endcsname{\ensuremath{27.50}}
\expandafter\def\csname claim@finalW3RneutralMAINpsnrstdseedF3V300-1500high\endcsname{\ensuremath{32.68}}
\expandafter\def\csname claim@finalW3RreverseMAINpsnrstdseedF3V300-1500high\endcsname{\ensuremath{32.68}}
\expandafter\def\csname claim@finalW3Rrotate90MAINpsnrstdseedF3V300-1500high\endcsname{\ensuremath{32.68}}
\expandafter\def\csname claim@finalW3RplaneMAINpsnrstdseedF3V300-1500high\endcsname{\ensuremath{32.68}}
\expandafter\def\csname claim@finalW3RnocarrierMAINpsnrstdseedF3V300-1500high\endcsname{\ensuremath{32.68}}
\expandafter\def\csname claim@finalW3RwrongphaseMAINpsnrstdseedF3V300-1500high\endcsname{\ensuremath{32.68}}
\expandafter\def\csname claim@finalW3RfixedwrongMAINpsnrstdseedF3V300-1500high\endcsname{\ensuremath{32.68}}
\expandafter\def\csname claim@finalW3RungatedMAINpsnrstdseedF3V300-1500high\endcsname{\ensuremath{32.68}}
\expandafter\def\csname claim@finalW3RneutralMAINpsnrstdseedF3V300-1500low\endcsname{\ensuremath{27.54}}
\expandafter\def\csname claim@finalW3RreverseMAINpsnrstdseedF3V300-1500low\endcsname{\ensuremath{27.54}}
\expandafter\def\csname claim@finalW3Rrotate90MAINpsnrstdseedF3V300-1500low\endcsname{\ensuremath{27.54}}
\expandafter\def\csname claim@finalW3RplaneMAINpsnrstdseedF3V300-1500low\endcsname{\ensuremath{27.54}}
\expandafter\def\csname claim@finalW3RnocarrierMAINpsnrstdseedF3V300-1500low\endcsname{\ensuremath{27.54}}
\expandafter\def\csname claim@finalW3RwrongphaseMAINpsnrstdseedF3V300-1500low\endcsname{\ensuremath{27.54}}
\expandafter\def\csname claim@finalW3RfixedwrongMAINpsnrstdseedF3V300-1500low\endcsname{\ensuremath{27.54}}
\expandafter\def\csname claim@finalW3RungatedMAINpsnrstdseedF3V300-1500low\endcsname{\ensuremath{27.54}}
\expandafter\def\csname claim@finalW3RneutralMAINpsnrstdseedF4C1000high\endcsname{\ensuremath{36.04}}
\expandafter\def\csname claim@finalW3RreverseMAINpsnrstdseedF4C1000high\endcsname{\ensuremath{36.04}}
\expandafter\def\csname claim@finalW3Rrotate90MAINpsnrstdseedF4C1000high\endcsname{\ensuremath{36.04}}
\expandafter\def\csname claim@finalW3RplaneMAINpsnrstdseedF4C1000high\endcsname{\ensuremath{36.04}}
\expandafter\def\csname claim@finalW3RnocarrierMAINpsnrstdseedF4C1000high\endcsname{\ensuremath{36.04}}
\expandafter\def\csname claim@finalW3RwrongphaseMAINpsnrstdseedF4C1000high\endcsname{\ensuremath{36.04}}
\expandafter\def\csname claim@finalW3RfixedwrongMAINpsnrstdseedF4C1000high\endcsname{\ensuremath{36.04}}
\expandafter\def\csname claim@finalW3RungatedMAINpsnrstdseedF4C1000high\endcsname{\ensuremath{36.04}}
\expandafter\def\csname claim@finalW3RneutralMAINpsnrstdseedF4C1000low\endcsname{\ensuremath{30.12}}
\expandafter\def\csname claim@finalW3RreverseMAINpsnrstdseedF4C1000low\endcsname{\ensuremath{30.12}}
\expandafter\def\csname claim@finalW3Rrotate90MAINpsnrstdseedF4C1000low\endcsname{\ensuremath{30.12}}
\expandafter\def\csname claim@finalW3RplaneMAINpsnrstdseedF4C1000low\endcsname{\ensuremath{30.12}}
\expandafter\def\csname claim@finalW3RnocarrierMAINpsnrstdseedF4C1000low\endcsname{\ensuremath{30.12}}
\expandafter\def\csname claim@finalW3RwrongphaseMAINpsnrstdseedF4C1000low\endcsname{\ensuremath{30.12}}
\expandafter\def\csname claim@finalW3RfixedwrongMAINpsnrstdseedF4C1000low\endcsname{\ensuremath{30.12}}
\expandafter\def\csname claim@finalW3RungatedMAINpsnrstdseedF4C1000low\endcsname{\ensuremath{30.12}}
\expandafter\def\csname claim@finalW3RneutralMAINpsnrstdseedF4V300-1500high\endcsname{\ensuremath{36.26}}
\expandafter\def\csname claim@finalW3RreverseMAINpsnrstdseedF4V300-1500high\endcsname{\ensuremath{36.26}}
\expandafter\def\csname claim@finalW3Rrotate90MAINpsnrstdseedF4V300-1500high\endcsname{\ensuremath{36.26}}
\expandafter\def\csname claim@finalW3RplaneMAINpsnrstdseedF4V300-1500high\endcsname{\ensuremath{36.26}}
\expandafter\def\csname claim@finalW3RnocarrierMAINpsnrstdseedF4V300-1500high\endcsname{\ensuremath{36.26}}
\expandafter\def\csname claim@finalW3RwrongphaseMAINpsnrstdseedF4V300-1500high\endcsname{\ensuremath{36.26}}
\expandafter\def\csname claim@finalW3RfixedwrongMAINpsnrstdseedF4V300-1500high\endcsname{\ensuremath{36.26}}
\expandafter\def\csname claim@finalW3RungatedMAINpsnrstdseedF4V300-1500high\endcsname{\ensuremath{36.26}}
\expandafter\def\csname claim@finalW3RneutralMAINpsnrstdseedF4V300-1500low\endcsname{\ensuremath{30.08}}
\expandafter\def\csname claim@finalW3RreverseMAINpsnrstdseedF4V300-1500low\endcsname{\ensuremath{30.08}}
\expandafter\def\csname claim@finalW3Rrotate90MAINpsnrstdseedF4V300-1500low\endcsname{\ensuremath{30.08}}
\expandafter\def\csname claim@finalW3RplaneMAINpsnrstdseedF4V300-1500low\endcsname{\ensuremath{30.08}}
\expandafter\def\csname claim@finalW3RnocarrierMAINpsnrstdseedF4V300-1500low\endcsname{\ensuremath{30.08}}
\expandafter\def\csname claim@finalW3RwrongphaseMAINpsnrstdseedF4V300-1500low\endcsname{\ensuremath{30.08}}
\expandafter\def\csname claim@finalW3RfixedwrongMAINpsnrstdseedF4V300-1500low\endcsname{\ensuremath{30.08}}
\expandafter\def\csname claim@finalW3RungatedMAINpsnrstdseedF4V300-1500low\endcsname{\ensuremath{30.08}}
\expandafter\def\csname claim@finalW3RneutralMAINpsnrstdseedF5C1000high\endcsname{\ensuremath{29.07}}
\expandafter\def\csname claim@finalW3RreverseMAINpsnrstdseedF5C1000high\endcsname{\ensuremath{29.07}}
\expandafter\def\csname claim@finalW3Rrotate90MAINpsnrstdseedF5C1000high\endcsname{\ensuremath{29.07}}
\expandafter\def\csname claim@finalW3RplaneMAINpsnrstdseedF5C1000high\endcsname{\ensuremath{29.07}}
\expandafter\def\csname claim@finalW3RnocarrierMAINpsnrstdseedF5C1000high\endcsname{\ensuremath{29.07}}
\expandafter\def\csname claim@finalW3RwrongphaseMAINpsnrstdseedF5C1000high\endcsname{\ensuremath{29.07}}
\expandafter\def\csname claim@finalW3RfixedwrongMAINpsnrstdseedF5C1000high\endcsname{\ensuremath{29.07}}
\expandafter\def\csname claim@finalW3RungatedMAINpsnrstdseedF5C1000high\endcsname{\ensuremath{29.07}}
\expandafter\def\csname claim@finalW3RneutralMAINpsnrstdseedF5C1000low\endcsname{\ensuremath{24.31}}
\expandafter\def\csname claim@finalW3RreverseMAINpsnrstdseedF5C1000low\endcsname{\ensuremath{24.31}}
\expandafter\def\csname claim@finalW3Rrotate90MAINpsnrstdseedF5C1000low\endcsname{\ensuremath{24.31}}
\expandafter\def\csname claim@finalW3RplaneMAINpsnrstdseedF5C1000low\endcsname{\ensuremath{24.31}}
\expandafter\def\csname claim@finalW3RnocarrierMAINpsnrstdseedF5C1000low\endcsname{\ensuremath{24.31}}
\expandafter\def\csname claim@finalW3RwrongphaseMAINpsnrstdseedF5C1000low\endcsname{\ensuremath{24.31}}
\expandafter\def\csname claim@finalW3RfixedwrongMAINpsnrstdseedF5C1000low\endcsname{\ensuremath{24.31}}
\expandafter\def\csname claim@finalW3RungatedMAINpsnrstdseedF5C1000low\endcsname{\ensuremath{24.31}}
\expandafter\def\csname claim@finalW3RneutralMAINpsnrstdseedF5V300-1500high\endcsname{\ensuremath{29.09}}
\expandafter\def\csname claim@finalW3RreverseMAINpsnrstdseedF5V300-1500high\endcsname{\ensuremath{29.09}}
\expandafter\def\csname claim@finalW3Rrotate90MAINpsnrstdseedF5V300-1500high\endcsname{\ensuremath{29.09}}
\expandafter\def\csname claim@finalW3RplaneMAINpsnrstdseedF5V300-1500high\endcsname{\ensuremath{29.09}}
\expandafter\def\csname claim@finalW3RnocarrierMAINpsnrstdseedF5V300-1500high\endcsname{\ensuremath{29.09}}
\expandafter\def\csname claim@finalW3RwrongphaseMAINpsnrstdseedF5V300-1500high\endcsname{\ensuremath{29.09}}
\expandafter\def\csname claim@finalW3RfixedwrongMAINpsnrstdseedF5V300-1500high\endcsname{\ensuremath{29.09}}
\expandafter\def\csname claim@finalW3RungatedMAINpsnrstdseedF5V300-1500high\endcsname{\ensuremath{29.09}}
\expandafter\def\csname claim@finalW3RneutralMAINpsnrstdseedF5V300-1500low\endcsname{\ensuremath{24.25}}
\expandafter\def\csname claim@finalW3RreverseMAINpsnrstdseedF5V300-1500low\endcsname{\ensuremath{24.25}}
\expandafter\def\csname claim@finalW3Rrotate90MAINpsnrstdseedF5V300-1500low\endcsname{\ensuremath{24.25}}
\expandafter\def\csname claim@finalW3RplaneMAINpsnrstdseedF5V300-1500low\endcsname{\ensuremath{24.25}}
\expandafter\def\csname claim@finalW3RnocarrierMAINpsnrstdseedF5V300-1500low\endcsname{\ensuremath{24.25}}
\expandafter\def\csname claim@finalW3RwrongphaseMAINpsnrstdseedF5V300-1500low\endcsname{\ensuremath{24.25}}
\expandafter\def\csname claim@finalW3RfixedwrongMAINpsnrstdseedF5V300-1500low\endcsname{\ensuremath{24.25}}
\expandafter\def\csname claim@finalW3RungatedMAINpsnrstdseedF5V300-1500low\endcsname{\ensuremath{24.25}}
\expandafter\def\csname claim@finalW3RneutralMAINpsnrstdseedF6C1000high\endcsname{\ensuremath{39.68}}
\expandafter\def\csname claim@finalW3RreverseMAINpsnrstdseedF6C1000high\endcsname{\ensuremath{39.68}}
\expandafter\def\csname claim@finalW3Rrotate90MAINpsnrstdseedF6C1000high\endcsname{\ensuremath{39.68}}
\expandafter\def\csname claim@finalW3RplaneMAINpsnrstdseedF6C1000high\endcsname{\ensuremath{39.68}}
\expandafter\def\csname claim@finalW3RnocarrierMAINpsnrstdseedF6C1000high\endcsname{\ensuremath{39.68}}
\expandafter\def\csname claim@finalW3RwrongphaseMAINpsnrstdseedF6C1000high\endcsname{\ensuremath{39.68}}
\expandafter\def\csname claim@finalW3RfixedwrongMAINpsnrstdseedF6C1000high\endcsname{\ensuremath{39.68}}
\expandafter\def\csname claim@finalW3RungatedMAINpsnrstdseedF6C1000high\endcsname{\ensuremath{39.68}}
\expandafter\def\csname claim@finalW3RneutralMAINpsnrstdseedF6C1000low\endcsname{\ensuremath{30.56}}
\expandafter\def\csname claim@finalW3RreverseMAINpsnrstdseedF6C1000low\endcsname{\ensuremath{30.56}}
\expandafter\def\csname claim@finalW3Rrotate90MAINpsnrstdseedF6C1000low\endcsname{\ensuremath{30.56}}
\expandafter\def\csname claim@finalW3RplaneMAINpsnrstdseedF6C1000low\endcsname{\ensuremath{30.56}}
\expandafter\def\csname claim@finalW3RnocarrierMAINpsnrstdseedF6C1000low\endcsname{\ensuremath{30.56}}
\expandafter\def\csname claim@finalW3RwrongphaseMAINpsnrstdseedF6C1000low\endcsname{\ensuremath{30.56}}
\expandafter\def\csname claim@finalW3RfixedwrongMAINpsnrstdseedF6C1000low\endcsname{\ensuremath{30.56}}
\expandafter\def\csname claim@finalW3RungatedMAINpsnrstdseedF6C1000low\endcsname{\ensuremath{30.56}}
\expandafter\def\csname claim@finalW3RneutralMAINpsnrstdseedF6V300-1500high\endcsname{\ensuremath{38.11}}
\expandafter\def\csname claim@finalW3RreverseMAINpsnrstdseedF6V300-1500high\endcsname{\ensuremath{38.11}}
\expandafter\def\csname claim@finalW3Rrotate90MAINpsnrstdseedF6V300-1500high\endcsname{\ensuremath{38.11}}
\expandafter\def\csname claim@finalW3RplaneMAINpsnrstdseedF6V300-1500high\endcsname{\ensuremath{38.11}}
\expandafter\def\csname claim@finalW3RnocarrierMAINpsnrstdseedF6V300-1500high\endcsname{\ensuremath{38.11}}
\expandafter\def\csname claim@finalW3RwrongphaseMAINpsnrstdseedF6V300-1500high\endcsname{\ensuremath{38.11}}
\expandafter\def\csname claim@finalW3RfixedwrongMAINpsnrstdseedF6V300-1500high\endcsname{\ensuremath{38.11}}
\expandafter\def\csname claim@finalW3RungatedMAINpsnrstdseedF6V300-1500high\endcsname{\ensuremath{38.11}}
\expandafter\def\csname claim@finalW3RneutralMAINpsnrstdseedF6V300-1500low\endcsname{\ensuremath{29.96}}
\expandafter\def\csname claim@finalW3RreverseMAINpsnrstdseedF6V300-1500low\endcsname{\ensuremath{29.96}}
\expandafter\def\csname claim@finalW3Rrotate90MAINpsnrstdseedF6V300-1500low\endcsname{\ensuremath{29.96}}
\expandafter\def\csname claim@finalW3RplaneMAINpsnrstdseedF6V300-1500low\endcsname{\ensuremath{29.96}}
\expandafter\def\csname claim@finalW3RnocarrierMAINpsnrstdseedF6V300-1500low\endcsname{\ensuremath{29.96}}
\expandafter\def\csname claim@finalW3RwrongphaseMAINpsnrstdseedF6V300-1500low\endcsname{\ensuremath{29.96}}
\expandafter\def\csname claim@finalW3RfixedwrongMAINpsnrstdseedF6V300-1500low\endcsname{\ensuremath{29.96}}
\expandafter\def\csname claim@finalW3RungatedMAINpsnrstdseedF6V300-1500low\endcsname{\ensuremath{29.96}}
\expandafter\def\csname claim@finalW3RcandidateSHIFTpsnrstdseedF1V300-1500high\endcsname{\ensuremath{15.45}}
\expandafter\def\csname claim@finalW3RGFtimeSHIFTpsnrstdseedF1V300-1500high\endcsname{\ensuremath{15.45}}
\expandafter\def\csname claim@finalW3RFtimeSHIFTpsnrstdseedF1V300-1500high\endcsname{\ensuremath{15.15}}
\expandafter\def\csname claim@finalW3RguardedSHIFTpsnrstdseedF1V300-1500high\endcsname{\ensuremath{15.45}}
\expandafter\def\csname claim@finalW3RcandidateSHIFTpsnrstdseedF1V300-1500low\endcsname{\ensuremath{13.60}}
\expandafter\def\csname claim@finalW3RGFtimeSHIFTpsnrstdseedF1V300-1500low\endcsname{\ensuremath{13.58}}
\expandafter\def\csname claim@finalW3RFtimeSHIFTpsnrstdseedF1V300-1500low\endcsname{\ensuremath{13.99}}
\expandafter\def\csname claim@finalW3RguardedSHIFTpsnrstdseedF1V300-1500low\endcsname{\ensuremath{13.62}}
\expandafter\def\csname claim@finalW3RcandidateSHIFTpsnrstdseedF2V300-1500high\endcsname{\ensuremath{14.52}}
\expandafter\def\csname claim@finalW3RGFtimeSHIFTpsnrstdseedF2V300-1500high\endcsname{\ensuremath{14.57}}
\expandafter\def\csname claim@finalW3RFtimeSHIFTpsnrstdseedF2V300-1500high\endcsname{\ensuremath{14.32}}
\expandafter\def\csname claim@finalW3RguardedSHIFTpsnrstdseedF2V300-1500high\endcsname{\ensuremath{14.55}}
\expandafter\def\csname claim@finalW3RcandidateSHIFTpsnrstdseedF2V300-1500low\endcsname{\ensuremath{14.09}}
\expandafter\def\csname claim@finalW3RGFtimeSHIFTpsnrstdseedF2V300-1500low\endcsname{\ensuremath{14.11}}
\expandafter\def\csname claim@finalW3RFtimeSHIFTpsnrstdseedF2V300-1500low\endcsname{\ensuremath{14.29}}
\expandafter\def\csname claim@finalW3RguardedSHIFTpsnrstdseedF2V300-1500low\endcsname{\ensuremath{14.13}}
\expandafter\def\csname claim@finalW3RcandidateSHIFTpsnrstdseedF3V300-1500high\endcsname{\ensuremath{13.61}}
\expandafter\def\csname claim@finalW3RGFtimeSHIFTpsnrstdseedF3V300-1500high\endcsname{\ensuremath{13.88}}
\expandafter\def\csname claim@finalW3RFtimeSHIFTpsnrstdseedF3V300-1500high\endcsname{\ensuremath{14.15}}
\expandafter\def\csname claim@finalW3RguardedSHIFTpsnrstdseedF3V300-1500high\endcsname{\ensuremath{13.63}}
\expandafter\def\csname claim@finalW3RcandidateSHIFTpsnrstdseedF3V300-1500low\endcsname{\ensuremath{14.43}}
\expandafter\def\csname claim@finalW3RGFtimeSHIFTpsnrstdseedF3V300-1500low\endcsname{\ensuremath{14.45}}
\expandafter\def\csname claim@finalW3RFtimeSHIFTpsnrstdseedF3V300-1500low\endcsname{\ensuremath{14.34}}
\expandafter\def\csname claim@finalW3RguardedSHIFTpsnrstdseedF3V300-1500low\endcsname{\ensuremath{14.46}}
\expandafter\def\csname claim@finalW3RcandidateSHIFTpsnrstdseedF4V300-1500high\endcsname{\ensuremath{14.99}}
\expandafter\def\csname claim@finalW3RGFtimeSHIFTpsnrstdseedF4V300-1500high\endcsname{\ensuremath{14.97}}
\expandafter\def\csname claim@finalW3RFtimeSHIFTpsnrstdseedF4V300-1500high\endcsname{\ensuremath{14.88}}
\expandafter\def\csname claim@finalW3RguardedSHIFTpsnrstdseedF4V300-1500high\endcsname{\ensuremath{14.97}}
\expandafter\def\csname claim@finalW3RcandidateSHIFTpsnrstdseedF4V300-1500low\endcsname{\ensuremath{14.38}}
\expandafter\def\csname claim@finalW3RGFtimeSHIFTpsnrstdseedF4V300-1500low\endcsname{\ensuremath{14.39}}
\expandafter\def\csname claim@finalW3RFtimeSHIFTpsnrstdseedF4V300-1500low\endcsname{\ensuremath{14.31}}
\expandafter\def\csname claim@finalW3RguardedSHIFTpsnrstdseedF4V300-1500low\endcsname{\ensuremath{14.38}}
\expandafter\def\csname claim@finalW3RcandidateSHIFTpsnrstdseedF5V300-1500high\endcsname{\ensuremath{14.16}}
\expandafter\def\csname claim@finalW3RGFtimeSHIFTpsnrstdseedF5V300-1500high\endcsname{\ensuremath{14.18}}
\expandafter\def\csname claim@finalW3RFtimeSHIFTpsnrstdseedF5V300-1500high\endcsname{\ensuremath{14.34}}
\expandafter\def\csname claim@finalW3RguardedSHIFTpsnrstdseedF5V300-1500high\endcsname{\ensuremath{14.19}}
\expandafter\def\csname claim@finalW3RcandidateSHIFTpsnrstdseedF5V300-1500low\endcsname{\ensuremath{13.66}}
\expandafter\def\csname claim@finalW3RGFtimeSHIFTpsnrstdseedF5V300-1500low\endcsname{\ensuremath{13.66}}
\expandafter\def\csname claim@finalW3RFtimeSHIFTpsnrstdseedF5V300-1500low\endcsname{\ensuremath{13.52}}
\expandafter\def\csname claim@finalW3RguardedSHIFTpsnrstdseedF5V300-1500low\endcsname{\ensuremath{13.74}}
\expandafter\def\csname claim@finalW3RcandidateSHIFTpsnrstdseedF6V300-1500high\endcsname{\ensuremath{14.74}}
\expandafter\def\csname claim@finalW3RGFtimeSHIFTpsnrstdseedF6V300-1500high\endcsname{\ensuremath{15.27}}
\expandafter\def\csname claim@finalW3RFtimeSHIFTpsnrstdseedF6V300-1500high\endcsname{\ensuremath{14.49}}
\expandafter\def\csname claim@finalW3RguardedSHIFTpsnrstdseedF6V300-1500high\endcsname{\ensuremath{14.76}}
\expandafter\def\csname claim@finalW3RcandidateSHIFTpsnrstdseedF6V300-1500low\endcsname{\ensuremath{13.61}}
\expandafter\def\csname claim@finalW3RGFtimeSHIFTpsnrstdseedF6V300-1500low\endcsname{\ensuremath{13.25}}
\expandafter\def\csname claim@finalW3RFtimeSHIFTpsnrstdseedF6V300-1500low\endcsname{\ensuremath{13.09}}
\expandafter\def\csname claim@finalW3RguardedSHIFTpsnrstdseedF6V300-1500low\endcsname{\ensuremath{13.59}}
\expandafter\def\csname claim@finalW3RcandidateCALpsnrstdseedF1V300-1500high\endcsname{\ensuremath{26.77}}
\expandafter\def\csname claim@finalW3RcandidateCALpsnrstdseedF1V300-1500low\endcsname{\ensuremath{22.86}}
\expandafter\def\csname claim@finalW3RcandidateCALpsnrstdseedF2V300-1500high\endcsname{\ensuremath{22.78}}
\expandafter\def\csname claim@finalW3RcandidateCALpsnrstdseedF2V300-1500low\endcsname{\ensuremath{24.51}}
\expandafter\def\csname claim@finalW3RcandidateCALpsnrstdseedF3V300-1500high\endcsname{\ensuremath{24.52}}
\expandafter\def\csname claim@finalW3RcandidateCALpsnrstdseedF3V300-1500low\endcsname{\ensuremath{28.14}}
\expandafter\def\csname claim@finalW3RcandidateCALpsnrstdseedF4V300-1500high\endcsname{\ensuremath{28.13}}
\expandafter\def\csname claim@finalW3RcandidateCALpsnrstdseedF4V300-1500low\endcsname{\ensuremath{27.90}}
\expandafter\def\csname claim@finalW3RcandidateCALpsnrstdseedF5V300-1500high\endcsname{\ensuremath{23.81}}
\expandafter\def\csname claim@finalW3RcandidateCALpsnrstdseedF5V300-1500low\endcsname{\ensuremath{25.12}}
\expandafter\def\csname claim@finalW3RcandidateCALpsnrstdseedF6V300-1500high\endcsname{\ensuremath{26.14}}
\expandafter\def\csname claim@finalW3RcandidateCALpsnrstdseedF6V300-1500low\endcsname{\ensuremath{22.61}}
\expandafter\def\csname claim@finalW3RcandidateEXTpsnrstdseedF1C1000high\endcsname{\ensuremath{36.24}}
\expandafter\def\csname claim@finalW3RGFtimeEXTpsnrstdseedF1C1000high\endcsname{\ensuremath{36.31}}
\expandafter\def\csname claim@finalW3RcandidateEXTpsnrstdseedF1C1000low\endcsname{\ensuremath{31.72}}
\expandafter\def\csname claim@finalW3RGFtimeEXTpsnrstdseedF1C1000low\endcsname{\ensuremath{31.95}}
\expandafter\def\csname claim@finalW3RcandidateEXTpsnrstdseedF2C1000high\endcsname{\ensuremath{29.07}}
\expandafter\def\csname claim@finalW3RGFtimeEXTpsnrstdseedF2C1000high\endcsname{\ensuremath{29.00}}
\expandafter\def\csname claim@finalW3RcandidateEXTpsnrstdseedF2C1000low\endcsname{\ensuremath{27.23}}
\expandafter\def\csname claim@finalW3RGFtimeEXTpsnrstdseedF2C1000low\endcsname{\ensuremath{26.94}}
\expandafter\def\csname claim@finalW3RcandidateEXTpsnrstdseedF3C1000high\endcsname{\ensuremath{32.66}}
\expandafter\def\csname claim@finalW3RGFtimeEXTpsnrstdseedF3C1000high\endcsname{\ensuremath{32.61}}
\expandafter\def\csname claim@finalW3RcandidateEXTpsnrstdseedF3C1000low\endcsname{\ensuremath{28.12}}
\expandafter\def\csname claim@finalW3RGFtimeEXTpsnrstdseedF3C1000low\endcsname{\ensuremath{28.36}}
\expandafter\def\csname claim@finalW3RcandidateEXTpsnrstdseedF4C1000high\endcsname{\ensuremath{35.75}}
\expandafter\def\csname claim@finalW3RGFtimeEXTpsnrstdseedF4C1000high\endcsname{\ensuremath{35.75}}
\expandafter\def\csname claim@finalW3RcandidateEXTpsnrstdseedF4C1000low\endcsname{\ensuremath{29.94}}
\expandafter\def\csname claim@finalW3RGFtimeEXTpsnrstdseedF4C1000low\endcsname{\ensuremath{29.85}}
\expandafter\def\csname claim@finalW3RcandidateEXTpsnrstdseedF5C1000high\endcsname{\ensuremath{28.76}}
\expandafter\def\csname claim@finalW3RGFtimeEXTpsnrstdseedF5C1000high\endcsname{\ensuremath{30.29}}
\expandafter\def\csname claim@finalW3RcandidateEXTpsnrstdseedF5C1000low\endcsname{\ensuremath{24.28}}
\expandafter\def\csname claim@finalW3RGFtimeEXTpsnrstdseedF5C1000low\endcsname{\ensuremath{25.19}}
\expandafter\def\csname claim@finalW3RcandidateEXTpsnrstdseedF6C1000high\endcsname{\ensuremath{39.72}}
\expandafter\def\csname claim@finalW3RGFtimeEXTpsnrstdseedF6C1000high\endcsname{\ensuremath{39.76}}
\expandafter\def\csname claim@finalW3RcandidateEXTpsnrstdseedF6C1000low\endcsname{\ensuremath{30.52}}
\expandafter\def\csname claim@finalW3RGFtimeEXTpsnrstdseedF6C1000low\endcsname{\ensuremath{30.70}}
\expandafter\def\csname claim@finalW4EDIMAINpsnrstdseedF1C1000high\endcsname{\ensuremath{14.31}}
\expandafter\def\csname claim@finalW4BADMAINpsnrstdseedF1C1000high\endcsname{\ensuremath{17.82}}
\expandafter\def\csname claim@finalW4EDMAINpsnrstdseedF1C1000high\endcsname{\ensuremath{24.83}}
\expandafter\def\csname claim@finalW4EVMAINpsnrstdseedF1C1000high\endcsname{\ensuremath{13.76}}
\expandafter\def\csname claim@finalW4EDIMAINpsnrstdseedF1C1000low\endcsname{\ensuremath{14.38}}
\expandafter\def\csname claim@finalW4BADMAINpsnrstdseedF1C1000low\endcsname{\ensuremath{17.06}}
\expandafter\def\csname claim@finalW4EDMAINpsnrstdseedF1C1000low\endcsname{\ensuremath{26.82}}
\expandafter\def\csname claim@finalW4EVMAINpsnrstdseedF1C1000low\endcsname{\ensuremath{19.31}}
\expandafter\def\csname claim@finalW4EDIMAINpsnrstdseedF1V300-1500high\endcsname{\ensuremath{14.55}}
\expandafter\def\csname claim@finalW4BADMAINpsnrstdseedF1V300-1500high\endcsname{\ensuremath{19.25}}
\expandafter\def\csname claim@finalW4EDMAINpsnrstdseedF1V300-1500high\endcsname{\ensuremath{27.75}}
\expandafter\def\csname claim@finalW4EVMAINpsnrstdseedF1V300-1500high\endcsname{\ensuremath{13.44}}
\expandafter\def\csname claim@finalW4EDIMAINpsnrstdseedF1V300-1500low\endcsname{\ensuremath{15.33}}
\expandafter\def\csname claim@finalW4BADMAINpsnrstdseedF1V300-1500low\endcsname{\ensuremath{17.65}}
\expandafter\def\csname claim@finalW4EDMAINpsnrstdseedF1V300-1500low\endcsname{\ensuremath{27.24}}
\expandafter\def\csname claim@finalW4EVMAINpsnrstdseedF1V300-1500low\endcsname{\ensuremath{18.78}}
\expandafter\def\csname claim@finalW4EDIMAINpsnrstdseedF2C1000high\endcsname{\ensuremath{11.83}}
\expandafter\def\csname claim@finalW4BADMAINpsnrstdseedF2C1000high\endcsname{\ensuremath{13.17}}
\expandafter\def\csname claim@finalW4EDMAINpsnrstdseedF2C1000high\endcsname{\ensuremath{23.23}}
\expandafter\def\csname claim@finalW4EVMAINpsnrstdseedF2C1000high\endcsname{\ensuremath{12.65}}
\expandafter\def\csname claim@finalW4EDIMAINpsnrstdseedF2C1000low\endcsname{\ensuremath{16.20}}
\expandafter\def\csname claim@finalW4BADMAINpsnrstdseedF2C1000low\endcsname{\ensuremath{15.30}}
\expandafter\def\csname claim@finalW4EDMAINpsnrstdseedF2C1000low\endcsname{\ensuremath{24.25}}
\expandafter\def\csname claim@finalW4EVMAINpsnrstdseedF2C1000low\endcsname{\ensuremath{19.71}}
\expandafter\def\csname claim@finalW4EDIMAINpsnrstdseedF2V300-1500high\endcsname{\ensuremath{11.80}}
\expandafter\def\csname claim@finalW4BADMAINpsnrstdseedF2V300-1500high\endcsname{\ensuremath{14.46}}
\expandafter\def\csname claim@finalW4EDMAINpsnrstdseedF2V300-1500high\endcsname{\ensuremath{24.62}}
\expandafter\def\csname claim@finalW4EVMAINpsnrstdseedF2V300-1500high\endcsname{\ensuremath{12.73}}
\expandafter\def\csname claim@finalW4EDIMAINpsnrstdseedF2V300-1500low\endcsname{\ensuremath{15.41}}
\expandafter\def\csname claim@finalW4BADMAINpsnrstdseedF2V300-1500low\endcsname{\ensuremath{14.93}}
\expandafter\def\csname claim@finalW4EDMAINpsnrstdseedF2V300-1500low\endcsname{\ensuremath{24.96}}
\expandafter\def\csname claim@finalW4EVMAINpsnrstdseedF2V300-1500low\endcsname{\ensuremath{19.37}}
\expandafter\def\csname claim@finalW4EDIMAINpsnrstdseedF3C1000high\endcsname{\ensuremath{15.60}}
\expandafter\def\csname claim@finalW4BADMAINpsnrstdseedF3C1000high\endcsname{\ensuremath{17.64}}
\expandafter\def\csname claim@finalW4EDMAINpsnrstdseedF3C1000high\endcsname{\ensuremath{29.75}}
\expandafter\def\csname claim@finalW4EVMAINpsnrstdseedF3C1000high\endcsname{\ensuremath{15.57}}
\expandafter\def\csname claim@finalW4EDIMAINpsnrstdseedF3C1000low\endcsname{\ensuremath{16.91}}
\expandafter\def\csname claim@finalW4BADMAINpsnrstdseedF3C1000low\endcsname{\ensuremath{17.52}}
\expandafter\def\csname claim@finalW4EDMAINpsnrstdseedF3C1000low\endcsname{\ensuremath{26.03}}
\expandafter\def\csname claim@finalW4EVMAINpsnrstdseedF3C1000low\endcsname{\ensuremath{17.61}}
\expandafter\def\csname claim@finalW4EDIMAINpsnrstdseedF3V300-1500high\endcsname{\ensuremath{15.65}}
\expandafter\def\csname claim@finalW4BADMAINpsnrstdseedF3V300-1500high\endcsname{\ensuremath{17.70}}
\expandafter\def\csname claim@finalW4EDMAINpsnrstdseedF3V300-1500high\endcsname{\ensuremath{30.90}}
\expandafter\def\csname claim@finalW4EVMAINpsnrstdseedF3V300-1500high\endcsname{\ensuremath{18.20}}
\expandafter\def\csname claim@finalW4EDIMAINpsnrstdseedF3V300-1500low\endcsname{\ensuremath{16.58}}
\expandafter\def\csname claim@finalW4BADMAINpsnrstdseedF3V300-1500low\endcsname{\ensuremath{17.72}}
\expandafter\def\csname claim@finalW4EDMAINpsnrstdseedF3V300-1500low\endcsname{\ensuremath{26.18}}
\expandafter\def\csname claim@finalW4EVMAINpsnrstdseedF3V300-1500low\endcsname{\ensuremath{22.28}}
\expandafter\def\csname claim@finalW4EDIMAINpsnrstdseedF4C1000high\endcsname{\ensuremath{12.59}}
\expandafter\def\csname claim@finalW4BADMAINpsnrstdseedF4C1000high\endcsname{\ensuremath{20.14}}
\expandafter\def\csname claim@finalW4EDMAINpsnrstdseedF4C1000high\endcsname{\ensuremath{26.57}}
\expandafter\def\csname claim@finalW4EVMAINpsnrstdseedF4C1000high\endcsname{\ensuremath{14.07}}
\expandafter\def\csname claim@finalW4EDIMAINpsnrstdseedF4C1000low\endcsname{\ensuremath{13.18}}
\expandafter\def\csname claim@finalW4BADMAINpsnrstdseedF4C1000low\endcsname{\ensuremath{14.42}}
\expandafter\def\csname claim@finalW4EDMAINpsnrstdseedF4C1000low\endcsname{\ensuremath{27.80}}
\expandafter\def\csname claim@finalW4EVMAINpsnrstdseedF4C1000low\endcsname{\ensuremath{19.84}}
\expandafter\def\csname claim@finalW4EDIMAINpsnrstdseedF4V300-1500high\endcsname{\ensuremath{13.14}}
\expandafter\def\csname claim@finalW4BADMAINpsnrstdseedF4V300-1500high\endcsname{\ensuremath{20.74}}
\expandafter\def\csname claim@finalW4EDMAINpsnrstdseedF4V300-1500high\endcsname{\ensuremath{27.62}}
\expandafter\def\csname claim@finalW4EVMAINpsnrstdseedF4V300-1500high\endcsname{\ensuremath{13.36}}
\expandafter\def\csname claim@finalW4EDIMAINpsnrstdseedF4V300-1500low\endcsname{\ensuremath{12.97}}
\expandafter\def\csname claim@finalW4BADMAINpsnrstdseedF4V300-1500low\endcsname{\ensuremath{14.61}}
\expandafter\def\csname claim@finalW4EDMAINpsnrstdseedF4V300-1500low\endcsname{\ensuremath{28.69}}
\expandafter\def\csname claim@finalW4EVMAINpsnrstdseedF4V300-1500low\endcsname{\ensuremath{21.79}}
\expandafter\def\csname claim@finalW4EDIMAINpsnrstdseedF5C1000high\endcsname{\ensuremath{12.21}}
\expandafter\def\csname claim@finalW4BADMAINpsnrstdseedF5C1000high\endcsname{\ensuremath{15.53}}
\expandafter\def\csname claim@finalW4EDMAINpsnrstdseedF5C1000high\endcsname{\ensuremath{23.17}}
\expandafter\def\csname claim@finalW4EVMAINpsnrstdseedF5C1000high\endcsname{\ensuremath{11.84}}
\expandafter\def\csname claim@finalW4EDIMAINpsnrstdseedF5C1000low\endcsname{\ensuremath{12.61}}
\expandafter\def\csname claim@finalW4BADMAINpsnrstdseedF5C1000low\endcsname{\ensuremath{12.79}}
\expandafter\def\csname claim@finalW4EDMAINpsnrstdseedF5C1000low\endcsname{\ensuremath{23.18}}
\expandafter\def\csname claim@finalW4EVMAINpsnrstdseedF5C1000low\endcsname{\ensuremath{20.39}}
\expandafter\def\csname claim@finalW4EDIMAINpsnrstdseedF5V300-1500high\endcsname{\ensuremath{12.29}}
\expandafter\def\csname claim@finalW4BADMAINpsnrstdseedF5V300-1500high\endcsname{\ensuremath{17.46}}
\expandafter\def\csname claim@finalW4EDMAINpsnrstdseedF5V300-1500high\endcsname{\ensuremath{24.22}}
\expandafter\def\csname claim@finalW4EVMAINpsnrstdseedF5V300-1500high\endcsname{\ensuremath{16.35}}
\expandafter\def\csname claim@finalW4EDIMAINpsnrstdseedF5V300-1500low\endcsname{\ensuremath{11.93}}
\expandafter\def\csname claim@finalW4BADMAINpsnrstdseedF5V300-1500low\endcsname{\ensuremath{12.86}}
\expandafter\def\csname claim@finalW4EDMAINpsnrstdseedF5V300-1500low\endcsname{\ensuremath{23.65}}
\expandafter\def\csname claim@finalW4EVMAINpsnrstdseedF5V300-1500low\endcsname{\ensuremath{19.10}}
\expandafter\def\csname claim@finalW4EDIMAINpsnrstdseedF6C1000high\endcsname{\ensuremath{13.97}}
\expandafter\def\csname claim@finalW4BADMAINpsnrstdseedF6C1000high\endcsname{\ensuremath{19.51}}
\expandafter\def\csname claim@finalW4EDMAINpsnrstdseedF6C1000high\endcsname{\ensuremath{24.20}}
\expandafter\def\csname claim@finalW4EVMAINpsnrstdseedF6C1000high\endcsname{\ensuremath{12.44}}
\expandafter\def\csname claim@finalW4EDIMAINpsnrstdseedF6C1000low\endcsname{\ensuremath{13.50}}
\expandafter\def\csname claim@finalW4BADMAINpsnrstdseedF6C1000low\endcsname{\ensuremath{14.49}}
\expandafter\def\csname claim@finalW4EDMAINpsnrstdseedF6C1000low\endcsname{\ensuremath{25.50}}
\expandafter\def\csname claim@finalW4EVMAINpsnrstdseedF6C1000low\endcsname{\ensuremath{19.56}}
\expandafter\def\csname claim@finalW4EDIMAINpsnrstdseedF6V300-1500high\endcsname{\ensuremath{13.67}}
\expandafter\def\csname claim@finalW4BADMAINpsnrstdseedF6V300-1500high\endcsname{\ensuremath{19.30}}
\expandafter\def\csname claim@finalW4EDMAINpsnrstdseedF6V300-1500high\endcsname{\ensuremath{26.26}}
\expandafter\def\csname claim@finalW4EVMAINpsnrstdseedF6V300-1500high\endcsname{\ensuremath{14.41}}
\expandafter\def\csname claim@finalW4EDIMAINpsnrstdseedF6V300-1500low\endcsname{\ensuremath{12.90}}
\expandafter\def\csname claim@finalW4BADMAINpsnrstdseedF6V300-1500low\endcsname{\ensuremath{14.48}}
\expandafter\def\csname claim@finalW4EDMAINpsnrstdseedF6V300-1500low\endcsname{\ensuremath{25.65}}
\expandafter\def\csname claim@finalW4EVMAINpsnrstdseedF6V300-1500low\endcsname{\ensuremath{21.57}}
\expandafter\def\csname claim@textGainlow\endcsname{\ensuremath{9.74}}
\expandafter\def\csname claim@textMarginlow\endcsname{\ensuremath{9.56}}
\expandafter\def\csname claim@textGainhigh\endcsname{\ensuremath{10.17}}
\expandafter\def\csname claim@textMarginhigh\endcsname{\ensuremath{10.05}}
\expandafter\def\csname claim@objectCount\endcsname{\ensuremath{6}}
\expandafter\def\csname claim@oursAllP\endcsname{\ensuremath{31.08}}
\expandafter\def\csname claim@oursAllFG\endcsname{\ensuremath{29.45}}
\expandafter\def\csname claim@oursAllL\endcsname{\ensuremath{0.0235}}
\expandafter\def\csname claim@oursAllS\endcsname{\ensuremath{0.9684}}
\expandafter\def\csname claim@oursAllT\endcsname{\ensuremath{360.46}}
\expandafter\def\csname claim@oursSteady\endcsname{\ensuremath{31.16}}
\expandafter\def\csname claim@oursRamp\endcsname{\ensuremath{30.99}}
\expandafter\def\csname claim@gfAllP\endcsname{\ensuremath{31.35}}
\expandafter\def\csname claim@gfAllFG\endcsname{\ensuremath{29.67}}
\expandafter\def\csname claim@gfAllL\endcsname{\ensuremath{0.0218}}
\expandafter\def\csname claim@gfAllS\endcsname{\ensuremath{0.9701}}
\expandafter\def\csname claim@gfAllT\endcsname{\ensuremath{360.46}}
\expandafter\def\csname claim@gfSteady\endcsname{\ensuremath{31.40}}
\expandafter\def\csname claim@gfRamp\endcsname{\ensuremath{31.31}}
\expandafter\def\csname claim@rgbAllP\endcsname{\ensuremath{25.96}}
\expandafter\def\csname claim@rgbAllFG\endcsname{\ensuremath{22.77}}
\expandafter\def\csname claim@rgbAllL\endcsname{\ensuremath{0.0542}}
\expandafter\def\csname claim@rgbAllS\endcsname{\ensuremath{0.9127}}
\expandafter\def\csname claim@rgbAllT\endcsname{\ensuremath{360.47}}
\expandafter\def\csname claim@rgbSteady\endcsname{\ensuremath{26.13}}
\expandafter\def\csname claim@rgbRamp\endcsname{\ensuremath{25.78}}
\expandafter\def\csname claim@fluxAllP\endcsname{\ensuremath{28.72}}
\expandafter\def\csname claim@fluxAllFG\endcsname{\ensuremath{26.40}}
\expandafter\def\csname claim@fluxAllL\endcsname{\ensuremath{0.0490}}
\expandafter\def\csname claim@fluxAllS\endcsname{\ensuremath{0.9495}}
\expandafter\def\csname claim@fluxAllT\endcsname{\ensuremath{360.50}}
\expandafter\def\csname claim@fluxSteady\endcsname{\ensuremath{28.65}}
\expandafter\def\csname claim@fluxRamp\endcsname{\ensuremath{28.79}}
\expandafter\def\csname claim@scalarAllP\endcsname{\ensuremath{28.50}}
\expandafter\def\csname claim@scalarAllFG\endcsname{\ensuremath{25.76}}
\expandafter\def\csname claim@scalarAllL\endcsname{\ensuremath{0.0527}}
\expandafter\def\csname claim@scalarAllS\endcsname{\ensuremath{0.9447}}
\expandafter\def\csname claim@scalarAllT\endcsname{\ensuremath{360.50}}
\expandafter\def\csname claim@scalarSteady\endcsname{\ensuremath{28.38}}
\expandafter\def\csname claim@scalarRamp\endcsname{\ensuremath{28.62}}
\expandafter\def\csname claim@oursRGBPercent\endcsname{\ensuremath{56.7}}
\expandafter\def\csname claim@oursRGBGain\endcsname{\ensuremath{5.12}}
\expandafter\def\csname claim@mainPairN\endcsname{\ensuremath{36}}
\expandafter\def\csname claim@costGap\endcsname{\ensuremath{-0.27}}
\expandafter\def\csname claim@mainR1Admit\endcsname{\ensuremath{9}}
\expandafter\def\csname claim@mainR1Decline\endcsname{\ensuremath{27}}
\expandafter\def\csname claim@mainAdmitCost\endcsname{\ensuremath{1271.50}}
\expandafter\def\csname claim@routeAdmitpsnr\endcsname{\ensuremath{-0.979}}
\expandafter\def\csname claim@routeDeclinepsnr\endcsname{\ensuremath{-0.039}}
\expandafter\def\csname claim@traceCoarse\endcsname{\ensuremath{5.656}}
\expandafter\def\csname claim@traceLaw\endcsname{\ensuremath{14.28}}
\expandafter\def\csname claim@traceAxis\endcsname{\ensuremath{0.277}}
\expandafter\def\csname claim@traceRmse\endcsname{\ensuremath{1160.2}}
\expandafter\def\csname claim@rgbObjRawP\endcsname{\ensuremath{0.03125}}
\expandafter\def\csname claim@rgbObjHolm\endcsname{\ensuremath{0.9375}}
\expandafter\def\csname claim@rgbObjMin\endcsname{\ensuremath{1.35}}
\expandafter\def\csname claim@fitEDIService\endcsname{\ensuremath{1387.9}}
\expandafter\def\csname claim@pairedWinsED\endcsname{\ensuremath{12}}
\expandafter\def\csname claim@pairedMinED\endcsname{\ensuremath{1.58}}
\expandafter\def\csname claim@pairedMaxED\endcsname{\ensuremath{10.27}}
\expandafter\def\csname claim@lpipsShareED\endcsname{\ensuremath{66.7}}
\expandafter\def\csname claim@chargeRatioED\endcsname{\ensuremath{4.02}}
\expandafter\def\csname claim@gainVsED\endcsname{\ensuremath{5.09}}
\expandafter\def\csname claim@gainVsEV\endcsname{\ensuremath{14.04}}
\expandafter\def\csname claim@gainVsBAD\endcsname{\ensuremath{14.52}}
\expandafter\def\csname claim@gainVsEDI\endcsname{\ensuremath{17.15}}
\expandafter\def\csname claim@allEDISteady\endcsname{\ensuremath{14.04}}
\expandafter\def\csname claim@allEDIRamp\endcsname{\ensuremath{14.26}}
\expandafter\def\csname claim@allEDIAllP\endcsname{\ensuremath{14.15}}
\expandafter\def\csname claim@allEDIAllFG\endcsname{\ensuremath{7.67}}
\expandafter\def\csname claim@allEDIAllS\endcsname{\ensuremath{0.7974}}
\expandafter\def\csname claim@allEDIAllL\endcsname{\ensuremath{0.3117}}
\expandafter\def\csname claim@allEDIAllT\endcsname{\ensuremath{460.80}}
\expandafter\def\csname claim@allBADSteady\endcsname{\ensuremath{16.41}}
\expandafter\def\csname claim@allBADRamp\endcsname{\ensuremath{16.77}}
\expandafter\def\csname claim@allBADAllP\endcsname{\ensuremath{16.59}}
\expandafter\def\csname claim@allBADAllFG\endcsname{\ensuremath{10.95}}
\expandafter\def\csname claim@allBADAllS\endcsname{\ensuremath{0.7820}}
\expandafter\def\csname claim@allBADAllL\endcsname{\ensuremath{0.1926}}
\expandafter\def\csname claim@allBADAllT\endcsname{\ensuremath{2065.60}}
\expandafter\def\csname claim@adapterSamples\endcsname{\ensuremath{24576}}
\expandafter\def\csname claim@adapterMAE\endcsname{\ensuremath{1.94\!\times\!10^{-5}}}
\expandafter\def\csname claim@adapterTrain\endcsname{\ensuremath{0.0059}}
\expandafter\def\csname claim@adapterChanged\endcsname{\ensuremath{4}}
\expandafter\def\csname claim@adapterScalar\endcsname{\ensuremath{9437184}}
\expandafter\def\csname claim@adapterCode\endcsname{\ensuremath{1}}
\expandafter\def\csname claim@adapterMass\endcsname{\ensuremath{99.95}}
\expandafter\def\csname claim@adapterAdvance\endcsname{\ensuremath{60}}
\expandafter\def\csname claim@adapterThreshold\endcsname{\ensuremath{0.05}}
\expandafter\def\csname claim@adapterCount\endcsname{\ensuremath{36}}
\expandafter\def\csname claim@adapterEarly\endcsname{\ensuremath{0.010}}
\expandafter\def\csname claim@adapterFov\endcsname{\ensuremath{30.258}}
\expandafter\def\csname claim@adapterDelay\endcsname{\ensuremath{0.090}}
\expandafter\def\csname claim@adapterSupport\endcsname{\ensuremath{86.51}}
\expandafter\def\csname claim@adapterSec\endcsname{\ensuremath{1272.4}}
\expandafter\def\csname claim@adapterLimit\endcsname{\ensuremath{1260}}

%% file: sections/abstract.tex
\begin{abstract}\fontsize{9}{10.15}\selectfont\itshape
Under fast rotation without a shaft encoder, finite RGB exposures blur motion and create transfer zeros that erase periodic textures. Prior methods rely on frame-only deblurring, coaxial beam splitters, or 2D alignment and generative priors to fuse monochrome events. Yet frame-only methods cannot invert nulled frequencies, and coaxial optics lose light and demand tight alignment. Separating cameras introduces depth parallax that breaks 2D warps on non-convex surfaces, and monochrome events leave color order ambiguous at exposure zeros. We present \textbf{OrthoSpin-GS}, an encoder-free non-coaxial framework that separates cross-orbit 3D reconstruction from conditional color recovery. It recovers rotation from swept silhouettes and event timing, then fits a shared 3D Gaussian field on native rays with analytic streaks and scale-free event-ray supervision. We further characterize the joint null space, infer missing colors from low-frequency color lines, and apply luminance-preserving chroma updates after screening and two-view phase checks. On \val{objectCount} unseen simulated objects, our joint backbone attains \val{oursAllP}~dB PSNR (\val{oursRGBGain}~dB over RGB-only, \val{oursRGBPercent}\% lower LPIPS) and outperforms EDI+3DGS, BAD-Gaussians, EvDeblurNeRF, and E-D3DGS. On a controlled cylinder with independently flipped material slope and event phase, conditional recovery restores erased stripe color order with $+\val{textGainlow}$/$+\val{textGainhigh}$~dB upper-band gains.\par
\end{abstract}

%% file: sections/intro.tex
\section{Introduction}\label{sec:intro}
Reconstructing the 3D geometry and surface appearance of fast-spinning rigid bodies without a shaft encoder is a core task in noncontact inspection~\cite{propeller}. Under fast rotation, finite RGB exposures do more than blur motion: when a periodic texture sweeps an integer number of periods during exposure, integration preserves only the cycle mean and erases its phase and color. Frame-only deblurring cannot invert nulled frequencies, and shortening exposure or boosting illumination merely trades signal-to-noise ratio against specular saturation.

Event cameras record microsecond brightness changes and naturally complement blurred frames, yet coaxial beam splitters sacrifice light throughput and demand tight alignment. Mounting the RGB and event cameras separately avoids these hardware constraints, but their optical centers trace distinct circular orbits in the rotating object frame. On non-convex geometry such as impeller blades, depth parallax breaks single time shifts and planar homographies, misaligning recessed edges onto the background. Even with exact 3D correspondence, monochrome events remain blind to isoluminant color contrast: at an exposure transfer zero, two differently colored stripe patterns can yield identical blurred RGB frames and identical event streams. Sharp edges therefore do not guarantee correct color order.

We present \textbf{OrthoSpin-GS}, an encoder-free non-coaxial framework that separates cross-orbit 3D reconstruction from conditional color recovery (Figs.~\ref{fig:teaser} and~\ref{fig:system}). For reconstruction, intersecting reflection symmetry planes of swept RGB and event silhouettes recovers the unoriented spin axis; short-lag event transport resolves spin direction, and multi-order periodicity unwraps continuous rotation angles. We then jointly optimize a canonical 3D Gaussian field directly on each camera's native rays using analytic CUDA rotational streaks, scale-free event-ray supervision (Flux), and geometric support (1R) for event-silent faces. Novel views render directly from a query pose and timestamp without events. For color recovery, we characterize the joint exposure-event null space and derive a conditional inverse that maps event-measured luminance harmonics to missing RGB coefficients whenever a non-isoluminant passband color line persists across frequencies. Lightweight screening, two-fold rank tests, and native two-view phase checks gate in-place chroma updates orthogonal to linear luminance.

Across \val{objectCount} unseen simulated rotating parts under steady and speed-ramp trajectories, our joint backbone reaches \val{oursAllP}~dB PSNR over \val{nSeeds} seeds (\val{oursRGBGain}~dB over RGB-only, \val{oursRGBPercent}\% lower LPIPS) and consistently outperforms EDI+3DGS, BAD-Gaussians, EvDeblurNeRF, and E-D3DGS at the common seed. On a controlled cylinder with independently flipped material slope and event phase, conditional recovery restores erased stripe color order with $+\val{textGainlow}$/$+\val{textGainhigh}$~dB upper-band gains and signed interactions of $\val{jcandidatelowJ}$/$\val{jcandidatehighJ}$ (ideal $+1$). In summary, we contribute: (i) an encoder-free non-coaxial 3D Gaussian framework combining swept-contour motion estimation, analytic streaks, and scale-free native-ray event supervision; (ii) a joint null-space characterization and conditional color-line inverse with luminance-preserving verification; and (iii) separate benchmarks isolating novel-view reconstruction and dual-cue color recovery.

%% file: sections/related.tex
\section{Related Work}\label{sec:related}
\paragraph{Rotation from asynchronous events.}
Contrast maximization aligns event contours along candidate motion trajectories~\cite{survey,cmax}, and Elms et al.~\cite{esfo} exploit recurring helical paths to reconstruct spinning targets from a stationary event camera. Because concave impeller blades stay visible for only a brief fraction of each turn, we decouple the unoriented axis, spin direction, and turn count via swept-silhouette symmetry, short-lag transport, and multi-order periodicity.

\paragraph{Motion blur and event-assisted 3D reconstruction.}
Radiance fields and 3D Gaussian splatting unify multi-view observations into 3D scene representations~\cite{nerf,gs}. Deblurring 3DGS adapts Gaussian footprints~\cite{deblurgs} and BAD-Gaussians optimizes per-exposure camera trajectories~\cite{bad}; under fixed-axis rotation, shared rigid kinematics yields an analytic streak update per Gaussian. Among event-assisted 3D methods, EventNeRF uses color events~\cite{eventnerf}, while E-NeRF, EvDeblurNeRF, and EvaGaussians target asynchronous view synthesis and deblurring~\cite{enerf,evnerf,eva}. E-D3DGS models dynamic scenes with deformable Gaussians~\cite{ed}, and AsyncEvGS, ERF-GS, and Legato-GS relax cross-sensor capture and synchronization~\cite{async,erf,legato}. Rather than projecting events onto one plane or orbit, we analyze separated-orbit parallax and supervise a shared 3D field directly on each camera's native rays.

\paragraph{Appearance observability and shutter priors.}
Event double integration (EDI) fuses log-intensity traces with frames along a shared ray~\cite{edi}, while non-coaxial deblurring requires cross-baseline alignment~\cite{cho}. Event HDR and photometric stereo show that complementary exposures or lighting constrain signals unseen by events alone~\cite{yanghdr,eventpsr}. For color, Teng et al.~\cite{tengtra} decompose blurry frames via luminance-dependent triggering, whereas DiET-GS and EventSeeColor rely on diffusion priors~\cite{diet,see}. Coded and variable shutters shift spectral zeros in hardware~\cite{flutter,invert}. Although local RGB colors often follow color lines~\cite{colorlines}, extrapolating a passband line into an exposure null cannot be verified by another exposure at the same null; we therefore avoid generative priors under fixed shutters and test measurable cross-frequency evidence in both cameras, evaluating varying shutters separately.

%% file: sections/method.tex
\section{Method}\label{sec:method}
\begin{figure*}[!t]
\centering\includegraphics[width=\linewidth]{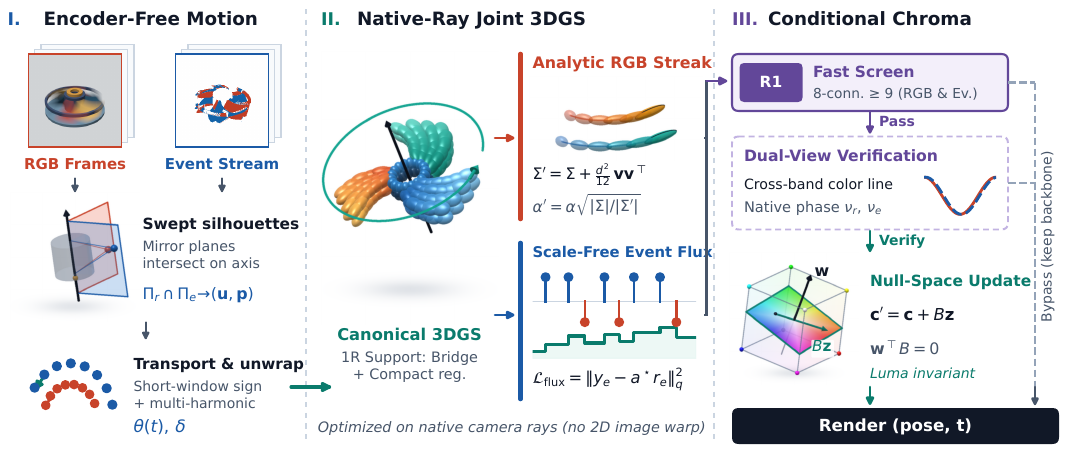}
\caption{\textbf{Overview of OrthoSpin-GS.}
\textbf{Stage~I:} Swept-silhouette reflection planes intersect at the spin axis $(\uu,\pp)$, while short-lag event transport and multi-harmonic unwrapping recover spin sign and angle $\theta(t)$.
\textbf{Stage~II:} A canonical 3D Gaussian field with 1R support (Bridge + Compact) is jointly fitted on native RGB and event rays using analytic rotational streaks ($\Sigma',\alpha'$) and scale-free Flux supervision.
\textbf{Stage~III:} Fast screening (R1) returns unused runtime along the bypass rail; verified patches receive in-place chroma updates $Bz$ orthogonal to luminance ($\w^\top B=0$).}\label{fig:system}
\end{figure*}

\subsection{Observation Model and Separated Orbits}
We consider calibrated stationary RGB ($r$) and monochrome event ($e$) cameras observing a rigid body spinning about an unknown fixed axis $(\pp,\uu)$ with unwrapped angle $\theta(t)$ and event clock offset $\delta$. A material point $X$, the $n$-th RGB exposure $B_n$ over interval $I_n$ of length $\tau_n$, and an event $(s_j,p_j)$ at $s_j=t_j+\delta$ obey
\begin{align}
 X(t)&=\pp+R_{\uu}(\theta(t))(X-\pp),\label{eq:spin}\\
 B_n &=\tau_n^{-1}\int_{I_n}\mathcal R_r(t)\,dt,\label{eq:expose}\\
 \Delta\log Y_e &\simeq p_j C,\quad
 Y_e(s_j)=\w^\top\mathcal R_e(s_j-\delta),\label{eq:event}
\end{align}
where $\mathcal R_a(t)$ renders the rotating canonical field in camera $a\in\{r,e\}$, $C$ is the contrast threshold, and nominal linear-RGB luminance uses $\w=(\val{rw},\val{gw},\val{bw})^\top$. In the co-rotating object frame, each stationary camera traces a circle at fixed axial height $h_a$ and radius $\rho_a$.

\begin{proposition}[Orbit separation]\label{prop:orbit}
Over unrestricted relative phase, the minimum separation between the two camera centers satisfies $d_{\min}^2=(h_r-h_e)^2+(\rho_r-\rho_e)^2$. Positive $d_{\min}$ precludes aligning the centers by any time shift.
\end{proposition}
In our rig, the event camera sits \val{rigH}~mm higher and \val{rigR}~mm farther radially, giving $d_{\min}=\val{minOrbit}$~mm. Planar warps can align only a flat label and misregister depth discontinuities on non-convex blades; both sensors must therefore couple through a shared 3D field.

\subsection{Encoder-Free Rotation and Clock Ambiguity}\label{sec:motion}
Sweeping any rigid body through a full turn removes initial azimuth and induces axial symmetry shared by both cameras.
\begin{proposition}[Swept reflection]\label{prop:axis}
The volume swept over one full turn is reflection symmetric about every plane containing the spin axis. For each off-axis camera, the plane through its optical center and the axis induces reflection symmetry on swept silhouette rays; two distinct planes intersect along the unoriented axis.
\end{proposition}
We fit one reflection plane each to temporal RGB foreground silhouettes and accumulated event silhouettes in ray space and intersect them for $(\pp,\uu)$. Because the swept envelope discards temporal order, we transport short-lag event polarity images under both spin signs over up to \val{windows} pairs at \val{lagOne} and \val{lagTwo}~rad, voting across candidate depths (recovering \val{rightTransport}/\val{nTransport} development directions, flipping \val{flipTransport} on time reversal, and abstaining on \val{abstainTransport} timestamp shuffles). We then fold event signatures across up to \val{lagMax} lags and test recurrence through order \val{order} to unwrap $\theta(t)$ as a cubic spline.

\begin{proposition}[Clock and azimuth]\label{prop:clock}
At constant speed $\omega$, free angular offset $b$ and clock offset $\delta$ enter phase only via $b-\omega\delta$. Varying speed with a common $b$ locally separates $\delta$ from $b$, whereas an independent offset per speed restores the ambiguity.
\end{proposition}
Because phase $\omega(s-\delta)+b$ shifts harmonic $k$ by $-k\omega\epsilon$ under a small clock error $\epsilon$, residual timing bias can invert fine stripe phase even when broad contours align, motivating our native two-view phase test (Sec.~\ref{sec:certificate}).

\subsection{Joint Reconstruction on Native Rays}
Rather than resampling one sensor onto the other, we optimize a canonical 3D Gaussian field directly along each camera's native rays (implementation details in Appendix~\ref{app:implementation}).

\paragraph{Analytic streaks.}
Transforming each Gaussian by Eq.~\eqref{eq:spin} and projecting $\dot X=\dot\theta\,\uu\times(X-\pp)$ gives image velocity $v$. Over a short segment of duration $d$, uniform linear displacement $vS$ ($S\sim\mathcal U[-d/2,d/2]$, $\operatorname{Var}(S)=d^2/12$) yields our second-moment CUDA splat update:
\begin{equation}
 \Sigma'=\Sigma+\frac{d^2}{12}vv^\top,\qquad
 \alpha'=\alpha\sqrt{\frac{\det\Sigma}{\det\Sigma'}}.
 \label{eq:streak}
\end{equation}
The determinant ratio conserves isolated splat mass. During training, per-exposure segment counts are precomputed and frozen from the front-end phase trace with a planning margin below $\val{stepMax}^\circ$: all held-out main-protocol windows stay within $\val{stepMax}^\circ$ per segment, whereas degraded variable-speed runs with unwrapping failures can exceed this bound.

\paragraph{Silent-face support (1R) and scale-free Flux.}
Uniform surfaces emit few events and risk hollowing under event carving. Starting from a carved hull, \emph{Bridge} is a voxel set operation restoring voxels consistent with eroded RGB silhouettes near both ends of each exposure, while \emph{Compact} penalizes depth variance $V_z$ and missing ray mass $A$ under stop-gradient coverage confidence:
\begin{equation}
 \log(1+V_z/\sigma_z^2)+\val{leakage}(1-A)_+,\qquad \sigma_z=\val{compactWidth}\ \mathrm{m}.
\end{equation}
On each supported event ray, integrating signed events yields a relative trace $r_j=\exp(\ell_j-\max_l\ell_l)$. Given predicted linear luminance $y_j$ and weights $q_j$, we eliminate the unknown positive scale analytically:
\begin{equation}
 \mathcal L_{\rm ray}=\sum_j q_j(y_j-a^\star r_j)^2,\qquad
 a^\star=\frac{\sum_j q_jr_jy_j}{\sum_j q_jr_j^2}.
 \label{eq:flux}
\end{equation}
Flux pairs Eq.~\eqref{eq:flux} with robust penalties, centered log differences, and short-window event terms alongside \val{inputsA} RGB exposure losses to jointly optimize geometry, color, lighting, and motion from scratch.

\begin{figure*}[!t]
\centering\includegraphics[width=\linewidth]{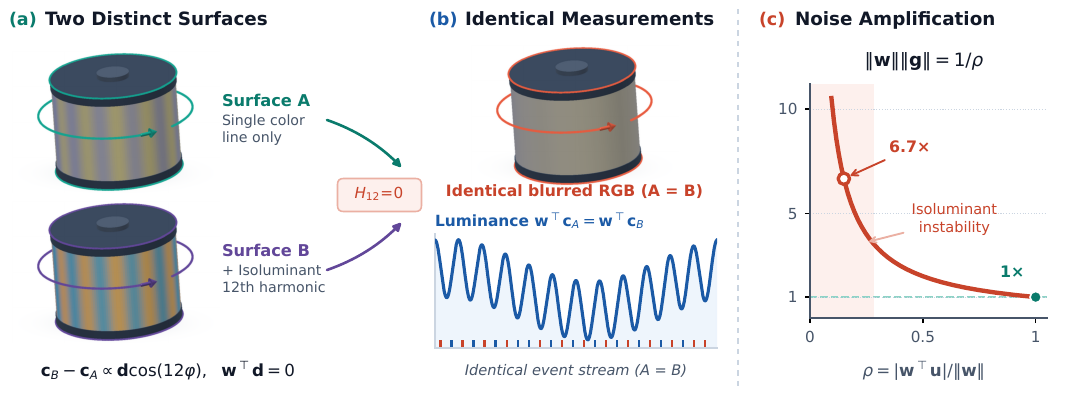}
\caption{\textbf{Joint null space and chromatic noise amplification.}
\textbf{(a)} Two rotating 3D cylinders differing solely by an isoluminant 12th-order harmonic ($\w^\top d=0$) aligned with the exposure null.
\textbf{(b)} Under a \val{exp}~ms shutter at \val{rpm}~RPM ($H_{\val{mode}}=0$), both yield identical blurred RGB frames and identical luminance/event streams.
\textbf{(c)} Even along one color line, luminance-to-chroma noise amplification $\|\w\|\|g\|=1/\rho$ diverges near isoluminance (Appendix~\ref{app:ink}).}\label{fig:ink}
\end{figure*}

\subsection{Joint Null Space and Conditional Color Inverse}\label{sec:certificate}
\begin{proposition}[Exposure and joint null spaces]\label{prop:null}
For a stationary angular signal with fixed visibility, exposure $I_n$ multiplies harmonic $k$ by
\begin{equation}
 H_{nk}=\tau_n^{-1}\int_{I_n}e^{-ik\theta(t)}\,dt,
 \label{eq:transfer}
\end{equation}
reducing at constant speed to $\sinc(k\omega\tau_n/2)$. If all exposures null order $k$, any perturbation $d\cos(k\varphi)$ with $d\in\ker\w^\top$ leaves both ideal RGB frames and event streams unchanged.
\end{proposition}
At \val{rpm}~RPM and \val{exp}~ms exposure, $H_{\val{mode}}=0$; Fig.~\ref{fig:ink} illustrates two visually distinct cylinders producing identical ideal observations even at infinite event rate. Unconditional inversion is therefore ill-posed.

\begin{proposition}[Conditional color recovery]\label{prop:line}
If transmitted and nulled variations on a surface patch lie on one non-isoluminant line $\cc=\cc_0+ua$ ($\w^\top u\ne0$) identified from the RGB passband scatter matrix $S=\operatorname{Cov}(\cc)$, and the missing luminance harmonic $Y_k$ is known on the same scale, the unique RGB harmonic is $gY_k$ with
\begin{equation}
 g=\frac{u}{\w^\top u}=\frac{S\w}{\w^\top S\w}.
 \label{eq:colorline}
\end{equation}
\end{proposition}
Noise amplification scales as $1/|\w^\top u|$ for unit $u$ (Fig.~\ref{fig:ink}c, Appendix~\ref{app:condition}), and introducing a second independent ink at the null destroys uniqueness.

\subsection{Screening, Two-View Checks, and Chroma Updates}
A lightweight screen (R1) checks both native grids for 8-connected cores of at least \val{maskCore} points (a passband color line in RGB and a coherent event harmonic at an attenuated order); otherwise it exits immediately and returns remaining budget to Flux. For admitted patches, we split exposures into disjoint folds to verify passband rank and slope stability, fit the event carrier, and compare measured spectra $o_{aj}$ with frozen-field predictions $p_{aj}$ in each camera $a$:
\begin{align}
 \nu_{aj}&=\frac{o_{aj}-p_{aj}}{s_a},\qquad
 t_{aj}=\frac{\mathrm{i}j p_{aj}}{s_a},\nonumber\\
 d_a&=\frac{\operatorname{Re}(t_a^*\nu_a)}{\|t_a\|^2+\val{phaseRidge}/s_a^2},
 \label{eq:phase}
\end{align}
where $s_a^2=\val{scaleFloor}^2+\sum_j|p_{aj}|^2$. An update requires per-camera and paired Mahalanobis costs within bounds, propagated two-view phase uncertainty below a quarter cycle, and shared 3D Gaussian support across both folds and event consensus (Appendix~\ref{app:implementation}).

For qualified Gaussians, we freeze geometry, opacity, motion, lighting, and compositing weights $a_i$, updating only chromatic coordinates $z_i$ in an orthonormal basis $B\in\R^{3\times2}$ of $\ker\w^\top$:
\begin{equation}
 \cc'_i=\cc_i+Bz_i\in[0,1]^3,\quad
 \Delta Y=\sum_i a_i\gamma_i\w^\top Bz_i=0,
 \label{eq:invariant}
\end{equation}
with luminance-preserving Euclidean box projection during optimization and a single per-Gaussian gamut factor $\gamma_i$ before compositing (max observed drift $\val{dY}$).

%% file: sections/experiments.tex
\section{Experiments}\label{sec:experiments}
\subsection{Experimental Setup and Protocol}
After locking all algorithms and thresholds, we evaluate \val{objectCount} unseen simulated parts from distinct families: printed cylinder (F1), concave impeller (F2), silent notched disk (F3), mildly specular part (F4), near-isoluminant layered part (F5), and non-strictly periodic part (F6). Development parts (A01, A02, R, H01, H02) and earlier regression objects (U1--U6) are never pooled with F1--F6. Each part is tested at steady \val{rpm}~RPM and a \val{rpmLo}$\to$\val{rpmHi}$\to$\val{rpmLo}~RPM speed ramp with a \val{exp}~ms shutter at $\val{mainSide}^2$ resolution, plus $\val{bigSide}^2$ steady and compound sensor degradation (SHIFT; Appendix~\ref{app:sensor}). Cameras sit at $\val{rigAz}^\circ$ azimuth offset on the separated orbits of Proposition~\ref{prop:orbit} with randomized clock offsets (\val{minClock}--\val{maxClock}~$\mu$s).

External baselines comprise plane-projected EDI+3DGS~\cite{edi}, BAD-Gaussians~\cite{bad}, and two-camera adapted E-D3DGS$^*$~\cite{ed} and EvDeblurNeRF$^*$~\cite{evnerf}; ERF-GS~\cite{erf} failed before training due to an adapter argument-signature mismatch and is excluded. Internal controls include RGB-only (\val{inputsAll} frames), Carve+Scalar/Flux (\val{inputsAll} frames), same-field pre-update \GS{}, and independently fitted equal-time \GF{} sharing the front end, \val{inputsA} frames, and runtime budget. Novel views evaluate \val{frames} inter-exposure instants without events at $\val{lqElev}^\circ$ and $\val{hqElev}^\circ$ using linear-RGB PSNR/SSIM and SqueezeNet sRGB LPIPS~\cite{lpips}.

\subsection{Held-Out Novel Views and Abstention}
\begin{table*}[!t]
\centering
\caption{\textbf{Held-out reconstruction at common seed \val{seed}} (\val{mainN} object--motion pairs, 24 views, $\val{mainSide}^2$, single RTX \val{gpu}). Asterisks mark two-camera adaptations.}\label{tab:primary}
\input{tables/primary.tex}
\end{table*}
\begin{figure*}[!t]
\centering\includegraphics[width=.96\linewidth]{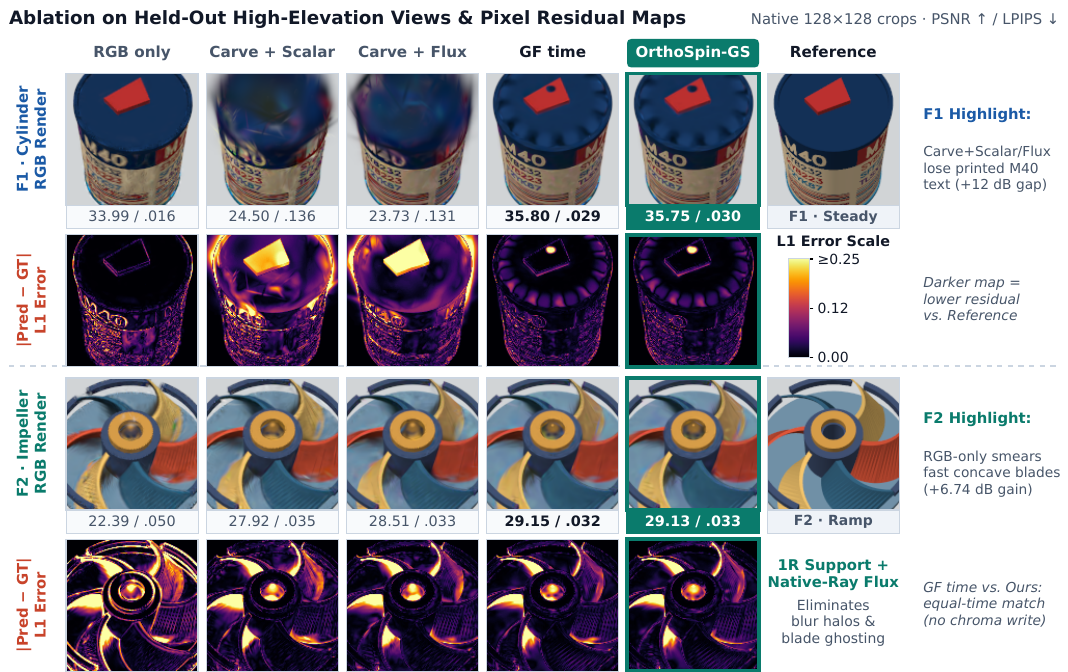}
\caption{\textbf{Component ablation and per-pixel residual error on held-out high-elevation views.} Native $128\times128$ crops of steady cylinder F1 (top) and speed-ramp impeller F2 (bottom) paired with exact per-pixel $|\text{Pred}-\text{GT}|$ L1 error maps (\texttt{inferno}). \GF{} is the independent equal-time 1R+Flux backbone.}\label{fig:surface}
\end{figure*}
\begin{table*}[!t]
\centering
\caption{\textbf{Three-seed stability across all \val{stabN} held-out runs} (seeds \val{seed}, \val{secondSeed}, \val{thirdSeed}). $s$ denotes SD across \val{nSeeds} seed means (dB); see Table~\ref{tab:stable} for all same-field controls.}\label{tab:systems}
\input{tables/pooled.tex}
\end{table*}

At the common seed (Table~\ref{tab:primary}), OrthoSpin-GS reaches \val{finalW3RcandidateMAINpsnrstdseed}~dB PSNR, outperforming the strongest external baseline (E-D3DGS$^*$) on all \val{pairedWinsED} pairs by \val{pairedMinED}--\val{pairedMaxED}~dB (mean +\val{gainVsED}~dB) while cutting LPIPS by \val{lpipsShareED}\% at $\val{chargeRatioED}\times$ lower runtime. Margins over EvDeblurNeRF$^*$, BAD-Gaussians, and plane-projected EDI+3DGS are \val{gainVsEV}, \val{gainVsBAD}, and \val{gainVsEDI}~dB. On the F2 impeller, projected EDI loses nearly all high-elevation contrast because background-colored floaters $> \val{adapterAdvance}$~mm ahead of the pivot carry \val{adapterMass}\% of sampled weight (CPU replay MAE $\val{adapterMAE}$; Appendix~\ref{app:adapters}).

Across three seeds (Table~\ref{tab:systems}), OrthoSpin-GS improves full-frame PSNR by \val{oursRGBGain}~dB over RGB-only (\val{rgbAllP}$\to$\val{oursAllP}~dB), raises FG PSNR from \val{rgbAllFG} to \val{oursAllFG}~dB, and lowers LPIPS by \val{oursRGBPercent}\% (\val{rgbAllL}$\to$\val{oursAllL}). Gains hold across steady (\val{oursSteady}~dB), ramp (\val{oursRamp}~dB), and $\val{bigSide}^2$ steady (\val{finalW3RcandidateEXTpsnrall}~dB) regimes. Fig.~\ref{fig:surface} shows how 1R+Flux eliminates both the blur halos of event carving on F1 and the blade smearing of RGB-only on F2. Every object gains at least \val{rgbObjMin}~dB over RGB-only (two-sided paired sign-flip raw $p=\val{rgbObjRawP}$, Holm-adjusted $p=\val{rgbObjHolm}$).

Across all \val{mainPairN} held-out runs, no patch triggered a chroma write, so OrthoSpin-GS matches \GS{} view by view and novel-view gains stem from the joint backbone. On non-convex spinning parts, strong events cluster near occluding boundaries whose luminance jumps and RGB color lines often come from different surfaces; on earlier U1--U6 runs, \val{eligibleU} color-compatible pairs drop to \val{postU} after native two-view phase checks and \val{writesU} after two-fold support and event consensus.

\subsection{Controlled Crossed Intervention on Color}
\begin{figure*}[!t]
\centering\includegraphics[width=\linewidth]{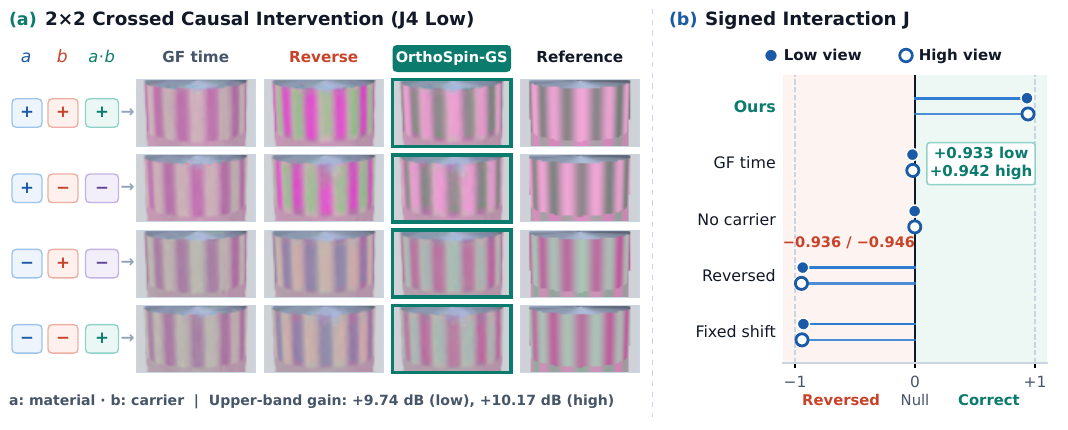}
\caption{\textbf{Controlled $2\times2$ crossed intervention on cylinder J4.}
\textbf{(a)} Native $76\times43$ low-elevation crops across flipped material slope ($a$) and event carrier ($b$), whose product $a\cdot b$ sets upper-band stripe order.
\textbf{(b)} Signed interaction $J$ across both elevations (solid: low; hollow: high), separating dual-cue recovery ($\val{jcandidatelowJ}$/$\val{jcandidatehighJ}$) from null and reversed controls.}\label{fig:factorial}
\end{figure*}
\begin{table}[!tb]
\centering
\caption{\textbf{Counterfactual cue ablation on J4.} Mean upper-band PSNR (dB) and signed interaction $J$ across the four cells (Table~\ref{tab:cells}). Negative $J$ denotes reversed color order.}\label{tab:interact}
\input{tables/interactions.tex}
\end{table}

To separate true chroma recovery from edge sharpening, we build four identical-geometry cylinders (J4) with independently flipped passband material slope $a\in\{-1,+1\}$ and exposure-null event carrier sign $b\in\{-1,+1\}$ (upper-band stripe sign $ab$; isoluminant lower band). Projecting recovered chroma onto reference phase gives signed scores $C_{ab}$ (Appendix~\ref{app:measure}) and interaction
\begin{equation}
 J=\tfrac14(C_{++}-C_{+-}-C_{-+}+C_{--}),
 \label{eq:interaction}
\end{equation}
which cancels any single-cue additive predictor ($J=0$; ideal $+1$).

OrthoSpin-GS recovers all four signs across both views (Table~\ref{tab:cells}), achieving $J=\val{jcandidatelowJ}$ (low) and $\val{jcandidatehighJ}$ (high) with $+\val{textGainlow}$ and $+\val{textGainhigh}$~dB mean upper-band PSNR gains over \GF{} (Fig.~\ref{fig:factorial}, Table~\ref{tab:interact}). On pooled MSE, it exceeds the reference-fitted additive oracle ceiling (\val{boundlow}/\val{boundhigh}~dB; Appendix~\ref{app:add}) by \val{textMarginlow} and \val{textMarginhigh}~dB. Removing the carrier (D80) collapses $J$ to $\val{jnocarrierlowJ}$/$\val{jnocarrierhighJ}$; negating the update keeps sharp edges but flips low-view $J$ to $\val{jreverselowJ}$; $90^\circ$ rotation yields $\val{jrotate90lowJ}$; shifting event phase by $\val{phaseErr}^\circ$ on fixed support yields $\val{jfixedwronglowJ}$/$\val{jfixedwronghighJ}$. On material controls (Table~\ref{tab:material}), single-line P0 cuts changed-region chroma MAE by \val{redP0low}\%/\val{redP0high}\%, whereas rank-two P2 and isoluminant P4 trigger zero updates; J4's isoluminant lower band stays near $J=0$ ($\val{nullJlow}$/$\val{nullJhigh}$) with sparse local leakage (\val{j4gt1e6}\% pixels $>\val{tiny}$, \val{j4gt255}\% $>\val{unit}$, max high-pass RMS \val{j4hfrms}).

\subsection{Screening Cost, Shutters, and Diagnostics}
\begin{table}[!tb]
\centering
\caption{\textbf{Sensor degradation (SHIFT) and $\val{bigSide}^2$ steady resolution.} Online estimates event thresholds; LOO calibrates raw response from other objects.}\label{tab:shift}
\input{tables/shift.tex}
\end{table}

\begin{figure*}[!t]
\centering\includegraphics[width=\linewidth]{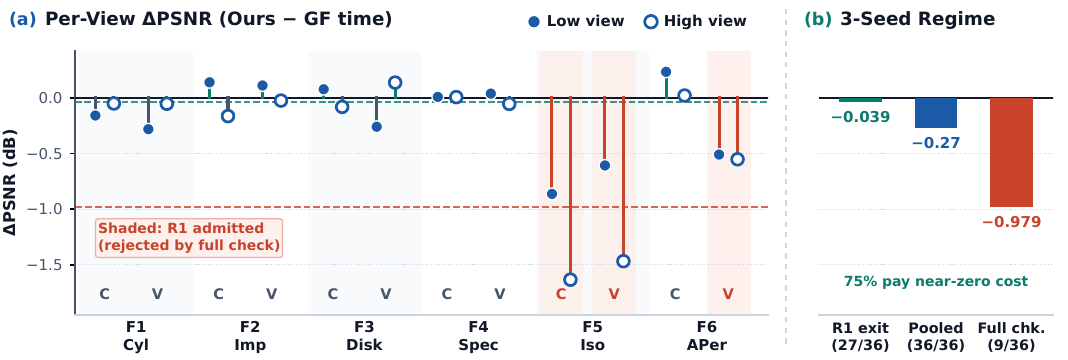}
\caption{\textbf{Equal-time opportunity cost across held-out parts F1--F6.}
\textbf{(a)} Per-view PSNR differences (OrthoSpin-GS minus \GF{}) at seed \val{seed} using Fig.~\ref{fig:factorial}'s markers (C: steady; V: ramp); coral shading marks R1-admitted runs later rejected.
\textbf{(b)} Three-seed regime breakdown: \val{mainR1Decline}/\val{mainPairN} R1 early exits cost $\val{routeDeclinepsnr}$~dB vs. $\val{routeAdmitpsnr}$~dB on \val{mainR1Admit}/\val{mainPairN} full-check rejections (pooled $\val{costGap}$~dB).}\label{fig:heldout}
\end{figure*}

\paragraph{Verification overhead.}
R1 runs in $\le\val{screenTime}$~s on development scenes (retaining \val{tp}/\val{nPos} positives, admitting \val{fp}/\val{nNeg} negatives; Appendix Table~\ref{tab:cost}, Fig.~\ref{fig:cost}). Across all \val{mainPairN} held-out runs (Fig.~\ref{fig:heldout}), \val{mainR1Decline} exit early at R1 ($\val{routeDeclinepsnr}$~dB vs. \GF{}), whereas \val{mainR1Admit} enter carrier and phase checks before rejection (\val{mainAdmitCost}~s total, $\val{routeAdmitpsnr}$~dB), giving a pooled gap of $\val{costGap}$~dB.

\paragraph{Varying shutters and deployment diagnostics.}
With a programmable shutter holding frame count and total exposure (\val{ctSum}~ms) fixed, alternating \val{ctShort} and \val{ctLong}~ms shutters lifts the order-\val{mode} null directly and raises RGB-only PSNR on steady P0 from \val{ctP0fixedRGB} to \val{ctP0varRGB}~dB while leaving speed-ramp controls invariant (Appendix Fig.~\ref{fig:shutter}, Table~\ref{tab:ct}). Under compound sensor degradation (SHIFT; Table~\ref{tab:shift}, Appendix Fig.~\ref{fig:cost}), a DC luminance offset accounts for \val{dcErr}\% of valid-subset MSE; leave-one-object-out radiometric calibration without refitting restores PSNR from \val{shiftRaw} to \val{shiftBlind}~dB (and to \val{finalW3RcandidateCALpsnrall}~dB on held-out SHIFT), closely matching the \val{shiftKnown}~dB oracle. Calibration cannot repair front-end unwrapping failures, however: on degraded F3, the front end recovers \val{traceCoarse} of \val{traceLaw} turns (axis error $\val{traceAxis}^\circ$, angular RMSE $\val{traceRmse}^\circ$). In geometry ablations (Table~\ref{tab:geo}), 1R raises 2~mm depth hit rate on silent H02 from \val{geoH02Carve6}\% to \val{geoH021R6}\% while raising false-front mass from \val{geoH02Carve8}\% to \val{geoH021R8}\% and lowering A01 hit rate; an unexposed cavity also alters \val{diff}\% of high-view foreground without changing training inputs (Appendix~\ref{app:cavity}). Finally, on an RTX \val{kernelGpu} Laptop GPU (\val{cudaPoints} Gaussians), our \val{cudaSegments}-segment analytic CUDA kernel cuts forward+backward time from \val{discreteMs} to \val{analyticMs}~ms ($\val{cudaSpeed}\times$) and peak memory by \val{cudaMem}\% versus \val{samples} discrete samples.

%% file: tables/primary.tex
\begingroup\small\setlength{\tabcolsep}{2pt}
\begin{tabular*}{\linewidth}{@{\extracolsep{\fill}}lrrrrrr@{}}
\toprule
Model & Views & PSNR & FG PSNR & SSIM & LPIPS & Fit (s) \\
\midrule
\textbf{OrthoSpin-GS} & \val{finalW3RcandidateMAINnstdseed} & \val{finalW3RcandidateMAINpsnrstdseed} & \val{finalW3RcandidateMAINfgpsnrstdseed} & \val{finalW3RcandidateMAINssimstdseed} & \val{finalW3RcandidateMAINlpipsstdseed} & \val{finalW3RcandidateMAINsecondsstdseed} \\
GF time & \val{finalW3RGFtimeMAINnstdseed} & \val{finalW3RGFtimeMAINpsnrstdseed} & \val{finalW3RGFtimeMAINfgpsnrstdseed} & \val{finalW3RGFtimeMAINssimstdseed} & \val{finalW3RGFtimeMAINlpipsstdseed} & \val{finalW3RGFtimeMAINsecondsstdseed} \\
GF step & \val{finalW3RGFstepMAINnstdseed} & \val{finalW3RGFstepMAINpsnrstdseed} & \val{finalW3RGFstepMAINfgpsnrstdseed} & \val{finalW3RGFstepMAINssimstdseed} & \val{finalW3RGFstepMAINlpipsstdseed} & \val{finalW3RGFstepMAINsecondsstdseed} \\
Carve + Flux & \val{finalW3RFtimeMAINnstdseed} & \val{finalW3RFtimeMAINpsnrstdseed} & \val{finalW3RFtimeMAINfgpsnrstdseed} & \val{finalW3RFtimeMAINssimstdseed} & \val{finalW3RFtimeMAINlpipsstdseed} & \val{finalW3RFtimeMAINsecondsstdseed} \\
Carve + Scalar & \val{finalW3RStimeMAINnstdseed} & \val{finalW3RStimeMAINpsnrstdseed} & \val{finalW3RStimeMAINfgpsnrstdseed} & \val{finalW3RStimeMAINssimstdseed} & \val{finalW3RStimeMAINlpipsstdseed} & \val{finalW3RStimeMAINsecondsstdseed} \\
RGB only & \val{finalW3RRGBonlyMAINnstdseed} & \val{finalW3RRGBonlyMAINpsnrstdseed} & \val{finalW3RRGBonlyMAINfgpsnrstdseed} & \val{finalW3RRGBonlyMAINssimstdseed} & \val{finalW3RRGBonlyMAINlpipsstdseed} & \val{finalW3RRGBonlyMAINsecondsstdseed} \\
\midrule
EDI + 3DGS & \val{finalW4EDIMAINnstdseed} & \val{finalW4EDIMAINpsnrstdseed} & \val{finalW4EDIMAINfgpsnrstdseed} & \val{finalW4EDIMAINssimstdseed} & \val{finalW4EDIMAINlpipsstdseed} & \val{finalW4EDIMAINsecondsstdseed} \\
BAD-Gaussians & \val{finalW4BADMAINnstdseed} & \val{finalW4BADMAINpsnrstdseed} & \val{finalW4BADMAINfgpsnrstdseed} & \val{finalW4BADMAINssimstdseed} & \val{finalW4BADMAINlpipsstdseed} & \val{finalW4BADMAINsecondsstdseed} \\
E-D3DGS$^*$ & \val{finalW4EDMAINnstdseed} & \val{finalW4EDMAINpsnrstdseed} & \val{finalW4EDMAINfgpsnrstdseed} & \val{finalW4EDMAINssimstdseed} & \val{finalW4EDMAINlpipsstdseed} & \val{finalW4EDMAINsecondsstdseed} \\
EvDeblurNeRF$^*$ & \val{finalW4EVMAINnstdseed} & \val{finalW4EVMAINpsnrstdseed} & \val{finalW4EVMAINfgpsnrstdseed} & \val{finalW4EVMAINssimstdseed} & \val{finalW4EVMAINlpipsstdseed} & \val{finalW4EVMAINsecondsstdseed} \\
\bottomrule
\end{tabular*}
\endgroup

%% file: tables/pooled.tex
\begingroup\small\setlength{\tabcolsep}{2pt}
\begin{tabular*}{\linewidth}{@{\extracolsep{\fill}}lrrrrrrrr@{}}
\toprule
Method & Steady & Ramp & PSNR & $s$ & FG PSNR & SSIM & LPIPS & Fit (s) \\
\midrule
RGB only & \val{rgbSteady} & \val{rgbRamp} & \val{rgbAllP} & \val{finalW3RRGBonlyMAINsdall} & \val{rgbAllFG} & \val{rgbAllS} & \val{rgbAllL} & \val{rgbAllT} \\
Carve + Scalar & \val{scalarSteady} & \val{scalarRamp} & \val{scalarAllP} & \val{finalW3RStimeMAINsdall} & \val{scalarAllFG} & \val{scalarAllS} & \val{scalarAllL} & \val{scalarAllT} \\
Carve + Flux & \val{fluxSteady} & \val{fluxRamp} & \val{fluxAllP} & \val{finalW3RFtimeMAINsdall} & \val{fluxAllFG} & \val{fluxAllS} & \val{fluxAllL} & \val{fluxAllT} \\
1R + Flux (\GF{}) & \val{gfSteady} & \val{gfRamp} & \val{gfAllP} & \val{finalW3RGFtimeMAINsdall} & \val{gfAllFG} & \val{gfAllS} & \val{gfAllL} & \val{gfAllT} \\
OrthoSpin-GS & \val{oursSteady} & \val{oursRamp} & \val{oursAllP} & \val{finalW3RcandidateMAINsdall} & \val{oursAllFG} & \val{oursAllS} & \val{oursAllL} & \val{oursAllT} \\
\midrule
EDI + 3DGS & \val{allEDISteady} & \val{allEDIRamp} & \val{allEDIAllP} & \val{finalW4EDIMAINsdall} & \val{allEDIAllFG} & \val{allEDIAllS} & \val{allEDIAllL} & \val{allEDIAllT} \\
BAD-Gaussians & \val{allBADSteady} & \val{allBADRamp} & \val{allBADAllP} & \val{finalW4BADMAINsdall} & \val{allBADAllFG} & \val{allBADAllS} & \val{allBADAllL} & \val{allBADAllT} \\
\bottomrule
\end{tabular*}
\endgroup

%% file: tables/interactions.tex
\begingroup\small\setlength{\tabcolsep}{2pt}
\begin{tabular*}{\linewidth}{@{\extracolsep{\fill}}lrrrr@{}}
\toprule
Path & $J_{\rm lo}$ & dB & $J_{\rm hi}$ & dB \\
\midrule
V4.6 & \val{jcandidatelowJ} & \val{jcandidatelowmacrodb} & \val{jcandidatehighJ} & \val{jcandidatehighmacrodb} \\
GF time & \val{jGFtimelowJ} & \val{jGFtimelowmacrodb} & \val{jGFtimehighJ} & \val{jGFtimehighmacrodb} \\
GF step & \val{jGFsteplowJ} & \val{jGFsteplowmacrodb} & \val{jGFstephighJ} & \val{jGFstephighmacrodb} \\
\midrule
Neutral & \val{jneutrallowJ} & \val{jneutrallowmacrodb} & \val{jneutralhighJ} & \val{jneutralhighmacrodb} \\
Reverse & \val{jreverselowJ} & \val{jreverselowmacrodb} & \val{jreversehighJ} & \val{jreversehighmacrodb} \\
Rotate $\val{rot90}^\circ$ & \val{jrotate90lowJ} & \val{jrotate90lowmacrodb} & \val{jrotate90highJ} & \val{jrotate90highmacrodb} \\
Plane & \val{jplanelowJ} & \val{jplanelowmacrodb} & \val{jplanehighJ} & \val{jplanehighmacrodb} \\
\midrule
D80 & \val{jnocarrierlowJ} & \val{jnocarrierlowmacrodb} & \val{jnocarrierhighJ} & \val{jnocarrierhighmacrodb} \\
Phase shift & \val{jwrongphaselowJ} & \val{jwrongphaselowmacrodb} & \val{jwrongphasehighJ} & \val{jwrongphasehighmacrodb} \\
Fixed support & \val{jfixedwronglowJ} & \val{jfixedwronglowmacrodb} & \val{jfixedwronghighJ} & \val{jfixedwronghighmacrodb} \\
\bottomrule
\end{tabular*}
\endgroup

%% file: tables/shift.tex
\begingroup\footnotesize\setlength{\tabcolsep}{1.3pt}
\begin{tabular*}{\linewidth}{@{\extracolsep{\fill}}lrrr@{}}
\toprule
Track & Views & PSNR & LPIPS \\
\midrule
Raw & \val{finalW3RcandidateSHIFTnall} & \val{finalW3RcandidateSHIFTpsnrall} & \val{finalW3RcandidateSHIFTlpipsall} \\
GF time & \val{finalW3RGFtimeSHIFTnall} & \val{finalW3RGFtimeSHIFTpsnrall} & \val{finalW3RGFtimeSHIFTlpipsall} \\
F time & \val{finalW3RFtimeSHIFTnall} & \val{finalW3RFtimeSHIFTpsnrall} & \val{finalW3RFtimeSHIFTlpipsall} \\
Online & \val{finalW3RguardedSHIFTnall} & \val{finalW3RguardedSHIFTpsnrall} & \val{finalW3RguardedSHIFTlpipsall} \\
LOO & \val{finalW3RcandidateCALnall} & \val{finalW3RcandidateCALpsnrall} & \val{finalW3RcandidateCALlpipsall} \\
\midrule
Large Ours & \val{finalW3RcandidateEXTnall} & \val{finalW3RcandidateEXTpsnrall} & \val{finalW3RcandidateEXTlpipsall} \\
Large GF time & \val{finalW3RGFtimeEXTnall} & \val{finalW3RGFtimeEXTpsnrall} & \val{finalW3RGFtimeEXTlpipsall} \\
\bottomrule
\end{tabular*}
\endgroup

%% file: sections/limits.tex
\section{Discussion and Conclusion}\label{sec:conclusion}
\paragraph{Limitations and physical validation.}
All results come from theory and physical simulation. With \val{objectCount} independent held-out objects, corrected tests do not justify extrapolating quantitative gains to arbitrary shapes or materials. Conditional color recovery requires a non-isoluminant color line persisting across frequencies with verified two-view support; conservative gating avoids false chroma writes on ordinary scenes at the expense of screening overhead, while sparse local leakage remains on the isoluminant control. We further assume rigid fixed-axis rotation and calibrated stationary cameras; shaft wobble, deformation, nonlinear camera response, and low-texture turn-count errors must be audited separately on real hardware. Next, we will evaluate a non-coaxial rig on a variable-speed turntable—keeping shaft-encoder angles hidden for independent pose evaluation and calibrating linear RAW response and isoluminant targets on physical sensors.

\paragraph{Conclusion.}
Non-coaxial event-RGB reconstruction under fast rotation separates into two principles. Geometrically, fitting a shared 3D Gaussian field along each camera's native rays bypasses 2D parallax errors without a shaft encoder or beam splitter and yields large novel-view gains. Photometrically, sharp edges do not guarantee true chroma: recovering erased colors at exposure nulls requires verifiable cross-frequency material evidence and conservative abstention, complemented directly by programmable varying shutters when available.

%% file: sections/proofs.tex
\section{What the observations determine}\label{app:proofs}
The first three propositions ask which properties of motion survive projection and unknown timing. The last two address the remaining ambiguity even if motion were known exactly. We then construct a case in which the material and timing must interact, and another in which no algorithm can recover a hidden surface.

\subsection{Minimum separation of the camera orbits}
\begin{proof}[Proof of Proposition~\ref{prop:orbit}]
Choose coordinates relative to the pivot and write $C_a-\pp=h_a\uu+\rho_a e_a$. For $\rho_a>0$, $e_a$ is a unit vector perpendicular to $\uu$. The camera center in the object's coordinate system is
\[
 \widetilde C_a(t)=\pp+h_a\uu+\rho_a R_\uu(-\theta(t))e_a.
\]
A change of time can only change the relative radial angle $\psi$, so the squared separation satisfies
\begin{align*}
 \|\widetilde C_r-\widetilde C_e\|^2
 &= (h_r-h_e)^2+\rho_r^2+\rho_e^2\\
 &\quad-2\rho_r\rho_e\cos\psi .
\end{align*}
When both radii are positive the cross term is smallest for aligned radial directions. Substituting $\cos\psi=1$ yields the stated minimum. The same expression holds on the axis, where the cross term vanishes. Sampling only a finite set of times can increase this distance but cannot decrease it.
\end{proof}
This calculation explains why two offset cameras may still give a deceptively easy alignment problem. If both centers have the same radius and height, a uniform spin converts their azimuth difference into a constant delay. One can then match the centers by retiming and account for ray orientation by a rotation. Even on this common orbit, varying speed requires a different delay at different phases.

\subsection{Why a swept silhouette reveals the axis}
\begin{proof}[Proof of Proposition~\ref{prop:axis}]
The symmetry comes from the sweep itself. Let $\mathcal S$ denote the occupied set in the reference pose. A point of $\mathcal S$ traces either a complete circle about the spin line or a stationary point on it. Reflecting any such orbit in a plane through the spin line preserves the orbit as a set. The union is therefore symmetric even if a single pose has no reflection symmetry.

For camera $a$, choose the plane containing both the spin line and the optical center. If $n_a$ is its unit normal in camera coordinates, reflection fixes the ray origin and takes direction $r$ to $(I-2n_an_a^\top)r$. Whenever both directions are visible to the camera, the two rays either intersect the sweep together or both miss it. In homogeneous pixels, conjugating the reflection by the camera intrinsics gives
\[
 x'\ \sim\ K_a(I-2n_an_a^\top)K_a^{-1}x .
\]
The resulting involution generally differs from a Euclidean reflection of the pixels.
In world coordinates the two planes have equations $\bar n_a^\top(X-C_a)=0$. If the planes are distinct, their intersection is the spin line, parallel to $\bar n_r\times\bar n_e$. Reversing this direction preserves both planes.
\end{proof}
The proof applies to binary support. Reflecting the time-averaged colors or the event counts would also require symmetry of the texture and its sampling. A circular silhouette can leave the choice of a reflection plane ambiguous, and nearly coincident planes make their intersection sensitive to contour error. These failure modes explain why the front end uses the temporal order of events as a separate cue.

\subsection{When timing and azimuth can be separated}
\begin{proof}[Proof of Proposition~\ref{prop:clock}]
Consider a phase observation $\theta(s-\delta)+b$ at event time $s$. For $\theta(t)=\omega t+\theta_0$, the transformation $(\delta,b)\mapsto(\delta+\eta,b+\omega\eta)$ changes neither this observation nor any of its harmonics. To examine a speed ramp, unwrap the local phase observations and divide each by its harmonic order. Differentiating with respect to $(b,\delta)$ now gives rows $(1,-\omega_j)$.
With positive weights $q_j$, the determinant of the normal matrix is
\[
 \Big(\sum_j q_j\Big)^2
 \operatorname{Var}_{q}(\omega_j).
\]
The weighted speed variance is positive exactly when these two columns are independent. If every observation has its own $b_j$, the columns for the offsets already span the clock column. With several groups of observations, eliminating the group offsets centers the speeds within each group. Only speed variation within a group contributes to clock estimation.
\end{proof}
A small residual after fitting azimuth can thus coexist with a large clock error. Knowing the absolute azimuth removes that particular ambiguity, but the argument is local to a choice of phase unwrap. Harmonics with a common divisor leave discrete aliases, and an occluded mark may remove precisely the measurement that would distinguish them.

\subsection{Constructing a pattern invisible to both cameras}
\begin{proof}[Proof of Proposition~\ref{prop:null}]
On an interval of fixed visibility, expand angular radiance as $f(\varphi)=\sum_k c_k e^{ik\varphi}$. Inserting $f(\varphi-\theta(t))$ into the exposure integral gives Eq.~\eqref{eq:transfer}. At constant angular velocity, factoring out the phase $e^{-ik\theta(t_n)}$ at the center of the shutter leaves
\[
 \frac{1}{\tau}\int_{-\tau/2}^{\tau/2}e^{-ik\omega s}\,ds
 =\frac{\sin(k\omega\tau/2)}{k\omega\tau/2},
\]
with value one at zero by continuity. Choose an order with $H_{nk}=0$ in every exposure. Add a conjugate pair of coefficients along $d\in\ker\w^\top$, small enough to remain in gamut. The conjugate pair gives a real color perturbation. Each RGB integral cancels it, while its instantaneous luminance is zero under fixed geometry and scalar transport. The event sensor therefore starts with the same log intensity and encounters exactly the same threshold crossings at the same times.
\end{proof}
Two practical qualifications follow. First, even a luminance variation may remain below threshold or disappear under saturation and missed events. Second, a visibility change multiplies the angular signal by a time-dependent window, mixing Fourier orders. A zero of the ideal shutter may then disappear. Identifiability in that setting depends on the rank of the windowed measurement matrix.

\paragraph{A two-ink construction.}\label{app:ink}
Figure~\ref{fig:ink} illustrates a rotating cylindrical surface over one turn. Let $m=\val{mode}$, $u_0=(1,1/2,-1)^\top$ and $d=(1,-w_R/w_G,0)^\top$. The two linear RGB signals are
\begin{align*}
 \cc_A(\varphi)&=\tfrac12\ones+
  \tfrac18 u_0(\cos\varphi+\cos m\varphi),\\
 \cc_B(\varphi)&=\cc_A(\varphi)+\tfrac15 d\cos m\varphi.
\end{align*}
Both remain within the RGB cube. At a centered shutter width of $2\pi/m$, they integrate to the same
$\tfrac12\ones+\tfrac18u_0\sinc(\pi/m)\cos\varphi$.
Their luminances agree pointwise. Consequently even a perfect rank test on all transmitted frequencies accepts the same line in both examples. Only the first surface obeys the extrapolation at $m$. In panel (c) the horizontal variable is the absolute cosine between a unit color direction and the luminance vector. We vary this direction independently of panels (a) and (b).

\subsection{How a local material constraint changes the inverse}
\begin{proof}[Proof of Proposition~\ref{prop:line}]
For a centered color signal confined to direction $u$, the scatter matrix is $S=\operatorname{Var}(a)uu^\top$. The condition $\w^\top S\w>0$ makes $S\w/(\w^\top S\w)=u/(\w^\top u)$ independent of the sign and scale used to describe the line. If a missing coefficient has the same direction, its luminance $Y_k=(\w^\top u)a_k$ determines its full color $u a_k=gY_k$. A photometric scale is still necessary because log-intensity differences alone are invariant to a global brightness multiplier.

To see why a second material direction matters, allow the missing coefficient to vary in the span of independent $u_1,u_2$. Restricting $\w^\top$ to this plane leaves a nontrivial kernel. If either response is nonzero, one such direction is
\[
 d=(\w^\top u_2)u_1-(\w^\top u_1)u_2.
\]
If both responses vanish, the entire plane is invisible to events. In either case, a sufficiently small perturbation in the kernel at a shutter null preserves both observations by Proposition~\ref{prop:null}.
\end{proof}
Noise makes the distinction between a conditional inverse and a statistical predictor important. With independent zero-mean noise $\eta$ of variance $\sigma^2$, minimizing $\mathbb E\|\cc-g(Y+\eta)\|^2$ for centered signals gives the slope $S\w/(\w^\top S\w+\sigma^2)$. Our estimator uses rank and variance checks because the noise variance is unknown. Even a perfectly measured line at transmitted frequencies leaves a material assumption at the missing frequency. A change of ink at the finer scale would violate it.

\paragraph{Conditioning near isoluminance.}\label{app:condition}
Let $u$ and $\hat u$ be unit material directions with signs chosen to agree, $\kappa=|\w^\top u|$ and $\hat\kappa=|\w^\top\hat u|$, both positive. For complex Fourier coefficients the norm is the Euclidean norm over complex channels. With a known direction,
\[
 \|g(\widehat Y_k-Y_k)\|=|\widehat Y_k-Y_k|/\kappa .
\]
To allow error in the measured line, add and subtract $u/(\w^\top\hat u)$ in $\hat g-g$. By the triangle and Cauchy--Schwarz inequalities,
\begin{align*}
 \|\hat g\widehat Y_k-gY_k\|
 &\le \frac{|\widehat Y_k-Y_k|}{\hat\kappa}\\
 &\quad+\frac{|Y_k|\|\hat u-u\|}{\hat\kappa}
 \left(1+\frac{\|\w\|}{\kappa}\right).
\end{align*}
The first term describes a carrier error and the second describes direction error. In particular, a phase error $\psi$ at fixed amplitude gives first-term numerator $2|Y_k||\sin(\psi/2)|$. A nearly isoluminant direction can be exactly rank one while arbitrarily amplifying small errors. Testing rank alone therefore cannot justify recovery. The inequality assumes the direction persists across frequencies. It gives no bound on a new color component confined to the null.

\subsection{The best additive prediction of the four cylinders}\label{app:add}
Allow an oracle to observe every reference image and fit separate functions of the material and carrier signs. On their common upper-band support, stack the RGB targets as $X_{ab}$ and write $\|\,\cdot\,\|^2$ for the mean squared entry. Under equal weights on the four combinations, $1,a,b,ab$ are orthonormal. A prediction of the form $f(a)+g(b)$ can represent the first three components exactly. Only the coefficient of $ab$ remains, giving
\begin{align}
 D&=\tfrac14\sum_{a,b} ab X_{ab},\\
 \min_{f,g}\tfrac14\sum_{a,b}\|X_{ab}-f(a)-g(b)\|^2
 &=\|D\|^2.\label{eq:bound}
\end{align}
The optimal additive prediction at each pixel is $X_{ab}-abD$. With unit peak, the resulting PSNR ceiling is $-10\log_{10}\|D\|^2$. This derivation pools squared errors before converting to decibels. Averaging the four PSNR values instead would change the objective. Exceeding the bound demonstrates an interaction between the cues, without identifying a unique nonlinear estimator.

\subsection{Two indistinguishable cavities}\label{app:cavity}
A geometric ambiguity arises even for perfect camera calibration. We change the interior of the A02 tower without exposing it to either training camera. Both variants produce \val{matches} identical RGB exposure files and \val{events} matching event records, yet their high-view targets differ on \val{diff}\% of foreground pixels.
Since the training inputs are identical, a deterministic estimator returns a common prediction $P$ for targets $X_0$ and $X_1$. Expanding around their midpoint yields
\begin{align*}
 \tfrac12\sum_{i=0}^1\|P-X_i\|^2
 &=\left\|P-\tfrac12(X_0+X_1)\right\|^2\\
 &\quad+\tfrac14\|X_0-X_1\|^2 .
\end{align*}
The first term is nonnegative, so at least one variant has MSE of at least \val{twinFloor} on the evaluated high-view support. Its pooled PSNR cannot exceed \val{twinBound}~dB. Taking expectations gives the same worst-case risk bound for a predictor with independent randomization. This bound concerns the constructed pair. The ordinary A02 full-frame scores include other, visible surfaces.

%% file: sections/implementation.tex
\section{From sensor measurements to a Gaussian field}\label{app:implementation}
\subsection{Motion, surface support and rendering}
We estimate the axis from robust distances to the two swept contours, assuming an approximately upright rig within $\val{prior}^\circ$ and a clip long enough for the pattern to repeat. The silhouette planes leave translation of the pivot along the axis arbitrary. We fix this degree of freedom with a triangulated center. To determine the sign, we compare transport on temporally ordered event slices. Reversing time exchanges the two hypotheses, which tests the symmetry of the score independently of its accuracy.

\paragraph{Recovering quiet surfaces.}
An event carving can omit an entire face if the material produces little contrast. We measure the fraction of the eroded RGB foreground unexplained by the motion-compensated occupancy vote. If that fraction exceeds \val{gapMin}, Bridge considers additional voxels outside the carved set. A voxel must project near a gap in at least \val{votes} of \val{nVote} views and remain inside the silhouette in at least \val{nSil} views at both fractional shutter times \val{pEarly} and \val{pLate}. Otherwise we retain the original carving. This geometric evidence can recover a quiet face, but a hidden cavity can satisfy the same tests.
Compact concentrates mass on rays that already have substantial coverage. For the sum $A$ of the compositing weights, we compute the following confidence and hold it fixed during backpropagation,
\[
 \eta(A)=\operatorname{clip}\left(
 \frac{A-\val{coverStart}}{\val{coverSpan}},0,1\right)^2.
\]
We obtain depth variance by subtracting the squared weighted mean from the normalized second moment. Concentration alone cannot distinguish a true surface from a spurious layer in front of it. The Fixed-Compact ablation removes the coverage term and stops gradients through the compositing weights to examine this effect.

\paragraph{Rotational footprint and its derivative.}
Represent a projected splat by a random image point $U$ and sample time $T\sim\mathcal U[-d/2,d/2]$ independently. Motion at velocity $v$ translates the point to $U+vT$, whose covariance is
$\operatorname{Cov}(U+vT)=\Sigma+vv^\top d^2/12$.
The translated mixture has the same integrated mass as the original splat. Matching this mass to the unnormalized Gaussian integral $2\pi\alpha\sqrt{\det\Sigma}$ gives the opacity factor in Eq.~\eqref{eq:streak}. For $q=dv/\sqrt{12}$ the determinant lemma yields
\[
 \det\Sigma'=\det\Sigma\,(1+q^\top\Sigma^{-1}q).
\]
The CUDA kernel evaluates this identity with two-dimensional cofactors. In the nonsingular region away from clamping boundaries, the opacity differential is
\begin{align*}
 d\log\alpha' = d\log\alpha
  &+\tfrac12\operatorname{tr}(\Sigma^{-1}d\Sigma)\\
  &-\tfrac12\operatorname{tr}((\Sigma')^{-1}d\Sigma').
\end{align*}
On each cubic spline span, the quadratic Bernstein coefficients provide an analytic angular-velocity bound used in our standalone kernel test to limit angular displacement to $\val{stepMax}^\circ$ per segment. During training, segment counts are instead precomputed and frozen from the front-end phase trace with a planning margin below $\val{stepMax}^\circ$: all held-out main-protocol steady and variable-speed windows stay within $\val{stepMax}^\circ$ per segment, whereas degraded variable-speed sequences with front-end unwrapping failures (such as SHIFT F3) can exceed this bound. For \val{gradN} Gaussians, the largest relative discrepancy in the gradient check was \val{gradMax}. The RGB mean absolute error against the discrete reference was \val{cudaErr}. This comparison tests the continuous footprint between changes in visibility order.

\paragraph{Removing brightness scale on an event ray.}
The event signal gives a sequence of ratios along a ray. We remove its unknown scale in both linear and log luminance. Let $v_j$ be $\log y_j-\ell_j$ after subtracting its $q$-weighted mean, and define $\rho_\epsilon(u)=\sqrt{u^2+\epsilon^2}-\epsilon$. On valid rays, the long-window loss is the $q_j$-weighted average of
\[
 \rho_{\val{radEps}}(y_j-a^\star r_j)
 +\val{logTail}\,\rho_{\val{logEps}}(v_j)
\]
The scale $a^\star$ minimizes $\sum_jq_j(y_j-ar_j)^2$, whereas centering the log residual eliminates an additive constant. We solve these quadratic subproblems before applying the robust penalty. A floor on endpoint confidence limits the influence of uncertain events without removing them entirely.

To balance the event terms against exposure loss $L_B$, we multiply each event loss $L$ by a factor held fixed during differentiation,
$\min(\val{capFlux},bL_B/\max(L,\epsilon))$. Flux combines the short and long windows with weights \val{weightShort} and \val{weightFull} and sets $b=\val{budgetFlux}$. Scalar uses only the short term with $b=\val{budgetScalar}$. We increase the event contribution gradually at startup for both models. Because these models also differ in weighting, we use \GF{} to isolate the contribution of conditional color recovery.

\subsection{Separating evidence for the material and the carrier}
We first identify frequencies at which RGB can constrain the material. For each RGB shutter interval, we integrate Eq.~\eqref{eq:transfer} with \val{quadNodes}-node Gauss--Legendre quadrature at the estimated clock offset and phase. Our real design contains a constant and the real and negative imaginary parts of the complex columns through order \val{fitOrder}. We retain columns with root mean square transfer above \val{keepD}. To estimate the color line we further restrict the orders to at most \val{ordD} and the transfer to at least \val{passD}. Thus the missing component cannot determine its own color direction.

The transmitted coefficients define a positive semidefinite RGB scatter matrix $S$. We estimate $g$ using Eq.~\eqref{eq:colorline} with a numerical floor and repeat the fit on alternating blocks of \val{splitD} exposures. For eigenvalues $\lambda_1\ge\lambda_2\ge\lambda_3$, the tests for a dominant color line, sufficient luminance variation and small unexplained variance are
\begin{align*}
 \lambda_2/\lambda_1 &\le \val{rankRatio},\quad
 \sqrt{\w^\top S\w}\ge\val{rankStd},\\
 1-\frac{(\w^\top S\w)\|g\|^2}{\operatorname{tr} S}
 &\le\val{rankRes}.
\end{align*}
Each split must give a slope within \val{rankDrift} of the pooled estimate. We also exclude nearly gray slopes, dark or saturated means and unstable constant terms. A line that satisfies these conditions still requires a coherent event carrier.

To avoid fitting that carrier everywhere, R1 samples approximately $\val{rgbProbe}^2$ RGB locations and up to \val{foldNom} cached event windows. An order of at least \val{weakMin} qualifies as weak if its transfer magnitude is at most \val{weakAtt} in a fraction \val{weakFrac} or more of the windows. We require at least \val{screenSupport} points in a $\val{tube}\times\val{tube}$ neighborhood and event phase agreement of at least \val{screenPhase}. Each native image must contain a connected component of at least \val{maskCore} core points. The event component must support a common harmonic order.
For surviving regions we select a weak order using the actual shutter responses. The event coefficient must have magnitude at least \val{energyEv}, with maximum deviation between splits no greater than \val{relEv} times its magnitude plus \val{relOff}. We match the two views reciprocally using expected depths and require compositing mass above \val{pairAlpha} in both cameras.

\subsection{Testing phase in each camera's coordinates}
A complex coefficient has two real coordinates. To quantify uncertainty in camera $a$, form a normalized difference $h=(x^{(1)}-x^{(2)})/(2s_a)$ between the two exposure splits, once for the observation and once for the prediction. At order $j$ we use the covariance
\begin{equation}
 \Sigma_{aj}=\left(\frac{C}{\val{sigmaDiv}s_a}\right)^2 I
 +\sum_h\left(\frac{hh^\top}{2}+\frac{\|h\|^2 I}{4}\right)
\end{equation}
where $C=\val{evC}$ and the sum runs over the two differences. We average Mahalanobis cost per real coordinate over orders and require costs at most \val{eyeBound} for each camera and \val{pairBound} for the difference. We approximate the latter covariance by $\Sigma_{rj}+\Sigma_{ej}$, ignoring dependence through the shared field. To prevent a large uncertainty from hiding a discrepancy, we also bound the uncertainty radius by \val{radiusMax} and the innovation norm by \val{magMax}, with prediction norm at least \val{powerMin}.

For the stacked real phase tangents $t_a$ in Eq.~\eqref{eq:phase}, let $\lambda_a=\val{phaseRidge}/s_a^2$ and stack the frequency covariances in a block-diagonal matrix $\Sigma_a$. Propagating uncertainty through the phase estimate gives
\[
 \sigma_a^2=\frac{t_a^\top\Sigma_at_a}{(\|t_a\|^2+\lambda_a)^2}.
\]
Writing $\sigma^2=\sigma_r^2+\sigma_e^2$, we require $|d_r-d_e|\le\val{sigmaReg}\sigma$, $k|d_r-d_e|<\pi/2$ and $k\sigma<\pi/2$. The second and third inequalities control the actual phase at the weak harmonic. Their role is apparent in an earlier experiment in which the quadratic tests alone retained \val{rMin} of \val{rMax} pairs despite a $\val{phaseErr}^\circ$ shift.

Finally, an image correspondence must support a specific Gaussian in both splits. Let $m_{ib}$ be the accumulated mean two-view weight of Gaussian $i$ in split $b$ and $D_i$ its total visible mass. We require
\begin{align*}
 \frac{\sum_b m_{ib}}{\max(D_i,\val{rayEps})}
 &>\val{rayRatio},\\
 D_i&>\val{rayMass},\qquad \min_b m_{ib}>\val{rayPair}.
\end{align*}
Event support also requires mass in both splits, a dominant-frequency fraction of at least \val{dominant}, phase coherence of at least \val{coherence} and a weak-exposure fraction of at least \val{duty}. Conflicting evidence from a quiet foreground region can rule out an update. Since the weights entering $m_{ib}$ are nonnegative, counting every eligible pair gives an upper bound for these mass tests at fixed geometry. The event constraint can still eliminate every Gaussian in that set.

\subsection{Solving for a change in surface color}
We stack the sparse radiance Jacobians from both cameras in $G$, with one column per selected Gaussian. When several RGB pixels reuse an event pixel at the same time, we divide the event row and its target by the square root of that multiplicity. We multiply the event harmonic by the estimated material slope and interpolate in angle only for supported patches. The target $D$ combines the constant, transmitted and carrier terms, subtracts the current prediction and projects the residual onto $B$. We attenuate it according to the strength of the weak band.

We also constrain the effect of this correction on the measured exposures. The operator $P$ inserts RGB increments into the temporal grid, assigning zero to missing entries. The operator $A$ maps the sharp basis to the exposure design through a regularized inverse and spectral normalization. We use the remaining chroma residual $E$ in the exposures, setting its target correction to zero on traces with valid fraction below \val{useTrace}. With column masses $M$ floored at \val{pFloor}, the problem becomes
\begin{align}
 \min_Z\quad &\|GZ-D\|_F^2+\lambda\|APGZ-E\|_F^2\nonumber\\
 &+\rho\|M^{1/2}Z\|_F^2 ,
 \quad \cc_i+Bz_i\in[0,1]^3 .
\end{align}
We take \val{writeIter} accelerated projected steps using diagonal scaling, with $\lambda=\val{writeWeight}$ and $\rho=\val{writeRidge}$, enforcing the box constraint $\cc_i+Bz_i\in[0,1]^3$ via luminance-preserving Euclidean projection onto the null plane $\w^\top\Delta\cc_i=0$. During relit rendering before compositing, a single per-Gaussian scalar $\gamma_i$ scales each relit chroma increment to the available gamut; clipping channels independently would instead rotate the update out of the null plane in Eq.~\eqref{eq:invariant}. The maximum measured luminance drifts were \val{paramY} in Gaussian parameters and \val{dY} in rendered query images.

\subsection{Matching computation across methods}
The main system uses \val{inputsA} RGB exposures and the corresponding events, whereas the full RGB control uses \val{inputsAll} exposures. Each field starts with \val{points} Gaussians and can grow to \val{cap}. If R1 finds a plausible patch, the backbone runs for \val{steps} steps before carrier estimation and color recovery. Otherwise Flux continues to use the remaining budget of \val{coreCost}~s in total, scaled by \val{extFactor} at higher resolution. We measure elapsed time every \val{strideSteps} steps and account for preprocessing separately when matching \GF{} to the total runtime on a single RTX \val{gpu}. A deviation above \val{tolerance}\% permits one repeat based solely on time, with both attempts retained. We report residual differences up to \val{excl}\% and exclude larger deviations from equal-time claims.

%% file: sections/details.tex
\section{Additional experiments and reproducibility}\label{app:details}
\begin{figure*}[t]
\centering\includegraphics[width=\linewidth]{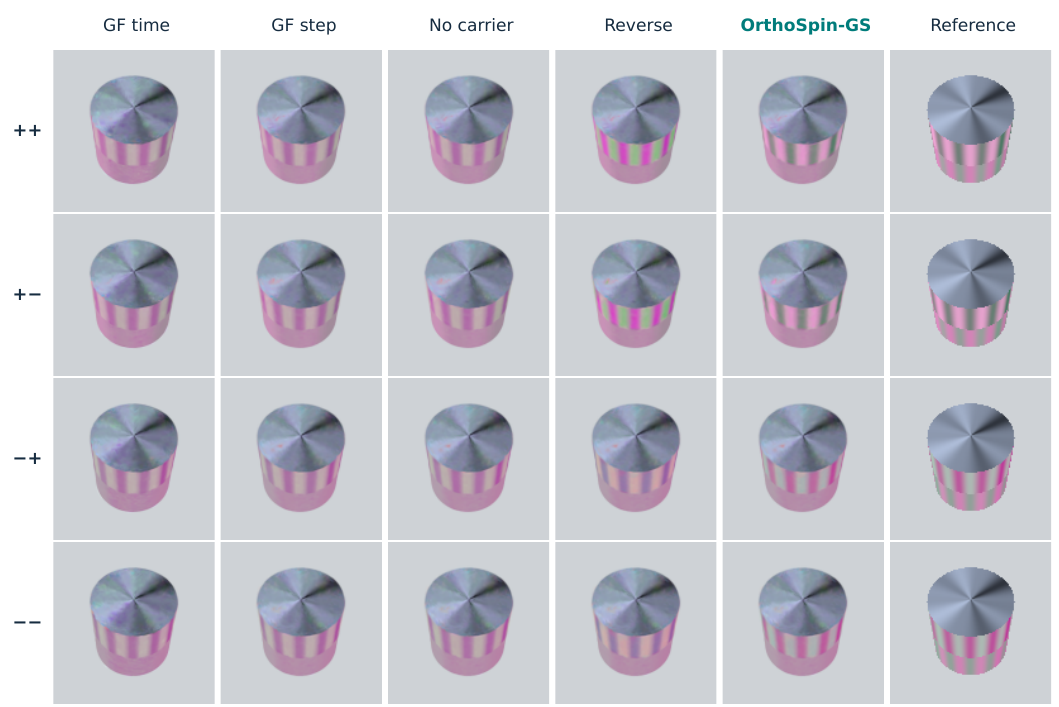}
\caption{\textbf{Color order at the higher elevation.} Each row shows a material and carrier combination from Table~\ref{tab:cells} at frame \val{frame} (counting from one), at the native $\val{devSide}^2$ resolution. The reversed stripes appear sharp but exchange the intended colors. The lower band has no luminance modulation to reveal their phase. Figure~\ref{fig:factorial} crops the corresponding low view. All methods use the same display conversion.}\label{fig:full}
\end{figure*}

\subsection{Measuring the signed color response}\label{app:measure}
The known material direction and reference phase allow us to distinguish a correct stripe from one of the same contrast but opposite hue. We reserve both for evaluation. After eroding each band mask separately, we fit a constant and sine and cosine terms through order \val{evalOrder} at each retained pixel, checking rank before applying the pseudoinverse. Let $\varphi$ be the surface coordinate. We project the order-\val{mode} terms onto the reference sinusoid
\[
 \sin\!\big(\val{mode}(\varphi-\theta)+\val{phaseBias}\big).
\]
If $x$ is the resulting RGB coefficient and $v=u-\ones(\w^\top u)$ the chromatic component of the test material, the signed score $C_{ab}$ is the spatial mean of
\[
 \frac{v^\top(x-\ones\,\w^\top x)}{v^\top v}
\]
over the band. The interaction of these scores isolates signed transfer, whereas PSNR penalizes every source of RGB error, including phase, amplitude, lighting and geometry. Figure~\ref{fig:full} shows the full second view.

For P0 we require a change on at least \val{matCover}\% of the upper band and a reduction of at least \val{matDrop}\% in chroma MAE on the changed pixels. In the negative regions a change greater than $\val{tiny}$ may cover at most \val{negativeCover}\% of pixels, and the high-pass RMS must stay below or equal to \val{negativeRMS}. Reporting both coverage and amplitude prevents a spatially small artifact from disappearing into a global mean.

\begin{table}[!tb]
\centering
\caption{\textbf{The four J4 cylinders in Fig.~\ref{fig:factorial}.} First sign: material slope ($a$); second sign: carrier ($b$). Upper-band PSNR is computed per cell and view.}\label{tab:cells}
\input{tables/cells.tex}
\end{table}
\begin{table}[!tb]
\centering
\caption{\textbf{Material boundary controls.} Up and Lo list changed-pixel percentages; Gain measures chroma MAE reduction on changed upper-band pixels.}\label{tab:material}
\input{tables/materials.tex}
\end{table}
\begin{figure*}[!t]
\centering\includegraphics[width=\linewidth]{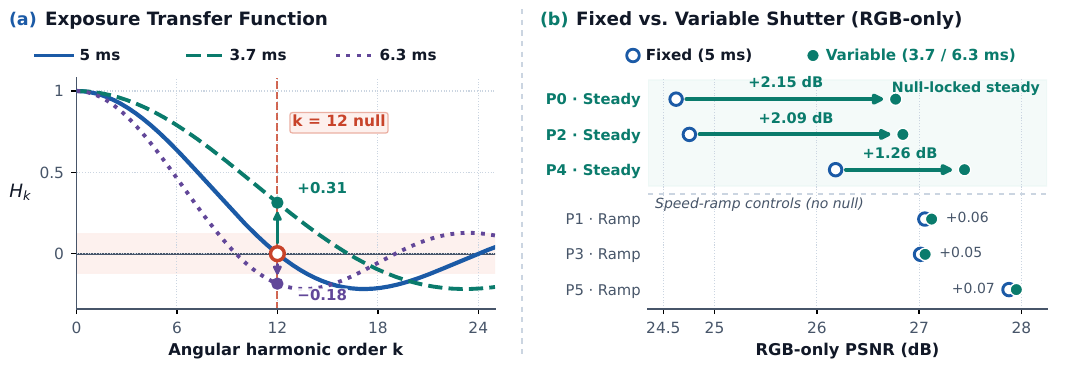}
\caption{\textbf{Exposure transfer null lifting via varying shutter schedules.}
\textbf{(a)} Analytic exposure transfer $H_k$ at \val{rpm}~RPM showing how alternating \val{ctShort}~ms and \val{ctLong}~ms shutters lift the fixed \val{exp}~ms null at $k=\val{mode}$.
\textbf{(b)} RGB-only reconstruction PSNR grouped by motion regime: null-locked steady runs (P0, P2, P4; e.g., \val{ctP0fixedRGB} to \val{ctP0varRGB}~dB on P0) gain substantially under variable exposure, whereas speed-ramp controls (P1, P3, P5) remain invariant.}\label{fig:shutter}
\end{figure*}

\begin{table}[tb]
\centering\caption{\textbf{Changing the exposure schedule.} PSNR in dB for fixed (F) and varying (V) exposures. T changes timing alone. A plus sign indicates that events are available. Shift offsets the events used for the color correction in V+. These acquisition experiments use an earlier reconstruction model.}\label{tab:ct}
\input{tables/ct.tex}
\end{table}

\paragraph{Interpreting the shutter comparison.}
Table~\ref{tab:ct} pairs steady rotation with a speed ramp for a color line (P0/P1), a rank-two material (P2/P3) and an isoluminant pattern (P4/P5). Varying speed already changes the shutter transfer, which can reduce the additional information supplied by a varying exposure. The V+ and Shift columns show no consistent separation. Consequently this earlier acquisition experiment cannot establish that the color correction depends on accurate event phase. The fixed-support intervention in Table~\ref{tab:interact} tests that dependence directly.

\begin{table}[tb]
\centering\renewcommand{\arraystretch}{.90}\caption{\textbf{Depth concentration on development objects.} Equal-step comparisons report full and foreground PSNR in dB. $H_2$ is the percentage of rays with expected depth within \val{tolMM}~mm of the surface. $F_2$ is the percentage of compositing mass in front of that interval. Fixed denotes Fixed-Compact.}\label{tab:geo}
\input{tables/geometry.tex}
\end{table}
\paragraph{Expected depth and visible mass.}
Two layers on opposite sides of a surface can give the right mean depth while assigning little weight to the surface itself. A model that misses many rays may also appear to have very little mass in front of the surface. Table~\ref{tab:geo} therefore reports both measures. Bridge and Compact recover much of the missing surface on H02, at a cost in depth accuracy on A01. On A02 the foreground improves while the full-frame score falls. We use the same 1R model across parts, retaining both trade-offs.

\subsection{What can be reproduced from the same input?}\label{app:audit}
\begin{figure*}[!t]
\centering\includegraphics[width=\linewidth]{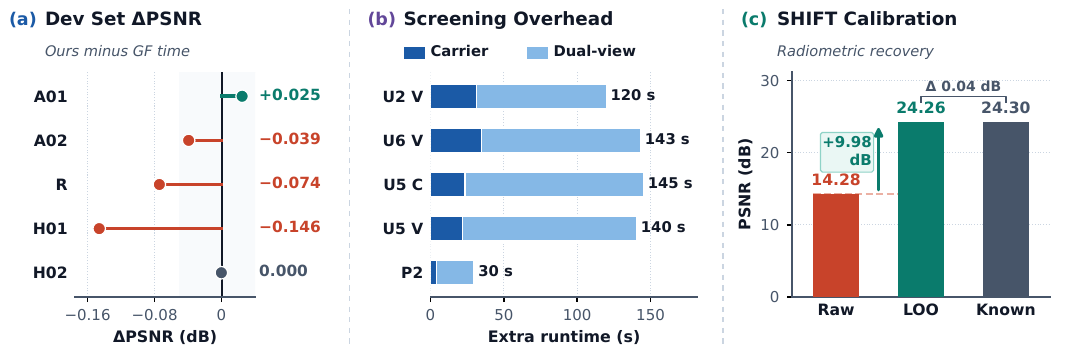}
\caption{\textbf{Overhead and radiometric degradation diagnostics.}
\textbf{(a)} Equal-time PSNR differences (OrthoSpin-GS minus \GF{}) on development objects A01--H02.
\textbf{(b)} Carrier-fitting and dual-view verification runtime on false-admission scenes with no chroma write (C: steady; V: ramp).
\textbf{(c)} On historical SHIFT sequences with valid motion, leave-one-object-out (LOO) radiometric calibration restores PSNR from \val{shiftRaw} to \val{shiftBlind}~dB, closely matching the known-response oracle (\val{shiftKnown}~dB).}\label{fig:cost}
\end{figure*}
\begin{table}[!tb]
\centering
\caption{\textbf{Equal-time parity on development objects.} Means over \val{nDev} parts and repeated timing blocks; HP denotes high-pass error on eroded foreground.}\label{tab:cost}
\input{tables/noninferiority.tex}
\end{table}
For each ordinary development object we repeated the comparison in \val{nBlocks} timing blocks at seed \val{seed}. Across \val{nPairs} pairs, the reported total times differ by at most \val{timingErr}\%. OrthoSpin-GS and \GF{} used \val{xSteps} and \val{gSteps} optimization steps in aggregate (Table~\ref{tab:objects}). Table~\ref{tab:stress} includes the additional fits that progressed to carrier estimation, irrespective of the outcome.

Recovering a saved prediction exactly and fitting a new model from the same observations are different reproducibility tests. The development study comprised \val{runs} training runs and \val{views} renderings. We verified the stored bytes in \val{archives} archives containing \val{members} entries and \val{checkpts} snapshots. Independent retraining under the same schedule reproduced both views byte for byte on \val{replayEqual} of \val{replays} objects. The mean PSNR difference between the original and repeated fits was $\val{replayDiff}$~dB. We therefore measure variability across fits even when their numerical scores agree closely.

For the held-out study, we recorded hashes of the method, sampling procedure and planned comparisons before generating the parts, then recorded the random draw separately. We check the chronology and require one finite observation for every method, motion, seed and view used in a mean. If a method declines a case, we keep that case visible and omit the corresponding complete-set average. Several interventions can yield exactly the same prediction when a surface receives no correction. They share a fitted model and count as a single fit for purposes of inference.

\begin{table}[tb]
\centering\caption{\textbf{Variation across development objects.} We average PSNR over repeated fits and report differences from \GF{}. Positive PSNR and negative LPIPS differences favor OrthoSpin-GS.}\label{tab:objects}
\input{tables/objects.tex}
\end{table}
\begin{table}[tb]
\centering\caption{\textbf{Time spent after the early screen.} Fit measures carrier estimation and Test measures the color correction. P0 supports recovery. The other objects incur both costs without changing the field. Each has an independent time-matched comparison.}\label{tab:stress}
\input{tables/stress.tex}
\end{table}

\subsection{Camera model and motion profile}\label{app:sensor}
To accelerate and decelerate continuously over $T=\val{dur}$~s, we normalize time as $v=t/T$. Let $h_a(v)=3x^2-2x^3$, where $x$ is $(v-a)/\val{rampLen}$ clipped to the unit interval. The angular speed in RPM is
\[
 \val{rpmLo}+(\val{rpmHi}-\val{rpmLo})
 (h_{\val{accStart}}(v)-h_{\val{decStart}}(v)).
\]
We integrate speed to obtain the phase before rendering. A common change of coordinates perturbs the camera rig by up to $\val{rigTilt}^\circ$ per Euler component and \val{rigMove}~mm per translation component. Each held-out part keeps the same simulated hardware across training seeds.

\paragraph{Simulating a departure from nominal calibration.}
In SHIFT the positive and negative contrast thresholds are $\val{shiftPlus}$ and $\val{shiftMinus}$ with spatial variation \val{shiftSpatial}. We simulate dark activity and a hot-pixel fraction of \val{shiftHot}, response and refractory times of \val{shiftTau} and \val{shiftDead}~$\mu$s, and a rate cap based on \val{shiftCap} of the nominal peak. We perturb the clock by \val{shiftClk}~$\mu$s and its drift by \val{shiftPpm}~ppm in magnitude. The event sensitivity vector $(\val{shiftR},\val{shiftG},\val{shiftB})$ represents a hypothetical spectral mismatch. The RMS geometric calibration error is \val{shiftErr}~px.

The RGB camera samples Poisson counts at \val{shiftGain} counts per unit intensity with additive Gaussian read noise of standard deviation \val{shiftRead} counts. It applies a power response with exponent $1/\val{shiftGamma}$, quantizes to \val{shiftBits} bits and spreads row readout over \val{shiftRoll}~$\mu$s. Reconstruction receives nominal camera metadata. Since several parameters vary together, the combined benchmark measures sensitivity to a device mismatch. We use separate response and phase interventions to assess their contributions to the earlier results.

\subsection{Implications for physical acquisition}
The distinction between a missing RGB frequency and a joint null suggests two measurements for a physical rig. First, flat fields and a gray ramp can tie raw counts to linear irradiance, provided that exposure edges, analog gain and native timestamps are recorded. Second, a separate color target can measure spectral sensitivity and the thresholds for both event polarities. A pair of colors with the same RGB luminance may generate events on the physical sensor, moving the boundary of the joint null.

The geometric calibration must preserve each camera's intrinsics and distortion, as well as their relative orientation and baseline. An asymmetric rotating target can then test the rotation sign and repeat order. A speed ramp gives an independent check on timing before fine texture is interpreted. Any encoder or short-exposure camera used as a reference would be reserved for evaluation. These measurements form the next experimental step beyond the present simulations.
\subsection{How the two-camera adapters affect the comparison}\label{app:adapters}
\paragraph{Why does the impeller disappear?}
In Fig.~\ref{fig:teaser} (top right), the projected EDI reconstruction is almost uniform at the higher elevation. We checked whether this could be an error in transferring the images or loading the cameras. At seed \val{seed}, an independent reconstruction of the EDI inputs differed in only \val{adapterChanged} of \val{adapterScalar} sampled channel values, by at most \val{adapterCode} code value. Reprojecting the saved Gaussians on the CPU reproduced the stored views with a mean absolute error of $\val{adapterMAE}$ in linear RGB over \val{adapterSamples} sampled rays. The field also fit the sampled training images closely (MAE \val{adapterTrain}).

The loss of contrast is visible in the compositing weights. We estimated the background from the image borders and examined the central \val{adapterCount} sampled rays per frame. For the impeller under acceleration at the higher elevation, components more than \val{adapterAdvance}~mm closer to the camera than the estimated pivot and within \val{adapterThreshold} mean absolute RGB difference of the background accounted for \val{adapterMass}\% of the weight. These thresholds describe the observed failure. The test does not separate errors in planar transfer from depth ambiguity in fitting the resulting images.

\paragraph{Which events reach the teacher?}
E-D3DGS uses a depth test to transfer supervision across cameras in our implementation. On a development clip, only \val{adapterEarly}\% of the events reached the teacher with the original spatial initialization. Delaying point maintenance raised coverage to \val{adapterDelay}\%. Scaling the initial volume to the smaller camera footprint at the convergence plane while keeping the original maintenance schedule raised it to \val{adapterFov}\%. We fixed this last setting before evaluating the held-out objects. Mean teacher coverage there was \val{adapterSupport}\%. This fraction measures the availability of supervision during threshold estimation. The subsequent joint event loss samples events separately.

We report a single seed for this adaptation. Even counting only successful fits, its mean duration of \val{adapterSec}~s exceeded the \val{adapterLimit}~s per-fit budget for repeating an external comparison across seeds.

\paragraph{Timing and adapter scope.}
The service time used for the single-seed decision was \val{fitEDIService}~s including failed attempts. The successful-process mean above excludes those attempts. The end-to-end comparison in Table~\ref{tab:primary} also charges the estimated poses, clock and input conversions even when cached. For projected EDI the charge includes plane mapping, exposure integration, view construction and scene fitting. For EvDeblurNeRF we convert the linear RGB frames to the event intrinsics, preserve separate camera poses and recompute rays without memory offloading. The ERF-GS adapter error occurred at the call to the training routine, before its first update. It provides no evidence about the method's reconstruction quality.

\section{Results by training seed and camera elevation}\label{app:views}
The fixed-exposure comparison contains \val{mainRows} method evaluations including interventions. We add \val{stressRows} for combined sensor perturbations and \val{largeRows} at higher resolution. The resulting \val{totalRows} evaluations include repeated uses of a fitted field. To estimate sensitivity to training randomness, we average each method over objects, motions and views separately for seeds \val{seed}, \val{secondSeed} and \val{thirdSeed}. We report a standard deviation only for methods with all \val{stabN} object--motion--seed combinations.

\begin{table}[!htb]
\centering\caption{\textbf{How performance varies with elevation.} PSNR (dB) at seed \val{seed} for steady rotation (C) and the ramp (V). O and G denote OrthoSpin-GS and \GF{}. L and H are the low and high cameras.}\label{tab:details}
\input{tables/details.tex}
\end{table}
\begin{table}[!htb]
\centering\caption{\textbf{Variation across training seeds.} The column $s$ gives the sample standard deviation of \val{nSeeds} seed means in dB. Interventions on the same field share its training trajectory. Only methods with all seeds contribute to this comparison.}\label{tab:stable}
\input{tables/stability.tex}
\end{table}

Table~\ref{tab:details} retains both elevations, while Table~\ref{tab:stable} reports between-seed variability. The detailed comparisons below use the common seed so that methods with a single run per part can be evaluated on the same inputs. Each row refers to one camera, with an equal contribution from each evaluated instant. C and V refer to steady rotation and the speed ramp, respectively. Tables~\ref{tab:splitmain} and~\ref{tab:splitcounter} distinguish separately optimized models from changes to a fitted field. Equal scores in the second group can indicate a correction with empty support.

\paragraph{Reading the perturbation and external tables.}
Tables~\ref{tab:splitshift} and~\ref{tab:splitcal} compare the affected renderings with the leave-one-object-out response correction. This changes only their photometric scale. Table~\ref{tab:splitext} uses a higher native resolution with constant speed. Table~\ref{tab:splitw4} gives the individual external comparisons underlying Table~\ref{tab:primary}. The two elevations share a training run, so averaging their wall times counts the cost only once.
\clearpage
\input{tables/supplement}

%% file: tables/cells.tex
\begingroup\small\setlength{\tabcolsep}{2pt}
\begin{tabular*}{\linewidth}{@{\extracolsep{\fill}}lcrrrr@{}}
\toprule
Cell & Signs & $C_{\rm lo}$ & dB & $C_{\rm hi}$ & dB \\
\midrule
Z03 & $++$ & \val{cellCZ03low} & \val{cellPZ03low} & \val{cellCZ03high} & \val{cellPZ03high} \\
Y01 & $+-$ & \val{cellCY01low} & \val{cellPY01low} & \val{cellCY01high} & \val{cellPY01high} \\
Y02 & $-+$ & \val{cellCY02low} & \val{cellPY02low} & \val{cellCY02high} & \val{cellPY02high} \\
Y03 & $--$ & \val{cellCY03low} & \val{cellPY03low} & \val{cellCY03high} & \val{cellPY03high} \\
\bottomrule
\end{tabular*}
\endgroup

%% file: tables/materials.tex
\begingroup\footnotesize\setlength{\tabcolsep}{2pt}
\begin{tabular*}{\linewidth}{@{\extracolsep{\fill}}llrrrr@{}}
\toprule
ID & View & Up \% & Gain \% & $\Delta$ MAE & Lo \% \\
\midrule
P0 & Low & \val{covP0low} & \val{redP0low} & \val{diffP0low} & \val{lowerP0low} \\
P0 & High & \val{covP0high} & \val{redP0high} & \val{diffP0high} & \val{lowerP0high} \\
P2 & Low & \val{covP2low} & --- & \val{diffP2low} & \val{lowerP2low} \\
P2 & High & \val{covP2high} & --- & \val{diffP2high} & \val{lowerP2high} \\
P4 & Low & \val{covP4low} & --- & \val{diffP4low} & \val{lowerP4low} \\
P4 & High & \val{covP4high} & --- & \val{diffP4high} & \val{lowerP4high} \\
\bottomrule
\end{tabular*}
\endgroup

%% file: tables/ct.tex
\begingroup\footnotesize\setlength{\tabcolsep}{1pt}
\begin{tabular*}{\linewidth}{@{\extracolsep{\fill}}lrrrrrr@{}}
\toprule
ID & F & V & T & F+ & V+ & Shift \\
\midrule
P0 & \val{ctP0fixedRGB} & \val{ctP0varRGB} & \val{ctP0timePlaceboRGB} & \val{ctP0fixedBoth} & \val{ctP0varBoth} & \val{ctP0varShiftEv} \\
P1 & \val{ctP1fixedRGB} & \val{ctP1varRGB} & \val{ctP1timePlaceboRGB} & \val{ctP1fixedBoth} & \val{ctP1varBoth} & \val{ctP1varShiftEv} \\
P2 & \val{ctP2fixedRGB} & \val{ctP2varRGB} & \val{ctP2timePlaceboRGB} & \val{ctP2fixedBoth} & \val{ctP2varBoth} & \val{ctP2varShiftEv} \\
P3 & \val{ctP3fixedRGB} & \val{ctP3varRGB} & \val{ctP3timePlaceboRGB} & \val{ctP3fixedBoth} & \val{ctP3varBoth} & \val{ctP3varShiftEv} \\
P4 & \val{ctP4fixedRGB} & \val{ctP4varRGB} & \val{ctP4timePlaceboRGB} & \val{ctP4fixedBoth} & \val{ctP4varBoth} & \val{ctP4varShiftEv} \\
P5 & \val{ctP5fixedRGB} & \val{ctP5varRGB} & \val{ctP5timePlaceboRGB} & \val{ctP5fixedBoth} & \val{ctP5varBoth} & \val{ctP5varShiftEv} \\
\bottomrule
\end{tabular*}
\endgroup

%% file: tables/geometry.tex
\begingroup\footnotesize\setlength{\tabcolsep}{2pt}
\begin{tabular*}{\linewidth}{@{\extracolsep{\fill}}llrrrr@{}}
\toprule
ID & Model & dB & FG & $H_2$ & $F_2$ \\
\midrule
H02 & Carve & \val{geoH02Carve2} & \val{geoH02Carve3} & \val{geoH02Carve6} & \val{geoH02Carve8} \\
 & 1R & \val{geoH021R2} & \val{geoH021R3} & \val{geoH021R6} & \val{geoH021R8} \\
 & Fixed & \val{geoH02Fixed2} & \val{geoH02Fixed3} & \val{geoH02Fixed6} & \val{geoH02Fixed8} \\
\midrule
A02 & Carve & \val{geoA02Carve2} & \val{geoA02Carve3} & \val{geoA02Carve6} & \val{geoA02Carve8} \\
 & 1R & \val{geoA021R2} & \val{geoA021R3} & \val{geoA021R6} & \val{geoA021R8} \\
 & Fixed & \val{geoA02Fixed2} & \val{geoA02Fixed3} & \val{geoA02Fixed6} & \val{geoA02Fixed8} \\
\midrule
Z03 & Carve & \val{geoZ03Carve2} & \val{geoZ03Carve3} & \val{geoZ03Carve6} & \val{geoZ03Carve8} \\
 & 1R & \val{geoZ031R2} & \val{geoZ031R3} & \val{geoZ031R6} & \val{geoZ031R8} \\
 & Fixed & \val{geoZ03Fixed2} & \val{geoZ03Fixed3} & \val{geoZ03Fixed6} & \val{geoZ03Fixed8} \\
\midrule
A01 & Carve & \val{geoA01Carve2} & \val{geoA01Carve3} & \val{geoA01Carve6} & \val{geoA01Carve8} \\
 & 1R & \val{geoA011R2} & \val{geoA011R3} & \val{geoA011R6} & \val{geoA011R8} \\
\midrule
R & Carve & \val{geoRCarve2} & \val{geoRCarve3} & \val{geoRCarve6} & \val{geoRCarve8} \\
 & 1R & \val{geoR1R2} & \val{geoR1R3} & \val{geoR1R6} & \val{geoR1R8} \\
\midrule
H01 & Carve & \val{geoH01Carve2} & \val{geoH01Carve3} & \val{geoH01Carve6} & \val{geoH01Carve8} \\
 & 1R & \val{geoH011R2} & \val{geoH011R3} & \val{geoH011R6} & \val{geoH011R8} \\
\bottomrule
\end{tabular*}
\endgroup

%% file: tables/noninferiority.tex
\begingroup\footnotesize\setlength{\tabcolsep}{2pt}
\begin{tabular*}{\linewidth}{@{\extracolsep{\fill}}lrrr@{}}
\toprule
Metric & GF time & V4.6 & $\Delta$ \\
\midrule
PSNR (dB) & \val{ordinarygpsnr} & \val{ordinaryxpsnr} & \val{ordinarydeltapsnr} \\
LPIPS & \val{ordinaryglpips} & \val{ordinaryxlpips} & \val{ordinarydeltalpips} \\
FG $Y$ & \val{ordinarygYmae} & \val{ordinaryxYmae} & \val{ordinarydeltaYmae} \\
HP $Y$ & \val{ordinarygYhf3mae} & \val{ordinaryxYhf3mae} & \val{ordinarydeltaYhf3mae} \\
HP chroma & \val{ordinarygChf3mae} & \val{ordinaryxChf3mae} & \val{ordinarydeltaChf3mae} \\
\bottomrule
\end{tabular*}
\endgroup

%% file: tables/objects.tex
\begingroup\footnotesize\setlength{\tabcolsep}{1.7pt}
\begin{tabular*}{\linewidth}{@{\extracolsep{\fill}}lrrrr@{}}
\toprule
ID & GF & V4.6 & $\Delta$ dB & $\Delta$ LPIPS \\
\midrule
A01 & \val{objA01g.psnr} & \val{objA01x.psnr} & \val{objA01delta.psnr} & \val{objA01delta.lpips} \\
A02 & \val{objA02g.psnr} & \val{objA02x.psnr} & \val{objA02delta.psnr} & \val{objA02delta.lpips} \\
R & \val{objRg.psnr} & \val{objRx.psnr} & \val{objRdelta.psnr} & \val{objRdelta.lpips} \\
H01 & \val{objH01g.psnr} & \val{objH01x.psnr} & \val{objH01delta.psnr} & \val{objH01delta.lpips} \\
H02 & \val{objH02g.psnr} & \val{objH02x.psnr} & \val{objH02delta.psnr} & \val{objH02delta.lpips} \\
\bottomrule
\end{tabular*}
\endgroup

%% file: tables/stress.tex
\begingroup\footnotesize\setlength{\tabcolsep}{1.5pt}
\begin{tabular*}{\linewidth}{@{\extracolsep{\fill}}llrrr@{}}
\toprule
ID & Motion & Fit (s) & Test (s) & $\Delta$ dB \\
\midrule
U2 & Ramp & \val{stress2carriers} & \val{stress2tails} & \val{stress2deltapsnr} \\
U6 & Ramp & \val{stress3carriers} & \val{stress3tails} & \val{stress3deltapsnr} \\
U5 & Const. & \val{stress4carriers} & \val{stress4tails} & \val{stress4deltapsnr} \\
U5 & Ramp & \val{stress5carriers} & \val{stress5tails} & \val{stress5deltapsnr} \\
P0 & dev & \val{stress6carriers} & \val{stress6tails} & \val{stress6deltapsnr} \\
P2 & dev & \val{stress7carriers} & \val{stress7tails} & \val{stress7deltapsnr} \\
\bottomrule
\end{tabular*}
\endgroup

%% file: tables/details.tex
\begingroup\scriptsize\setlength{\tabcolsep}{1pt}
\begin{tabular*}{\linewidth}{@{\extracolsep{\fill}}lcrrrr@{}}
\toprule
ID & Law & O-L & O-H & G-L & G-H \\
\midrule
F1 & C & \val{finalW3RcandidateMAINpsnrstdseedF1C1000low} & \val{finalW3RcandidateMAINpsnrstdseedF1C1000high} & \val{finalW3RGFtimeMAINpsnrstdseedF1C1000low} & \val{finalW3RGFtimeMAINpsnrstdseedF1C1000high} \\
F1 & V & \val{finalW3RcandidateMAINpsnrstdseedF1V300-1500low} & \val{finalW3RcandidateMAINpsnrstdseedF1V300-1500high} & \val{finalW3RGFtimeMAINpsnrstdseedF1V300-1500low} & \val{finalW3RGFtimeMAINpsnrstdseedF1V300-1500high} \\
F2 & C & \val{finalW3RcandidateMAINpsnrstdseedF2C1000low} & \val{finalW3RcandidateMAINpsnrstdseedF2C1000high} & \val{finalW3RGFtimeMAINpsnrstdseedF2C1000low} & \val{finalW3RGFtimeMAINpsnrstdseedF2C1000high} \\
F2 & V & \val{finalW3RcandidateMAINpsnrstdseedF2V300-1500low} & \val{finalW3RcandidateMAINpsnrstdseedF2V300-1500high} & \val{finalW3RGFtimeMAINpsnrstdseedF2V300-1500low} & \val{finalW3RGFtimeMAINpsnrstdseedF2V300-1500high} \\
F3 & C & \val{finalW3RcandidateMAINpsnrstdseedF3C1000low} & \val{finalW3RcandidateMAINpsnrstdseedF3C1000high} & \val{finalW3RGFtimeMAINpsnrstdseedF3C1000low} & \val{finalW3RGFtimeMAINpsnrstdseedF3C1000high} \\
F3 & V & \val{finalW3RcandidateMAINpsnrstdseedF3V300-1500low} & \val{finalW3RcandidateMAINpsnrstdseedF3V300-1500high} & \val{finalW3RGFtimeMAINpsnrstdseedF3V300-1500low} & \val{finalW3RGFtimeMAINpsnrstdseedF3V300-1500high} \\
F4 & C & \val{finalW3RcandidateMAINpsnrstdseedF4C1000low} & \val{finalW3RcandidateMAINpsnrstdseedF4C1000high} & \val{finalW3RGFtimeMAINpsnrstdseedF4C1000low} & \val{finalW3RGFtimeMAINpsnrstdseedF4C1000high} \\
F4 & V & \val{finalW3RcandidateMAINpsnrstdseedF4V300-1500low} & \val{finalW3RcandidateMAINpsnrstdseedF4V300-1500high} & \val{finalW3RGFtimeMAINpsnrstdseedF4V300-1500low} & \val{finalW3RGFtimeMAINpsnrstdseedF4V300-1500high} \\
F5 & C & \val{finalW3RcandidateMAINpsnrstdseedF5C1000low} & \val{finalW3RcandidateMAINpsnrstdseedF5C1000high} & \val{finalW3RGFtimeMAINpsnrstdseedF5C1000low} & \val{finalW3RGFtimeMAINpsnrstdseedF5C1000high} \\
F5 & V & \val{finalW3RcandidateMAINpsnrstdseedF5V300-1500low} & \val{finalW3RcandidateMAINpsnrstdseedF5V300-1500high} & \val{finalW3RGFtimeMAINpsnrstdseedF5V300-1500low} & \val{finalW3RGFtimeMAINpsnrstdseedF5V300-1500high} \\
F6 & C & \val{finalW3RcandidateMAINpsnrstdseedF6C1000low} & \val{finalW3RcandidateMAINpsnrstdseedF6C1000high} & \val{finalW3RGFtimeMAINpsnrstdseedF6C1000low} & \val{finalW3RGFtimeMAINpsnrstdseedF6C1000high} \\
F6 & V & \val{finalW3RcandidateMAINpsnrstdseedF6V300-1500low} & \val{finalW3RcandidateMAINpsnrstdseedF6V300-1500high} & \val{finalW3RGFtimeMAINpsnrstdseedF6V300-1500low} & \val{finalW3RGFtimeMAINpsnrstdseedF6V300-1500high} \\
\bottomrule
\end{tabular*}
\endgroup

%% file: tables/stability.tex
\begingroup\scriptsize\setlength{\tabcolsep}{1pt}
\begin{tabular*}{\linewidth}{@{\extracolsep{\fill}}lrrrr@{}}
\toprule
Method & Views & PSNR & $s$ & LPIPS \\
\midrule
OrthoSpin-GS & \val{finalW3RcandidateMAINnall} & \val{finalW3RcandidateMAINpsnrall} & \val{finalW3RcandidateMAINsdall} & \val{finalW3RcandidateMAINlpipsall} \\
GF time & \val{finalW3RGFtimeMAINnall} & \val{finalW3RGFtimeMAINpsnrall} & \val{finalW3RGFtimeMAINsdall} & \val{finalW3RGFtimeMAINlpipsall} \\
GF step & \val{finalW3RGFstepMAINnall} & \val{finalW3RGFstepMAINpsnrall} & \val{finalW3RGFstepMAINsdall} & \val{finalW3RGFstepMAINlpipsall} \\
F time & \val{finalW3RFtimeMAINnall} & \val{finalW3RFtimeMAINpsnrall} & \val{finalW3RFtimeMAINsdall} & \val{finalW3RFtimeMAINlpipsall} \\
S time & \val{finalW3RStimeMAINnall} & \val{finalW3RStimeMAINpsnrall} & \val{finalW3RStimeMAINsdall} & \val{finalW3RStimeMAINlpipsall} \\
RGB only & \val{finalW3RRGBonlyMAINnall} & \val{finalW3RRGBonlyMAINpsnrall} & \val{finalW3RRGBonlyMAINsdall} & \val{finalW3RRGBonlyMAINlpipsall} \\
F step & \val{finalW3RFstepMAINnall} & \val{finalW3RFstepMAINpsnrall} & \val{finalW3RFstepMAINsdall} & \val{finalW3RFstepMAINlpipsall} \\
S step & \val{finalW3RSstepMAINnall} & \val{finalW3RSstepMAINpsnrall} & \val{finalW3RSstepMAINsdall} & \val{finalW3RSstepMAINlpipsall} \\
\midrule
Neutral & \val{finalW3RneutralMAINnall} & \val{finalW3RneutralMAINpsnrall} & \val{finalW3RneutralMAINsdall} & \val{finalW3RneutralMAINlpipsall} \\
Reverse & \val{finalW3RreverseMAINnall} & \val{finalW3RreverseMAINpsnrall} & \val{finalW3RreverseMAINsdall} & \val{finalW3RreverseMAINlpipsall} \\
Rotate $90^\circ$ & \val{finalW3Rrotate90MAINnall} & \val{finalW3Rrotate90MAINpsnrall} & \val{finalW3Rrotate90MAINsdall} & \val{finalW3Rrotate90MAINlpipsall} \\
Plane & \val{finalW3RplaneMAINnall} & \val{finalW3RplaneMAINpsnrall} & \val{finalW3RplaneMAINsdall} & \val{finalW3RplaneMAINlpipsall} \\
D80 & \val{finalW3RnocarrierMAINnall} & \val{finalW3RnocarrierMAINpsnrall} & \val{finalW3RnocarrierMAINsdall} & \val{finalW3RnocarrierMAINlpipsall} \\
Phase shift & \val{finalW3RwrongphaseMAINnall} & \val{finalW3RwrongphaseMAINpsnrall} & \val{finalW3RwrongphaseMAINsdall} & \val{finalW3RwrongphaseMAINlpipsall} \\
Fixed support & \val{finalW3RfixedwrongMAINnall} & \val{finalW3RfixedwrongMAINpsnrall} & \val{finalW3RfixedwrongMAINsdall} & \val{finalW3RfixedwrongMAINlpipsall} \\
Ungated & \val{finalW3RungatedMAINnall} & \val{finalW3RungatedMAINpsnrall} & \val{finalW3RungatedMAINsdall} & \val{finalW3RungatedMAINlpipsall} \\
\midrule
EDI + 3DGS & \val{finalW4EDIMAINnall} & \val{finalW4EDIMAINpsnrall} & \val{finalW4EDIMAINsdall} & \val{finalW4EDIMAINlpipsall} \\
BAD-Gaussians & \val{finalW4BADMAINnall} & \val{finalW4BADMAINpsnrall} & \val{finalW4BADMAINsdall} & \val{finalW4BADMAINlpipsall} \\
\bottomrule
\end{tabular*}
\endgroup

%% file: tables/supplement.tex
\begin{table*}[p]\centering\caption{\textbf{Reconstruction with and without events.} Full-frame PSNR (dB) at seed \val{seed}. C and V denote steady and variable speed.}\label{tab:splitmain}\input{tables/splitW3RMAIN0}\end{table*}
\begin{table*}[p]\centering\caption{\textbf{Changing the evidence for color transfer.} Full-frame PSNR (dB) at seed \val{seed}. C and V denote steady and variable speed.}\label{tab:splitcounter}\input{tables/splitW3RMAIN8}\end{table*}
\clearpage
\begin{table*}[p]\centering\renewcommand{\arraystretch}{1.10}\caption{\textbf{Variable speed with combined sensor perturbations.} Full-frame PSNR (dB) at seed \val{seed}. C and V denote steady and variable speed.}\label{tab:splitshift}\input{tables/splitW3RSHIFT0}\end{table*}
\begin{table*}[p]\centering\begin{minipage}[t]{.48\textwidth}\centering\renewcommand{\arraystretch}{1.10}\caption{\textbf{Leave-one-object-out response correction.} Full-frame PSNR (dB) at seed \val{seed}. C and V denote steady and variable speed.}\label{tab:splitcal}\input{tables/splitW3RCAL0}\end{minipage}\hfill\begin{minipage}[t]{.48\textwidth}\centering\renewcommand{\arraystretch}{1.10}\caption{\textbf{Native $\val{bigSide}^2$ steady rotation.} Full-frame PSNR (dB) at seed \val{seed}. C and V denote steady and variable speed.}\label{tab:splitext}\input{tables/splitW3REXT0}\end{minipage}\end{table*}
\begin{table*}[p]\centering\renewcommand{\arraystretch}{1.10}\caption{\textbf{External reconstruction methods.} Full-frame PSNR (dB) at seed \val{seed}. C and V denote steady and variable speed. Asterisks mark two-camera adaptations as in Table~\ref{tab:primary}.}\label{tab:splitw4}\input{tables/splitW4MAIN0}\end{table*}

%% file: tables/splitW3RMAIN0.tex
\begingroup\scriptsize\setlength{\tabcolsep}{1pt}
\begin{tabular*}{\linewidth}{@{\extracolsep{\fill}}lclrrrrrrrr@{}}
\toprule
ID & Law & View & OrthoSpin-GS & GF time & GF step & F time & S time & RGB only & F step & S step \\
\midrule
F1 & C & high & \val{finalW3RcandidateMAINpsnrstdseedF1C1000high} & \val{finalW3RGFtimeMAINpsnrstdseedF1C1000high} & \val{finalW3RGFstepMAINpsnrstdseedF1C1000high} & \val{finalW3RFtimeMAINpsnrstdseedF1C1000high} & \val{finalW3RStimeMAINpsnrstdseedF1C1000high} & \val{finalW3RRGBonlyMAINpsnrstdseedF1C1000high} & \val{finalW3RFstepMAINpsnrstdseedF1C1000high} & \val{finalW3RSstepMAINpsnrstdseedF1C1000high} \\
F1 & C & low & \val{finalW3RcandidateMAINpsnrstdseedF1C1000low} & \val{finalW3RGFtimeMAINpsnrstdseedF1C1000low} & \val{finalW3RGFstepMAINpsnrstdseedF1C1000low} & \val{finalW3RFtimeMAINpsnrstdseedF1C1000low} & \val{finalW3RStimeMAINpsnrstdseedF1C1000low} & \val{finalW3RRGBonlyMAINpsnrstdseedF1C1000low} & \val{finalW3RFstepMAINpsnrstdseedF1C1000low} & \val{finalW3RSstepMAINpsnrstdseedF1C1000low} \\
F1 & V & high & \val{finalW3RcandidateMAINpsnrstdseedF1V300-1500high} & \val{finalW3RGFtimeMAINpsnrstdseedF1V300-1500high} & \val{finalW3RGFstepMAINpsnrstdseedF1V300-1500high} & \val{finalW3RFtimeMAINpsnrstdseedF1V300-1500high} & \val{finalW3RStimeMAINpsnrstdseedF1V300-1500high} & \val{finalW3RRGBonlyMAINpsnrstdseedF1V300-1500high} & \val{finalW3RFstepMAINpsnrstdseedF1V300-1500high} & \val{finalW3RSstepMAINpsnrstdseedF1V300-1500high} \\
F1 & V & low & \val{finalW3RcandidateMAINpsnrstdseedF1V300-1500low} & \val{finalW3RGFtimeMAINpsnrstdseedF1V300-1500low} & \val{finalW3RGFstepMAINpsnrstdseedF1V300-1500low} & \val{finalW3RFtimeMAINpsnrstdseedF1V300-1500low} & \val{finalW3RStimeMAINpsnrstdseedF1V300-1500low} & \val{finalW3RRGBonlyMAINpsnrstdseedF1V300-1500low} & \val{finalW3RFstepMAINpsnrstdseedF1V300-1500low} & \val{finalW3RSstepMAINpsnrstdseedF1V300-1500low} \\
F2 & C & high & \val{finalW3RcandidateMAINpsnrstdseedF2C1000high} & \val{finalW3RGFtimeMAINpsnrstdseedF2C1000high} & \val{finalW3RGFstepMAINpsnrstdseedF2C1000high} & \val{finalW3RFtimeMAINpsnrstdseedF2C1000high} & \val{finalW3RStimeMAINpsnrstdseedF2C1000high} & \val{finalW3RRGBonlyMAINpsnrstdseedF2C1000high} & \val{finalW3RFstepMAINpsnrstdseedF2C1000high} & \val{finalW3RSstepMAINpsnrstdseedF2C1000high} \\
F2 & C & low & \val{finalW3RcandidateMAINpsnrstdseedF2C1000low} & \val{finalW3RGFtimeMAINpsnrstdseedF2C1000low} & \val{finalW3RGFstepMAINpsnrstdseedF2C1000low} & \val{finalW3RFtimeMAINpsnrstdseedF2C1000low} & \val{finalW3RStimeMAINpsnrstdseedF2C1000low} & \val{finalW3RRGBonlyMAINpsnrstdseedF2C1000low} & \val{finalW3RFstepMAINpsnrstdseedF2C1000low} & \val{finalW3RSstepMAINpsnrstdseedF2C1000low} \\
F2 & V & high & \val{finalW3RcandidateMAINpsnrstdseedF2V300-1500high} & \val{finalW3RGFtimeMAINpsnrstdseedF2V300-1500high} & \val{finalW3RGFstepMAINpsnrstdseedF2V300-1500high} & \val{finalW3RFtimeMAINpsnrstdseedF2V300-1500high} & \val{finalW3RStimeMAINpsnrstdseedF2V300-1500high} & \val{finalW3RRGBonlyMAINpsnrstdseedF2V300-1500high} & \val{finalW3RFstepMAINpsnrstdseedF2V300-1500high} & \val{finalW3RSstepMAINpsnrstdseedF2V300-1500high} \\
F2 & V & low & \val{finalW3RcandidateMAINpsnrstdseedF2V300-1500low} & \val{finalW3RGFtimeMAINpsnrstdseedF2V300-1500low} & \val{finalW3RGFstepMAINpsnrstdseedF2V300-1500low} & \val{finalW3RFtimeMAINpsnrstdseedF2V300-1500low} & \val{finalW3RStimeMAINpsnrstdseedF2V300-1500low} & \val{finalW3RRGBonlyMAINpsnrstdseedF2V300-1500low} & \val{finalW3RFstepMAINpsnrstdseedF2V300-1500low} & \val{finalW3RSstepMAINpsnrstdseedF2V300-1500low} \\
F3 & C & high & \val{finalW3RcandidateMAINpsnrstdseedF3C1000high} & \val{finalW3RGFtimeMAINpsnrstdseedF3C1000high} & \val{finalW3RGFstepMAINpsnrstdseedF3C1000high} & \val{finalW3RFtimeMAINpsnrstdseedF3C1000high} & \val{finalW3RStimeMAINpsnrstdseedF3C1000high} & \val{finalW3RRGBonlyMAINpsnrstdseedF3C1000high} & \val{finalW3RFstepMAINpsnrstdseedF3C1000high} & \val{finalW3RSstepMAINpsnrstdseedF3C1000high} \\
F3 & C & low & \val{finalW3RcandidateMAINpsnrstdseedF3C1000low} & \val{finalW3RGFtimeMAINpsnrstdseedF3C1000low} & \val{finalW3RGFstepMAINpsnrstdseedF3C1000low} & \val{finalW3RFtimeMAINpsnrstdseedF3C1000low} & \val{finalW3RStimeMAINpsnrstdseedF3C1000low} & \val{finalW3RRGBonlyMAINpsnrstdseedF3C1000low} & \val{finalW3RFstepMAINpsnrstdseedF3C1000low} & \val{finalW3RSstepMAINpsnrstdseedF3C1000low} \\
F3 & V & high & \val{finalW3RcandidateMAINpsnrstdseedF3V300-1500high} & \val{finalW3RGFtimeMAINpsnrstdseedF3V300-1500high} & \val{finalW3RGFstepMAINpsnrstdseedF3V300-1500high} & \val{finalW3RFtimeMAINpsnrstdseedF3V300-1500high} & \val{finalW3RStimeMAINpsnrstdseedF3V300-1500high} & \val{finalW3RRGBonlyMAINpsnrstdseedF3V300-1500high} & \val{finalW3RFstepMAINpsnrstdseedF3V300-1500high} & \val{finalW3RSstepMAINpsnrstdseedF3V300-1500high} \\
F3 & V & low & \val{finalW3RcandidateMAINpsnrstdseedF3V300-1500low} & \val{finalW3RGFtimeMAINpsnrstdseedF3V300-1500low} & \val{finalW3RGFstepMAINpsnrstdseedF3V300-1500low} & \val{finalW3RFtimeMAINpsnrstdseedF3V300-1500low} & \val{finalW3RStimeMAINpsnrstdseedF3V300-1500low} & \val{finalW3RRGBonlyMAINpsnrstdseedF3V300-1500low} & \val{finalW3RFstepMAINpsnrstdseedF3V300-1500low} & \val{finalW3RSstepMAINpsnrstdseedF3V300-1500low} \\
F4 & C & high & \val{finalW3RcandidateMAINpsnrstdseedF4C1000high} & \val{finalW3RGFtimeMAINpsnrstdseedF4C1000high} & \val{finalW3RGFstepMAINpsnrstdseedF4C1000high} & \val{finalW3RFtimeMAINpsnrstdseedF4C1000high} & \val{finalW3RStimeMAINpsnrstdseedF4C1000high} & \val{finalW3RRGBonlyMAINpsnrstdseedF4C1000high} & \val{finalW3RFstepMAINpsnrstdseedF4C1000high} & \val{finalW3RSstepMAINpsnrstdseedF4C1000high} \\
F4 & C & low & \val{finalW3RcandidateMAINpsnrstdseedF4C1000low} & \val{finalW3RGFtimeMAINpsnrstdseedF4C1000low} & \val{finalW3RGFstepMAINpsnrstdseedF4C1000low} & \val{finalW3RFtimeMAINpsnrstdseedF4C1000low} & \val{finalW3RStimeMAINpsnrstdseedF4C1000low} & \val{finalW3RRGBonlyMAINpsnrstdseedF4C1000low} & \val{finalW3RFstepMAINpsnrstdseedF4C1000low} & \val{finalW3RSstepMAINpsnrstdseedF4C1000low} \\
F4 & V & high & \val{finalW3RcandidateMAINpsnrstdseedF4V300-1500high} & \val{finalW3RGFtimeMAINpsnrstdseedF4V300-1500high} & \val{finalW3RGFstepMAINpsnrstdseedF4V300-1500high} & \val{finalW3RFtimeMAINpsnrstdseedF4V300-1500high} & \val{finalW3RStimeMAINpsnrstdseedF4V300-1500high} & \val{finalW3RRGBonlyMAINpsnrstdseedF4V300-1500high} & \val{finalW3RFstepMAINpsnrstdseedF4V300-1500high} & \val{finalW3RSstepMAINpsnrstdseedF4V300-1500high} \\
F4 & V & low & \val{finalW3RcandidateMAINpsnrstdseedF4V300-1500low} & \val{finalW3RGFtimeMAINpsnrstdseedF4V300-1500low} & \val{finalW3RGFstepMAINpsnrstdseedF4V300-1500low} & \val{finalW3RFtimeMAINpsnrstdseedF4V300-1500low} & \val{finalW3RStimeMAINpsnrstdseedF4V300-1500low} & \val{finalW3RRGBonlyMAINpsnrstdseedF4V300-1500low} & \val{finalW3RFstepMAINpsnrstdseedF4V300-1500low} & \val{finalW3RSstepMAINpsnrstdseedF4V300-1500low} \\
F5 & C & high & \val{finalW3RcandidateMAINpsnrstdseedF5C1000high} & \val{finalW3RGFtimeMAINpsnrstdseedF5C1000high} & \val{finalW3RGFstepMAINpsnrstdseedF5C1000high} & \val{finalW3RFtimeMAINpsnrstdseedF5C1000high} & \val{finalW3RStimeMAINpsnrstdseedF5C1000high} & \val{finalW3RRGBonlyMAINpsnrstdseedF5C1000high} & \val{finalW3RFstepMAINpsnrstdseedF5C1000high} & \val{finalW3RSstepMAINpsnrstdseedF5C1000high} \\
F5 & C & low & \val{finalW3RcandidateMAINpsnrstdseedF5C1000low} & \val{finalW3RGFtimeMAINpsnrstdseedF5C1000low} & \val{finalW3RGFstepMAINpsnrstdseedF5C1000low} & \val{finalW3RFtimeMAINpsnrstdseedF5C1000low} & \val{finalW3RStimeMAINpsnrstdseedF5C1000low} & \val{finalW3RRGBonlyMAINpsnrstdseedF5C1000low} & \val{finalW3RFstepMAINpsnrstdseedF5C1000low} & \val{finalW3RSstepMAINpsnrstdseedF5C1000low} \\
F5 & V & high & \val{finalW3RcandidateMAINpsnrstdseedF5V300-1500high} & \val{finalW3RGFtimeMAINpsnrstdseedF5V300-1500high} & \val{finalW3RGFstepMAINpsnrstdseedF5V300-1500high} & \val{finalW3RFtimeMAINpsnrstdseedF5V300-1500high} & \val{finalW3RStimeMAINpsnrstdseedF5V300-1500high} & \val{finalW3RRGBonlyMAINpsnrstdseedF5V300-1500high} & \val{finalW3RFstepMAINpsnrstdseedF5V300-1500high} & \val{finalW3RSstepMAINpsnrstdseedF5V300-1500high} \\
F5 & V & low & \val{finalW3RcandidateMAINpsnrstdseedF5V300-1500low} & \val{finalW3RGFtimeMAINpsnrstdseedF5V300-1500low} & \val{finalW3RGFstepMAINpsnrstdseedF5V300-1500low} & \val{finalW3RFtimeMAINpsnrstdseedF5V300-1500low} & \val{finalW3RStimeMAINpsnrstdseedF5V300-1500low} & \val{finalW3RRGBonlyMAINpsnrstdseedF5V300-1500low} & \val{finalW3RFstepMAINpsnrstdseedF5V300-1500low} & \val{finalW3RSstepMAINpsnrstdseedF5V300-1500low} \\
F6 & C & high & \val{finalW3RcandidateMAINpsnrstdseedF6C1000high} & \val{finalW3RGFtimeMAINpsnrstdseedF6C1000high} & \val{finalW3RGFstepMAINpsnrstdseedF6C1000high} & \val{finalW3RFtimeMAINpsnrstdseedF6C1000high} & \val{finalW3RStimeMAINpsnrstdseedF6C1000high} & \val{finalW3RRGBonlyMAINpsnrstdseedF6C1000high} & \val{finalW3RFstepMAINpsnrstdseedF6C1000high} & \val{finalW3RSstepMAINpsnrstdseedF6C1000high} \\
F6 & C & low & \val{finalW3RcandidateMAINpsnrstdseedF6C1000low} & \val{finalW3RGFtimeMAINpsnrstdseedF6C1000low} & \val{finalW3RGFstepMAINpsnrstdseedF6C1000low} & \val{finalW3RFtimeMAINpsnrstdseedF6C1000low} & \val{finalW3RStimeMAINpsnrstdseedF6C1000low} & \val{finalW3RRGBonlyMAINpsnrstdseedF6C1000low} & \val{finalW3RFstepMAINpsnrstdseedF6C1000low} & \val{finalW3RSstepMAINpsnrstdseedF6C1000low} \\
F6 & V & high & \val{finalW3RcandidateMAINpsnrstdseedF6V300-1500high} & \val{finalW3RGFtimeMAINpsnrstdseedF6V300-1500high} & \val{finalW3RGFstepMAINpsnrstdseedF6V300-1500high} & \val{finalW3RFtimeMAINpsnrstdseedF6V300-1500high} & \val{finalW3RStimeMAINpsnrstdseedF6V300-1500high} & \val{finalW3RRGBonlyMAINpsnrstdseedF6V300-1500high} & \val{finalW3RFstepMAINpsnrstdseedF6V300-1500high} & \val{finalW3RSstepMAINpsnrstdseedF6V300-1500high} \\
F6 & V & low & \val{finalW3RcandidateMAINpsnrstdseedF6V300-1500low} & \val{finalW3RGFtimeMAINpsnrstdseedF6V300-1500low} & \val{finalW3RGFstepMAINpsnrstdseedF6V300-1500low} & \val{finalW3RFtimeMAINpsnrstdseedF6V300-1500low} & \val{finalW3RStimeMAINpsnrstdseedF6V300-1500low} & \val{finalW3RRGBonlyMAINpsnrstdseedF6V300-1500low} & \val{finalW3RFstepMAINpsnrstdseedF6V300-1500low} & \val{finalW3RSstepMAINpsnrstdseedF6V300-1500low} \\
\bottomrule
\end{tabular*}
\endgroup

%% file: tables/splitW3RMAIN8.tex
\begingroup\scriptsize\setlength{\tabcolsep}{1pt}
\begin{tabular*}{\linewidth}{@{\extracolsep{\fill}}lclrrrrrrrr@{}}
\toprule
ID & Law & View & Neutral & Reverse & Rotate $90^\circ$ & Plane & D80 & Phase shift & Fixed support & Ungated \\
\midrule
F1 & C & high & \val{finalW3RneutralMAINpsnrstdseedF1C1000high} & \val{finalW3RreverseMAINpsnrstdseedF1C1000high} & \val{finalW3Rrotate90MAINpsnrstdseedF1C1000high} & \val{finalW3RplaneMAINpsnrstdseedF1C1000high} & \val{finalW3RnocarrierMAINpsnrstdseedF1C1000high} & \val{finalW3RwrongphaseMAINpsnrstdseedF1C1000high} & \val{finalW3RfixedwrongMAINpsnrstdseedF1C1000high} & \val{finalW3RungatedMAINpsnrstdseedF1C1000high} \\
F1 & C & low & \val{finalW3RneutralMAINpsnrstdseedF1C1000low} & \val{finalW3RreverseMAINpsnrstdseedF1C1000low} & \val{finalW3Rrotate90MAINpsnrstdseedF1C1000low} & \val{finalW3RplaneMAINpsnrstdseedF1C1000low} & \val{finalW3RnocarrierMAINpsnrstdseedF1C1000low} & \val{finalW3RwrongphaseMAINpsnrstdseedF1C1000low} & \val{finalW3RfixedwrongMAINpsnrstdseedF1C1000low} & \val{finalW3RungatedMAINpsnrstdseedF1C1000low} \\
F1 & V & high & \val{finalW3RneutralMAINpsnrstdseedF1V300-1500high} & \val{finalW3RreverseMAINpsnrstdseedF1V300-1500high} & \val{finalW3Rrotate90MAINpsnrstdseedF1V300-1500high} & \val{finalW3RplaneMAINpsnrstdseedF1V300-1500high} & \val{finalW3RnocarrierMAINpsnrstdseedF1V300-1500high} & \val{finalW3RwrongphaseMAINpsnrstdseedF1V300-1500high} & \val{finalW3RfixedwrongMAINpsnrstdseedF1V300-1500high} & \val{finalW3RungatedMAINpsnrstdseedF1V300-1500high} \\
F1 & V & low & \val{finalW3RneutralMAINpsnrstdseedF1V300-1500low} & \val{finalW3RreverseMAINpsnrstdseedF1V300-1500low} & \val{finalW3Rrotate90MAINpsnrstdseedF1V300-1500low} & \val{finalW3RplaneMAINpsnrstdseedF1V300-1500low} & \val{finalW3RnocarrierMAINpsnrstdseedF1V300-1500low} & \val{finalW3RwrongphaseMAINpsnrstdseedF1V300-1500low} & \val{finalW3RfixedwrongMAINpsnrstdseedF1V300-1500low} & \val{finalW3RungatedMAINpsnrstdseedF1V300-1500low} \\
F2 & C & high & \val{finalW3RneutralMAINpsnrstdseedF2C1000high} & \val{finalW3RreverseMAINpsnrstdseedF2C1000high} & \val{finalW3Rrotate90MAINpsnrstdseedF2C1000high} & \val{finalW3RplaneMAINpsnrstdseedF2C1000high} & \val{finalW3RnocarrierMAINpsnrstdseedF2C1000high} & \val{finalW3RwrongphaseMAINpsnrstdseedF2C1000high} & \val{finalW3RfixedwrongMAINpsnrstdseedF2C1000high} & \val{finalW3RungatedMAINpsnrstdseedF2C1000high} \\
F2 & C & low & \val{finalW3RneutralMAINpsnrstdseedF2C1000low} & \val{finalW3RreverseMAINpsnrstdseedF2C1000low} & \val{finalW3Rrotate90MAINpsnrstdseedF2C1000low} & \val{finalW3RplaneMAINpsnrstdseedF2C1000low} & \val{finalW3RnocarrierMAINpsnrstdseedF2C1000low} & \val{finalW3RwrongphaseMAINpsnrstdseedF2C1000low} & \val{finalW3RfixedwrongMAINpsnrstdseedF2C1000low} & \val{finalW3RungatedMAINpsnrstdseedF2C1000low} \\
F2 & V & high & \val{finalW3RneutralMAINpsnrstdseedF2V300-1500high} & \val{finalW3RreverseMAINpsnrstdseedF2V300-1500high} & \val{finalW3Rrotate90MAINpsnrstdseedF2V300-1500high} & \val{finalW3RplaneMAINpsnrstdseedF2V300-1500high} & \val{finalW3RnocarrierMAINpsnrstdseedF2V300-1500high} & \val{finalW3RwrongphaseMAINpsnrstdseedF2V300-1500high} & \val{finalW3RfixedwrongMAINpsnrstdseedF2V300-1500high} & \val{finalW3RungatedMAINpsnrstdseedF2V300-1500high} \\
F2 & V & low & \val{finalW3RneutralMAINpsnrstdseedF2V300-1500low} & \val{finalW3RreverseMAINpsnrstdseedF2V300-1500low} & \val{finalW3Rrotate90MAINpsnrstdseedF2V300-1500low} & \val{finalW3RplaneMAINpsnrstdseedF2V300-1500low} & \val{finalW3RnocarrierMAINpsnrstdseedF2V300-1500low} & \val{finalW3RwrongphaseMAINpsnrstdseedF2V300-1500low} & \val{finalW3RfixedwrongMAINpsnrstdseedF2V300-1500low} & \val{finalW3RungatedMAINpsnrstdseedF2V300-1500low} \\
F3 & C & high & \val{finalW3RneutralMAINpsnrstdseedF3C1000high} & \val{finalW3RreverseMAINpsnrstdseedF3C1000high} & \val{finalW3Rrotate90MAINpsnrstdseedF3C1000high} & \val{finalW3RplaneMAINpsnrstdseedF3C1000high} & \val{finalW3RnocarrierMAINpsnrstdseedF3C1000high} & \val{finalW3RwrongphaseMAINpsnrstdseedF3C1000high} & \val{finalW3RfixedwrongMAINpsnrstdseedF3C1000high} & \val{finalW3RungatedMAINpsnrstdseedF3C1000high} \\
F3 & C & low & \val{finalW3RneutralMAINpsnrstdseedF3C1000low} & \val{finalW3RreverseMAINpsnrstdseedF3C1000low} & \val{finalW3Rrotate90MAINpsnrstdseedF3C1000low} & \val{finalW3RplaneMAINpsnrstdseedF3C1000low} & \val{finalW3RnocarrierMAINpsnrstdseedF3C1000low} & \val{finalW3RwrongphaseMAINpsnrstdseedF3C1000low} & \val{finalW3RfixedwrongMAINpsnrstdseedF3C1000low} & \val{finalW3RungatedMAINpsnrstdseedF3C1000low} \\
F3 & V & high & \val{finalW3RneutralMAINpsnrstdseedF3V300-1500high} & \val{finalW3RreverseMAINpsnrstdseedF3V300-1500high} & \val{finalW3Rrotate90MAINpsnrstdseedF3V300-1500high} & \val{finalW3RplaneMAINpsnrstdseedF3V300-1500high} & \val{finalW3RnocarrierMAINpsnrstdseedF3V300-1500high} & \val{finalW3RwrongphaseMAINpsnrstdseedF3V300-1500high} & \val{finalW3RfixedwrongMAINpsnrstdseedF3V300-1500high} & \val{finalW3RungatedMAINpsnrstdseedF3V300-1500high} \\
F3 & V & low & \val{finalW3RneutralMAINpsnrstdseedF3V300-1500low} & \val{finalW3RreverseMAINpsnrstdseedF3V300-1500low} & \val{finalW3Rrotate90MAINpsnrstdseedF3V300-1500low} & \val{finalW3RplaneMAINpsnrstdseedF3V300-1500low} & \val{finalW3RnocarrierMAINpsnrstdseedF3V300-1500low} & \val{finalW3RwrongphaseMAINpsnrstdseedF3V300-1500low} & \val{finalW3RfixedwrongMAINpsnrstdseedF3V300-1500low} & \val{finalW3RungatedMAINpsnrstdseedF3V300-1500low} \\
F4 & C & high & \val{finalW3RneutralMAINpsnrstdseedF4C1000high} & \val{finalW3RreverseMAINpsnrstdseedF4C1000high} & \val{finalW3Rrotate90MAINpsnrstdseedF4C1000high} & \val{finalW3RplaneMAINpsnrstdseedF4C1000high} & \val{finalW3RnocarrierMAINpsnrstdseedF4C1000high} & \val{finalW3RwrongphaseMAINpsnrstdseedF4C1000high} & \val{finalW3RfixedwrongMAINpsnrstdseedF4C1000high} & \val{finalW3RungatedMAINpsnrstdseedF4C1000high} \\
F4 & C & low & \val{finalW3RneutralMAINpsnrstdseedF4C1000low} & \val{finalW3RreverseMAINpsnrstdseedF4C1000low} & \val{finalW3Rrotate90MAINpsnrstdseedF4C1000low} & \val{finalW3RplaneMAINpsnrstdseedF4C1000low} & \val{finalW3RnocarrierMAINpsnrstdseedF4C1000low} & \val{finalW3RwrongphaseMAINpsnrstdseedF4C1000low} & \val{finalW3RfixedwrongMAINpsnrstdseedF4C1000low} & \val{finalW3RungatedMAINpsnrstdseedF4C1000low} \\
F4 & V & high & \val{finalW3RneutralMAINpsnrstdseedF4V300-1500high} & \val{finalW3RreverseMAINpsnrstdseedF4V300-1500high} & \val{finalW3Rrotate90MAINpsnrstdseedF4V300-1500high} & \val{finalW3RplaneMAINpsnrstdseedF4V300-1500high} & \val{finalW3RnocarrierMAINpsnrstdseedF4V300-1500high} & \val{finalW3RwrongphaseMAINpsnrstdseedF4V300-1500high} & \val{finalW3RfixedwrongMAINpsnrstdseedF4V300-1500high} & \val{finalW3RungatedMAINpsnrstdseedF4V300-1500high} \\
F4 & V & low & \val{finalW3RneutralMAINpsnrstdseedF4V300-1500low} & \val{finalW3RreverseMAINpsnrstdseedF4V300-1500low} & \val{finalW3Rrotate90MAINpsnrstdseedF4V300-1500low} & \val{finalW3RplaneMAINpsnrstdseedF4V300-1500low} & \val{finalW3RnocarrierMAINpsnrstdseedF4V300-1500low} & \val{finalW3RwrongphaseMAINpsnrstdseedF4V300-1500low} & \val{finalW3RfixedwrongMAINpsnrstdseedF4V300-1500low} & \val{finalW3RungatedMAINpsnrstdseedF4V300-1500low} \\
F5 & C & high & \val{finalW3RneutralMAINpsnrstdseedF5C1000high} & \val{finalW3RreverseMAINpsnrstdseedF5C1000high} & \val{finalW3Rrotate90MAINpsnrstdseedF5C1000high} & \val{finalW3RplaneMAINpsnrstdseedF5C1000high} & \val{finalW3RnocarrierMAINpsnrstdseedF5C1000high} & \val{finalW3RwrongphaseMAINpsnrstdseedF5C1000high} & \val{finalW3RfixedwrongMAINpsnrstdseedF5C1000high} & \val{finalW3RungatedMAINpsnrstdseedF5C1000high} \\
F5 & C & low & \val{finalW3RneutralMAINpsnrstdseedF5C1000low} & \val{finalW3RreverseMAINpsnrstdseedF5C1000low} & \val{finalW3Rrotate90MAINpsnrstdseedF5C1000low} & \val{finalW3RplaneMAINpsnrstdseedF5C1000low} & \val{finalW3RnocarrierMAINpsnrstdseedF5C1000low} & \val{finalW3RwrongphaseMAINpsnrstdseedF5C1000low} & \val{finalW3RfixedwrongMAINpsnrstdseedF5C1000low} & \val{finalW3RungatedMAINpsnrstdseedF5C1000low} \\
F5 & V & high & \val{finalW3RneutralMAINpsnrstdseedF5V300-1500high} & \val{finalW3RreverseMAINpsnrstdseedF5V300-1500high} & \val{finalW3Rrotate90MAINpsnrstdseedF5V300-1500high} & \val{finalW3RplaneMAINpsnrstdseedF5V300-1500high} & \val{finalW3RnocarrierMAINpsnrstdseedF5V300-1500high} & \val{finalW3RwrongphaseMAINpsnrstdseedF5V300-1500high} & \val{finalW3RfixedwrongMAINpsnrstdseedF5V300-1500high} & \val{finalW3RungatedMAINpsnrstdseedF5V300-1500high} \\
F5 & V & low & \val{finalW3RneutralMAINpsnrstdseedF5V300-1500low} & \val{finalW3RreverseMAINpsnrstdseedF5V300-1500low} & \val{finalW3Rrotate90MAINpsnrstdseedF5V300-1500low} & \val{finalW3RplaneMAINpsnrstdseedF5V300-1500low} & \val{finalW3RnocarrierMAINpsnrstdseedF5V300-1500low} & \val{finalW3RwrongphaseMAINpsnrstdseedF5V300-1500low} & \val{finalW3RfixedwrongMAINpsnrstdseedF5V300-1500low} & \val{finalW3RungatedMAINpsnrstdseedF5V300-1500low} \\
F6 & C & high & \val{finalW3RneutralMAINpsnrstdseedF6C1000high} & \val{finalW3RreverseMAINpsnrstdseedF6C1000high} & \val{finalW3Rrotate90MAINpsnrstdseedF6C1000high} & \val{finalW3RplaneMAINpsnrstdseedF6C1000high} & \val{finalW3RnocarrierMAINpsnrstdseedF6C1000high} & \val{finalW3RwrongphaseMAINpsnrstdseedF6C1000high} & \val{finalW3RfixedwrongMAINpsnrstdseedF6C1000high} & \val{finalW3RungatedMAINpsnrstdseedF6C1000high} \\
F6 & C & low & \val{finalW3RneutralMAINpsnrstdseedF6C1000low} & \val{finalW3RreverseMAINpsnrstdseedF6C1000low} & \val{finalW3Rrotate90MAINpsnrstdseedF6C1000low} & \val{finalW3RplaneMAINpsnrstdseedF6C1000low} & \val{finalW3RnocarrierMAINpsnrstdseedF6C1000low} & \val{finalW3RwrongphaseMAINpsnrstdseedF6C1000low} & \val{finalW3RfixedwrongMAINpsnrstdseedF6C1000low} & \val{finalW3RungatedMAINpsnrstdseedF6C1000low} \\
F6 & V & high & \val{finalW3RneutralMAINpsnrstdseedF6V300-1500high} & \val{finalW3RreverseMAINpsnrstdseedF6V300-1500high} & \val{finalW3Rrotate90MAINpsnrstdseedF6V300-1500high} & \val{finalW3RplaneMAINpsnrstdseedF6V300-1500high} & \val{finalW3RnocarrierMAINpsnrstdseedF6V300-1500high} & \val{finalW3RwrongphaseMAINpsnrstdseedF6V300-1500high} & \val{finalW3RfixedwrongMAINpsnrstdseedF6V300-1500high} & \val{finalW3RungatedMAINpsnrstdseedF6V300-1500high} \\
F6 & V & low & \val{finalW3RneutralMAINpsnrstdseedF6V300-1500low} & \val{finalW3RreverseMAINpsnrstdseedF6V300-1500low} & \val{finalW3Rrotate90MAINpsnrstdseedF6V300-1500low} & \val{finalW3RplaneMAINpsnrstdseedF6V300-1500low} & \val{finalW3RnocarrierMAINpsnrstdseedF6V300-1500low} & \val{finalW3RwrongphaseMAINpsnrstdseedF6V300-1500low} & \val{finalW3RfixedwrongMAINpsnrstdseedF6V300-1500low} & \val{finalW3RungatedMAINpsnrstdseedF6V300-1500low} \\
\bottomrule
\end{tabular*}
\endgroup

%% file: tables/splitW3RSHIFT0.tex
\begingroup\scriptsize\setlength{\tabcolsep}{1pt}
\begin{tabular*}{\linewidth}{@{\extracolsep{\fill}}lclrrrr@{}}
\toprule
ID & Law & View & OrthoSpin-GS & GF time & F time & Online \\
\midrule
F1 & V & high & \val{finalW3RcandidateSHIFTpsnrstdseedF1V300-1500high} & \val{finalW3RGFtimeSHIFTpsnrstdseedF1V300-1500high} & \val{finalW3RFtimeSHIFTpsnrstdseedF1V300-1500high} & \val{finalW3RguardedSHIFTpsnrstdseedF1V300-1500high} \\
F1 & V & low & \val{finalW3RcandidateSHIFTpsnrstdseedF1V300-1500low} & \val{finalW3RGFtimeSHIFTpsnrstdseedF1V300-1500low} & \val{finalW3RFtimeSHIFTpsnrstdseedF1V300-1500low} & \val{finalW3RguardedSHIFTpsnrstdseedF1V300-1500low} \\
F2 & V & high & \val{finalW3RcandidateSHIFTpsnrstdseedF2V300-1500high} & \val{finalW3RGFtimeSHIFTpsnrstdseedF2V300-1500high} & \val{finalW3RFtimeSHIFTpsnrstdseedF2V300-1500high} & \val{finalW3RguardedSHIFTpsnrstdseedF2V300-1500high} \\
F2 & V & low & \val{finalW3RcandidateSHIFTpsnrstdseedF2V300-1500low} & \val{finalW3RGFtimeSHIFTpsnrstdseedF2V300-1500low} & \val{finalW3RFtimeSHIFTpsnrstdseedF2V300-1500low} & \val{finalW3RguardedSHIFTpsnrstdseedF2V300-1500low} \\
F3 & V & high & \val{finalW3RcandidateSHIFTpsnrstdseedF3V300-1500high} & \val{finalW3RGFtimeSHIFTpsnrstdseedF3V300-1500high} & \val{finalW3RFtimeSHIFTpsnrstdseedF3V300-1500high} & \val{finalW3RguardedSHIFTpsnrstdseedF3V300-1500high} \\
F3 & V & low & \val{finalW3RcandidateSHIFTpsnrstdseedF3V300-1500low} & \val{finalW3RGFtimeSHIFTpsnrstdseedF3V300-1500low} & \val{finalW3RFtimeSHIFTpsnrstdseedF3V300-1500low} & \val{finalW3RguardedSHIFTpsnrstdseedF3V300-1500low} \\
F4 & V & high & \val{finalW3RcandidateSHIFTpsnrstdseedF4V300-1500high} & \val{finalW3RGFtimeSHIFTpsnrstdseedF4V300-1500high} & \val{finalW3RFtimeSHIFTpsnrstdseedF4V300-1500high} & \val{finalW3RguardedSHIFTpsnrstdseedF4V300-1500high} \\
F4 & V & low & \val{finalW3RcandidateSHIFTpsnrstdseedF4V300-1500low} & \val{finalW3RGFtimeSHIFTpsnrstdseedF4V300-1500low} & \val{finalW3RFtimeSHIFTpsnrstdseedF4V300-1500low} & \val{finalW3RguardedSHIFTpsnrstdseedF4V300-1500low} \\
F5 & V & high & \val{finalW3RcandidateSHIFTpsnrstdseedF5V300-1500high} & \val{finalW3RGFtimeSHIFTpsnrstdseedF5V300-1500high} & \val{finalW3RFtimeSHIFTpsnrstdseedF5V300-1500high} & \val{finalW3RguardedSHIFTpsnrstdseedF5V300-1500high} \\
F5 & V & low & \val{finalW3RcandidateSHIFTpsnrstdseedF5V300-1500low} & \val{finalW3RGFtimeSHIFTpsnrstdseedF5V300-1500low} & \val{finalW3RFtimeSHIFTpsnrstdseedF5V300-1500low} & \val{finalW3RguardedSHIFTpsnrstdseedF5V300-1500low} \\
F6 & V & high & \val{finalW3RcandidateSHIFTpsnrstdseedF6V300-1500high} & \val{finalW3RGFtimeSHIFTpsnrstdseedF6V300-1500high} & \val{finalW3RFtimeSHIFTpsnrstdseedF6V300-1500high} & \val{finalW3RguardedSHIFTpsnrstdseedF6V300-1500high} \\
F6 & V & low & \val{finalW3RcandidateSHIFTpsnrstdseedF6V300-1500low} & \val{finalW3RGFtimeSHIFTpsnrstdseedF6V300-1500low} & \val{finalW3RFtimeSHIFTpsnrstdseedF6V300-1500low} & \val{finalW3RguardedSHIFTpsnrstdseedF6V300-1500low} \\
\bottomrule
\end{tabular*}
\endgroup

%% file: tables/splitW3RCAL0.tex
\begingroup\scriptsize\setlength{\tabcolsep}{1pt}
\begin{tabular*}{\linewidth}{@{\extracolsep{\fill}}lclr@{}}
\toprule
ID & Law & View & OrthoSpin-GS \\
\midrule
F1 & V & high & \val{finalW3RcandidateCALpsnrstdseedF1V300-1500high} \\
F1 & V & low & \val{finalW3RcandidateCALpsnrstdseedF1V300-1500low} \\
F2 & V & high & \val{finalW3RcandidateCALpsnrstdseedF2V300-1500high} \\
F2 & V & low & \val{finalW3RcandidateCALpsnrstdseedF2V300-1500low} \\
F3 & V & high & \val{finalW3RcandidateCALpsnrstdseedF3V300-1500high} \\
F3 & V & low & \val{finalW3RcandidateCALpsnrstdseedF3V300-1500low} \\
F4 & V & high & \val{finalW3RcandidateCALpsnrstdseedF4V300-1500high} \\
F4 & V & low & \val{finalW3RcandidateCALpsnrstdseedF4V300-1500low} \\
F5 & V & high & \val{finalW3RcandidateCALpsnrstdseedF5V300-1500high} \\
F5 & V & low & \val{finalW3RcandidateCALpsnrstdseedF5V300-1500low} \\
F6 & V & high & \val{finalW3RcandidateCALpsnrstdseedF6V300-1500high} \\
F6 & V & low & \val{finalW3RcandidateCALpsnrstdseedF6V300-1500low} \\
\bottomrule
\end{tabular*}
\endgroup

%% file: tables/splitW3REXT0.tex
\begingroup\scriptsize\setlength{\tabcolsep}{1pt}
\begin{tabular*}{\linewidth}{@{\extracolsep{\fill}}lclrr@{}}
\toprule
ID & Law & View & OrthoSpin-GS & GF time \\
\midrule
F1 & C & high & \val{finalW3RcandidateEXTpsnrstdseedF1C1000high} & \val{finalW3RGFtimeEXTpsnrstdseedF1C1000high} \\
F1 & C & low & \val{finalW3RcandidateEXTpsnrstdseedF1C1000low} & \val{finalW3RGFtimeEXTpsnrstdseedF1C1000low} \\
F2 & C & high & \val{finalW3RcandidateEXTpsnrstdseedF2C1000high} & \val{finalW3RGFtimeEXTpsnrstdseedF2C1000high} \\
F2 & C & low & \val{finalW3RcandidateEXTpsnrstdseedF2C1000low} & \val{finalW3RGFtimeEXTpsnrstdseedF2C1000low} \\
F3 & C & high & \val{finalW3RcandidateEXTpsnrstdseedF3C1000high} & \val{finalW3RGFtimeEXTpsnrstdseedF3C1000high} \\
F3 & C & low & \val{finalW3RcandidateEXTpsnrstdseedF3C1000low} & \val{finalW3RGFtimeEXTpsnrstdseedF3C1000low} \\
F4 & C & high & \val{finalW3RcandidateEXTpsnrstdseedF4C1000high} & \val{finalW3RGFtimeEXTpsnrstdseedF4C1000high} \\
F4 & C & low & \val{finalW3RcandidateEXTpsnrstdseedF4C1000low} & \val{finalW3RGFtimeEXTpsnrstdseedF4C1000low} \\
F5 & C & high & \val{finalW3RcandidateEXTpsnrstdseedF5C1000high} & \val{finalW3RGFtimeEXTpsnrstdseedF5C1000high} \\
F5 & C & low & \val{finalW3RcandidateEXTpsnrstdseedF5C1000low} & \val{finalW3RGFtimeEXTpsnrstdseedF5C1000low} \\
F6 & C & high & \val{finalW3RcandidateEXTpsnrstdseedF6C1000high} & \val{finalW3RGFtimeEXTpsnrstdseedF6C1000high} \\
F6 & C & low & \val{finalW3RcandidateEXTpsnrstdseedF6C1000low} & \val{finalW3RGFtimeEXTpsnrstdseedF6C1000low} \\
\bottomrule
\end{tabular*}
\endgroup

%% file: tables/splitW4MAIN0.tex
\begingroup\scriptsize\setlength{\tabcolsep}{1pt}
\begin{tabular*}{\linewidth}{@{\extracolsep{\fill}}lclrrrr@{}}
\toprule
ID & Law & View & EDI + 3DGS & BAD-Gaussians & E-D3DGS$^*$ & EvDeblurNeRF$^*$ \\
\midrule
F1 & C & high & \val{finalW4EDIMAINpsnrstdseedF1C1000high} & \val{finalW4BADMAINpsnrstdseedF1C1000high} & \val{finalW4EDMAINpsnrstdseedF1C1000high} & \val{finalW4EVMAINpsnrstdseedF1C1000high} \\
F1 & C & low & \val{finalW4EDIMAINpsnrstdseedF1C1000low} & \val{finalW4BADMAINpsnrstdseedF1C1000low} & \val{finalW4EDMAINpsnrstdseedF1C1000low} & \val{finalW4EVMAINpsnrstdseedF1C1000low} \\
F1 & V & high & \val{finalW4EDIMAINpsnrstdseedF1V300-1500high} & \val{finalW4BADMAINpsnrstdseedF1V300-1500high} & \val{finalW4EDMAINpsnrstdseedF1V300-1500high} & \val{finalW4EVMAINpsnrstdseedF1V300-1500high} \\
F1 & V & low & \val{finalW4EDIMAINpsnrstdseedF1V300-1500low} & \val{finalW4BADMAINpsnrstdseedF1V300-1500low} & \val{finalW4EDMAINpsnrstdseedF1V300-1500low} & \val{finalW4EVMAINpsnrstdseedF1V300-1500low} \\
F2 & C & high & \val{finalW4EDIMAINpsnrstdseedF2C1000high} & \val{finalW4BADMAINpsnrstdseedF2C1000high} & \val{finalW4EDMAINpsnrstdseedF2C1000high} & \val{finalW4EVMAINpsnrstdseedF2C1000high} \\
F2 & C & low & \val{finalW4EDIMAINpsnrstdseedF2C1000low} & \val{finalW4BADMAINpsnrstdseedF2C1000low} & \val{finalW4EDMAINpsnrstdseedF2C1000low} & \val{finalW4EVMAINpsnrstdseedF2C1000low} \\
F2 & V & high & \val{finalW4EDIMAINpsnrstdseedF2V300-1500high} & \val{finalW4BADMAINpsnrstdseedF2V300-1500high} & \val{finalW4EDMAINpsnrstdseedF2V300-1500high} & \val{finalW4EVMAINpsnrstdseedF2V300-1500high} \\
F2 & V & low & \val{finalW4EDIMAINpsnrstdseedF2V300-1500low} & \val{finalW4BADMAINpsnrstdseedF2V300-1500low} & \val{finalW4EDMAINpsnrstdseedF2V300-1500low} & \val{finalW4EVMAINpsnrstdseedF2V300-1500low} \\
F3 & C & high & \val{finalW4EDIMAINpsnrstdseedF3C1000high} & \val{finalW4BADMAINpsnrstdseedF3C1000high} & \val{finalW4EDMAINpsnrstdseedF3C1000high} & \val{finalW4EVMAINpsnrstdseedF3C1000high} \\
F3 & C & low & \val{finalW4EDIMAINpsnrstdseedF3C1000low} & \val{finalW4BADMAINpsnrstdseedF3C1000low} & \val{finalW4EDMAINpsnrstdseedF3C1000low} & \val{finalW4EVMAINpsnrstdseedF3C1000low} \\
F3 & V & high & \val{finalW4EDIMAINpsnrstdseedF3V300-1500high} & \val{finalW4BADMAINpsnrstdseedF3V300-1500high} & \val{finalW4EDMAINpsnrstdseedF3V300-1500high} & \val{finalW4EVMAINpsnrstdseedF3V300-1500high} \\
F3 & V & low & \val{finalW4EDIMAINpsnrstdseedF3V300-1500low} & \val{finalW4BADMAINpsnrstdseedF3V300-1500low} & \val{finalW4EDMAINpsnrstdseedF3V300-1500low} & \val{finalW4EVMAINpsnrstdseedF3V300-1500low} \\
F4 & C & high & \val{finalW4EDIMAINpsnrstdseedF4C1000high} & \val{finalW4BADMAINpsnrstdseedF4C1000high} & \val{finalW4EDMAINpsnrstdseedF4C1000high} & \val{finalW4EVMAINpsnrstdseedF4C1000high} \\
F4 & C & low & \val{finalW4EDIMAINpsnrstdseedF4C1000low} & \val{finalW4BADMAINpsnrstdseedF4C1000low} & \val{finalW4EDMAINpsnrstdseedF4C1000low} & \val{finalW4EVMAINpsnrstdseedF4C1000low} \\
F4 & V & high & \val{finalW4EDIMAINpsnrstdseedF4V300-1500high} & \val{finalW4BADMAINpsnrstdseedF4V300-1500high} & \val{finalW4EDMAINpsnrstdseedF4V300-1500high} & \val{finalW4EVMAINpsnrstdseedF4V300-1500high} \\
F4 & V & low & \val{finalW4EDIMAINpsnrstdseedF4V300-1500low} & \val{finalW4BADMAINpsnrstdseedF4V300-1500low} & \val{finalW4EDMAINpsnrstdseedF4V300-1500low} & \val{finalW4EVMAINpsnrstdseedF4V300-1500low} \\
F5 & C & high & \val{finalW4EDIMAINpsnrstdseedF5C1000high} & \val{finalW4BADMAINpsnrstdseedF5C1000high} & \val{finalW4EDMAINpsnrstdseedF5C1000high} & \val{finalW4EVMAINpsnrstdseedF5C1000high} \\
F5 & C & low & \val{finalW4EDIMAINpsnrstdseedF5C1000low} & \val{finalW4BADMAINpsnrstdseedF5C1000low} & \val{finalW4EDMAINpsnrstdseedF5C1000low} & \val{finalW4EVMAINpsnrstdseedF5C1000low} \\
F5 & V & high & \val{finalW4EDIMAINpsnrstdseedF5V300-1500high} & \val{finalW4BADMAINpsnrstdseedF5V300-1500high} & \val{finalW4EDMAINpsnrstdseedF5V300-1500high} & \val{finalW4EVMAINpsnrstdseedF5V300-1500high} \\
F5 & V & low & \val{finalW4EDIMAINpsnrstdseedF5V300-1500low} & \val{finalW4BADMAINpsnrstdseedF5V300-1500low} & \val{finalW4EDMAINpsnrstdseedF5V300-1500low} & \val{finalW4EVMAINpsnrstdseedF5V300-1500low} \\
F6 & C & high & \val{finalW4EDIMAINpsnrstdseedF6C1000high} & \val{finalW4BADMAINpsnrstdseedF6C1000high} & \val{finalW4EDMAINpsnrstdseedF6C1000high} & \val{finalW4EVMAINpsnrstdseedF6C1000high} \\
F6 & C & low & \val{finalW4EDIMAINpsnrstdseedF6C1000low} & \val{finalW4BADMAINpsnrstdseedF6C1000low} & \val{finalW4EDMAINpsnrstdseedF6C1000low} & \val{finalW4EVMAINpsnrstdseedF6C1000low} \\
F6 & V & high & \val{finalW4EDIMAINpsnrstdseedF6V300-1500high} & \val{finalW4BADMAINpsnrstdseedF6V300-1500high} & \val{finalW4EDMAINpsnrstdseedF6V300-1500high} & \val{finalW4EVMAINpsnrstdseedF6V300-1500high} \\
F6 & V & low & \val{finalW4EDIMAINpsnrstdseedF6V300-1500low} & \val{finalW4BADMAINpsnrstdseedF6V300-1500low} & \val{finalW4EDMAINpsnrstdseedF6V300-1500low} & \val{finalW4EVMAINpsnrstdseedF6V300-1500low} \\
\bottomrule
\end{tabular*}
\endgroup